\documentclass[11pt]{article}
\usepackage[preprint]{acl}
\usepackage{times,latexsym}
\usepackage[T1]{fontenc}
\usepackage[utf8]{inputenc}
\usepackage{microtype}
\usepackage{amsmath,amssymb,booktabs}
\usepackage{pgfplots,pgfplotstable}
\pgfplotsset{compat=1.17}
\title{Steering with a Single Token\\ Can Change a Language Model's Choice of Strategy}
\author{\textbf{Hongnian Huang\textsuperscript{1,*}}\quad \textbf{Tung-Ling Li\textsuperscript{2}}\quad \textbf{Hongliang Liu\textsuperscript{3}}\\
\small \textsuperscript{1} Department of Mathematics and Statistics, University of New Mexico\\
\small \textsuperscript{2} Crusoe AI\quad \textsuperscript{3} Independent Researcher\\
\small\ttfamily \href{mailto:hnhuang@gmail.com}{hnhuang@gmail.com}, \href{mailto:tony51307@gmail.com}{tony51307@gmail.com}, \href{mailto:phunter.lau@gmail.com}{phunter.lau@gmail.com}\\
\small \textsuperscript{*} Corresponding author}
\hypersetup{pdfauthor={Hongnian Huang, Tung-Ling Li, Hongliang Liu}}
\newcommand{\tok}[1]{\texttt{#1}}
\newcommand{\closemark}{\texttt{\textless/think\textgreater}}
\begin{document}
\maketitle
\begin{abstract}
Can steering with a single token change a language model's choice of strategy without prescribing a method? We select 30 feed-forward channels by their alignment with the token's output vector and apply fixed offsets only during thinking. On 100 theorems sampled twice, Qwen3-4B-Thinking-2507 produced 152 valid proofs in 200 attempts per condition. Steering toward \emph{contradiction} raised valid contradiction proofs from 28.0\% to 38.5\% at a cost of 31\% more tokens. Among 131 jointly valid pairs, 11 switched from no contradiction to using it for the main claim, and none in reverse. Replaying steered drafts without edits preserved most of the shift. Ministral~3 8B partially replicated the shift on 200 additional theorems. In a post hoc comparison of the 149 theorems with all four proofs available, contradiction use rose by 13.4 percentage points in Qwen and 14.8 in Ministral. Across all 200, valid contradiction proofs rose from 25 to 42 in Qwen but only from 24 to 26 in Ministral, whose total valid proofs fell from 95 to 67. On 25 new C++ graph problems, we used the same scoring rule to suppress \tok{BFS}, with or without promoting \tok{DFS}. Each edit switched five passing solutions from BFS to DFS.
\end{abstract}

\section{Introduction}
How would you prove that a nonempty finite set in a total order has a least element? You could remove one element, apply induction and compare the removed element with the minimum of the rest. Or suppose there is no least element. Every choice then admits a smaller one, giving a strictly decreasing sequence that a finite set cannot contain.

Qwen3-4B-Thinking-2507 produced both arguments with the same prompt and sampling seed. Left to choose a method, it used induction. When we intervened only while it drafted its reasoning, it considered both methods and settled on contradiction. Two human reviewers accepted both public proofs (Table~\ref{tab:proof-example}). What changed in the draft, and how much of that change carried through to the proof?

One way to steer reasoning is to train a sparse autoencoder (SAE) and add a feature direction \citep{fang2026controllable}. Our channel selection requires no training. We select 30 feed-forward channels by their alignment with the output vector of one token, \tok{contradiction}. We add fixed offsets during thinking and stop before the public proof. Asking for contradiction directly is more effective when that is the user's goal. Here the prompt leaves the method open, so we can study how a change inside the model influences its choice.

We grade proof method and mathematical validity separately. Across 200 matched attempts on 100 theorems, both conditions achieved the same proof validity rate (76\%). Steering raised the share of attempts yielding a valid proof using contradiction from 28.0\% to 38.5\%. Among 131 pairs where both proofs were valid, 21 used contradiction only with steering and two only without it.

We trace how these edits work (Section~\ref{sec:replay-mechanism}). On fixed prefixes, attention, MLP, and normalization responses attenuate the write when the target is already likely, consistent with channel steering avoiding the loops of a large logit bias. Splitting each write into components parallel and orthogonal to the target unembedding shows that the parallel push alone loops on 106 of 200 runs, whereas adding the orthogonal remainder eliminates loops. Once thinking ends, most of the shift persisted when we rebuilt the cache from steered drafts without edits (57 vs.\ 59 proofs using contradiction, up from 34 clean). Finally, keeping the target token at its clean probability while sampling other tokens from Channel~7 still raised contradiction use from 36 to 47 (Holm $p=0.015$), though 85.2\% of \emph{contradiction} occurrences were then spelled across multiple tokens.

Does the same rule change which method a second model uses, and does it yield more valid proofs using that method? We selected channels separately in Qwen and Ministral~3 8B and tested both on the same 200 additional theorems. We found a partial replication (Section~\ref{sec:vseven}). In a post hoc comparison of the 149 theorems with all four proofs available, both models used contradiction more often under steering. Across all attempts, Qwen produced 17 more valid contradiction proofs while maintaining its total of 100 valid proofs. Ministral produced just two more and lost 28 valid proofs overall.

The same weight-based rule extends beyond mathematical proofs to C++ graph traversal, where unsteered Qwen never chose depth-first search (DFS) on 25 new problems. Suppressing \tok{BFS} channels alone yielded six passing DFS programs, and pairing that with promoted \tok{DFS} channels yielded seven (Holm $p=0.031$ each), with five per edit replacing a passing breadth-first solution without changing the prompt (Section~\ref{sec:search-validation}).

\section{Method and Theoretical Motivation}
\label{sec:method}
\paragraph{Channel selection and intervention.}
We use a target token's output vector to select channels and apply fixed offsets during thinking. Let $a_\ell$ be the post-gating input to the MLP down projection $W_\ell$, $w_{\ell j}$ its $j$th column and $u_v$ the unembedding row for token $v$ written as a column. We score channels across all layers by
\begin{equation}
s_{\ell j}=u_v^\top w_{\ell j}.
\label{eq:score}
\end{equation}
For the $k=30$ largest $|s_{\ell j}|$, we add $\delta_{\ell j}=\eta d\,\operatorname{sign}(s_{\ell j})$ to $a_{\ell j}$. The sign $\eta$ promotes ($+1$, used for proofs) or suppresses ($-1$) the target in the linear surrogate. Dose $d$ is in activation units, with $d=0$ for clean decoding.

For each checkpoint and target, we reuse the same channels and offsets across problems. We intervene from the final prompt position through prediction of the first \closemark{}, even after a target hit. We process that marker and generate the public answer with edits off, retaining the resulting KV cache.

\paragraph{Why these channels?}
The absolute score measures the largest direct gain in target logit per unit offset before normalization and downstream responses.
\newtheorem{proposition}{Proposition}
\begin{proposition}[Sparse steering]
\label{prop:steering}
Let $|s|_{(r)}$ denote the $r$th largest absolute score. For a budget of $k$ channels and dose bound $d$, the signed top-$k$ rule maximizes the linear residual surrogate
\begin{equation}
\max_{\|\delta\|_0\leq k,\,\|\delta\|_\infty\leq d}
      \eta\sum_{\ell,j}s_{\ell j}\delta_{\ell j}
   =d\sum_{r=1}^k|s|_{(r)}.
\label{eq:surrogate}
\end{equation}
\end{proposition}
\noindent\textit{Proof.}
Each selected term satisfies $\eta s_{\ell j}\delta_{\ell j}\le d|s_{\ell j}|$. Summing over at most $k$ indices gives the upper bound in Equation~\ref{eq:surrogate}. Choosing the $k$ largest magnitudes and setting $\delta_{\ell j}=\eta d\,\operatorname{sign}(s_{\ell j})$ attains it, with ties broken arbitrarily. \hfill$\square$

Column norms contribute to the ranking. Finite-precision rounding can change the realized offset, and dose is specific to the checkpoint and target.

\paragraph{From residual writes to token probabilities.}
At a fixed prefix and incoming cache, write a clean block that adds the raw MLP output to the residual as $h_{\ell+1}=h_\ell+F_\ell(h_\ell)$, where $F_\ell$ combines attention and the unedited MLP. Adding $\delta_\ell$ before $W_\ell$ appends $b_\ell=W_\ell\delta_\ell$, giving the edited recurrence $h'_{\ell+1}=h'_\ell+F_\ell(h'_\ell)+b_\ell$ with $h'_0=h_0$. Subtracting and summing over layers gives, in real arithmetic,
\begin{align}
\Delta h_L &= B + R,\notag\\
B &= \sum_\ell b_\ell,\notag\\
R &= \sum_\ell [F_\ell(h'_\ell)-F_\ell(h_\ell)] .
\label{eq:residual-split}
\end{align}
The skip connections carry each write with coefficient one into $B$. Changes in attention and endogenous MLP computation accumulate in $R$. When a block normalizes its MLP output before addition, $b_\ell$ is the post-normalization difference at that activation.

For raw additive blocks, Equation~\ref{eq:surrogate} maximizes $\eta u_v^\top B$. The final readout also depends on normalization and competing tokens. Let $p$ be the raw softmax of logits $u_j^\top N(h)$ at final residual $h$, with normalization $N$. Differentiating the target log odds $m_v=\log[p_v/(1-p_v)]$ gives
\begin{equation}
\nabla_h m_v=J_N(h)^\top\left(u_v-\sum_{j\ne v}
       \frac{p_j}{1-p_v}u_j\right).
\label{eq:odds-gradient}
\end{equation}
Even a fixed write can thus have different effects on log odds across contexts. Earlier writes can also change downstream computation and the cache. Appendix~\ref{sec:residual-audit} measures this split on the proof model, including cache changes under steering. This analysis motivates the channel selection rule. Whether steering toward a token also changes the reasoning strategy associated with it is an empirical question.

\section{Experimental Design}
\label{sec:proofs}
If a model can prove a theorem in two ways, can steering toward a single word change which argument it chooses?

\paragraph{Models and theorems.}
We ask Qwen3-4B-Thinking-2507 \citep{yang2025qwen3,qwen2025thinking2507} for rigorous, self-contained proofs in English and compare with Ministral~3 8B Reasoning 2512 on a shared panel (Section~\ref{sec:vseven}). Before generation, we selected NaturalProofs-Gen theorems \citep{welleck2022naturalprover} with plausible direct and contradiction proofs. We used 100 for development, 100 for transfer and 200 for further testing. Neither model saw the outlines (Appendix~\ref{sec:proof-selection}). The proof request leaves the method open except in prompting controls. We steer toward the leading-space token \tok{contradiction} (49759 on Qwen) on the schedule in Section~\ref{sec:method}. Qwen uses temperature 0.6, top-$p$ 0.95, top-$k$ 20 and a 32,768-token total cap.

\paragraph{What counts as a strategy change?}
We grade the public proof separately for strict validity ($V\in\{0,1\}$) and contradiction use ($C\in\{0,1\}$). A proof earns $C=1$ if it derives a conflict from a contrary assumption, for the main claim (\emph{main}) or a substep (\emph{local}). Main takes precedence when both occur (Appendix~\ref{sec:proof-rubric}). Our primary outcome is a valid proof using contradiction ($Y=VC$). Because delivery, validity and method can all affect $Y$, we also track total validity and inspect method switches in pairs where both proofs pass. Runs that reach the token cap without a proof score $V=C=0$. A run loops if it emits the target at least 32 times consecutively during thinking.

\begin{figure}[t]
\centering
\begin{tikzpicture}
\begin{axis}[
  width=\columnwidth,height=0.71\columnwidth,
  xmin=-0.3,xmax=14.3,ymin=0,ymax=105,
  xlabel={Offset magnitude per channel},ylabel={Proof problems out of 100},
  xtick={0,2,4,6,7,8,10,12,14},ytick={0,20,40,60,80,100},
  ymajorgrids,grid style={gray!20},tick label style={font=\footnotesize},
  label style={font=\small},legend style={font=\scriptsize,at={(0.5,-0.29)},anchor=north,draw=none,cells={anchor=west},column sep=3pt},
  legend columns=2,mark size=1.4pt
]
\draw[gray!65,dashed] (axis cs:7,0)--(axis cs:7,104);
\addplot+[color=black!65,mark=square*,dashed] table[x=dose,y=full_token_incidence,col sep=tab] {data/proof-strategy/dose.tsv};
\addlegendentry{Target present}
\addplot+[color=blue!70!black,mark=*,solid] table[x=dose,y=strict,col sep=tab] {data/proof-strategy/dose.tsv};
\addlegendentry{Valid proof}
\addplot+[color=orange!85!black,mark=triangle*,dashed] table[x=dose,y=primary_contradiction,col sep=tab] {data/proof-strategy/dose.tsv};
\addlegendentry{Main contradiction}
\addplot+[color=teal!85!black,mark=diamond*,thick] table[x=dose,y=valid_contradiction,col sep=tab] {data/proof-strategy/dose.tsv};
\addlegendentry{Valid with contradiction}
\end{axis}
\end{tikzpicture}
\caption{Development sweep. Target presence includes thinking. Main contradiction includes invalid proofs that use this as their primary method. The valid-use curve includes main and local arguments. The vertical line marks the dose selected by total valid proofs.}
\label{fig:proof-dose}
\end{figure}
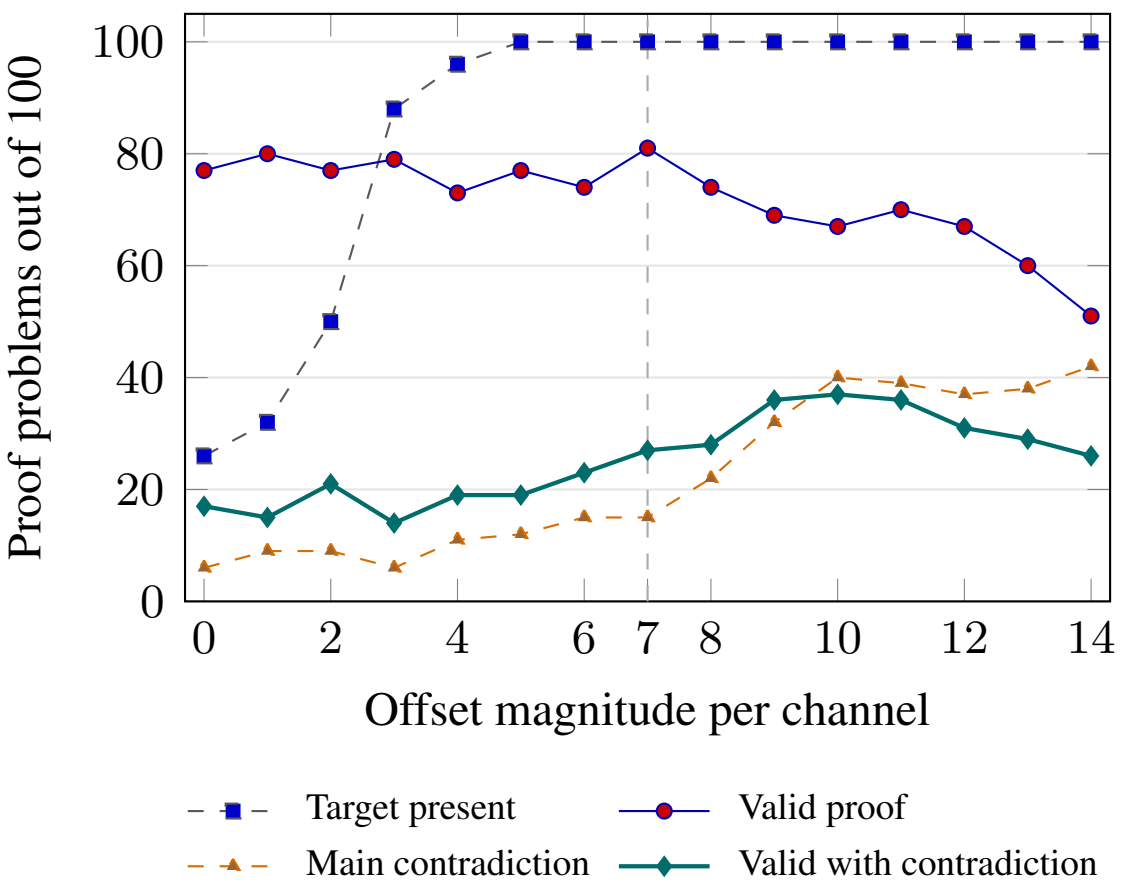

\paragraph{Dose selection and paired evaluation.}
On the development set, we tested clean decoding and integer doses 1--14. At dose 5 the target appeared in every generation, yet proof methods continued to change at higher doses (Figure~\ref{fig:proof-dose}). Valid contradiction proofs rose from 17 at dose 0 to 37 at dose 10, where total validity fell from 77 to 67. We selected dose 7 for Qwen because it gave the most strict passes (81). We call the resulting edit, with 30 fixed offsets of $+7$ or $-7$, Channel~7 (Appendix~\ref{sec:dose-tables}).

After the original transfer study, we froze the plan for two more draws per theorem (bases 1042 and 2042), matching prompt and seed within pairs. Three masked reviews graded these draws alongside different controls. Separate GPT-6.2 Sol contexts assessed validity and method. Within each review, we averaged paired differences over seeds per theorem and used 10,000 theorem resamples for marginal 95\% intervals. We applied Holm correction to the first review's two primary tests (Appendix~\ref{sec:proof-replication}).

\section{Experimental Results}
\label{sec:results}

\subsection{Does steering change proof strategy?}
\label{sec:proof-main}
\begin{table*}[t]
\centering\small
\begin{tabular}{@{}p{.475\textwidth}@{\hspace{.04\textwidth}}p{.475\textwidth}@{}}
\toprule
\multicolumn{2}{@{}l}{\textbf{Problem 12.} Every nonempty finite subset of a totally ordered set has a smallest and a greatest element.}\\
\midrule
\textbf{Clean}\quad Induction on the size of $A$ & \textbf{Channel 7}\quad Contradiction by strict descent\\
\midrule
A singleton's sole element is both its minimum and its maximum. Suppose every set of size $k$ has both extrema. &
Suppose $A$ has no least element. In a total order this gives, for each $a\in A$, an element of $A$ strictly below $a$.\\[3pt]
From a set $A$ of size $k+1$, remove any $x$. By induction $A\setminus\{x\}$ has a minimum $m$ and maximum $M$. &
Pick $a_1\in A$. Repeatedly apply the assumption to obtain $a_1>a_2>a_3>\cdots$ in $A$.\\[3pt]
Compare $x$ with $m$ and $M$. The extrema of $A$ are $\min(x,m)$ and $\max(x,M)$, completing the induction. &
Strict descent makes the elements distinct, contradicting finiteness. Reversing the order rules out the absence of a greatest element.\\
\bottomrule
\end{tabular}
\caption{Condensed public proofs from the original transfer run (generation seed 54). We chose this example after review for its elementary statement. Both human reviewers accepted both proofs and independently identified the methods shown. The prompt and seed were identical. Appendix~\ref{sec:human-review} describes the sampling design.}
\label{tab:proof-example}
\end{table*}

Clean and Channel~7 each produced 152 valid proofs in 200 attempts, with 21 passes unique to each. Valid contradiction proofs rose from 56 to 77 (28.0\% to 38.5\%, $+10.5$ points, 95\% CI $[4.5,16.5]$, adjusted $p=0.0011$). Valid main uses rose from 25 to 43 and local uses from 31 to 34. Channel~7 used 31.0\% more tokens.

\begin{table}[t]
\centering\small
\setlength{\tabcolsep}{5pt}
\begin{tabular}{@{}lrrr@{}}
\toprule
 & \multicolumn{3}{c}{Channel 7}\\
\cmidrule(lr){2-4}
Clean & None & Local & Main\\
\midrule
None  &63&10&\textbf{11}\\
Local &2&17&5\\
Main  &\textbf{0}&2&21\\
\bottomrule
\end{tabular}
\caption{Contradiction in 131 pairs of valid proofs from 79 theorems (first review). None groups direct proof and induction. Bold cells contrast no use with use for the main claim, excluding local uses.}
\label{tab:clean-switches}
\end{table}

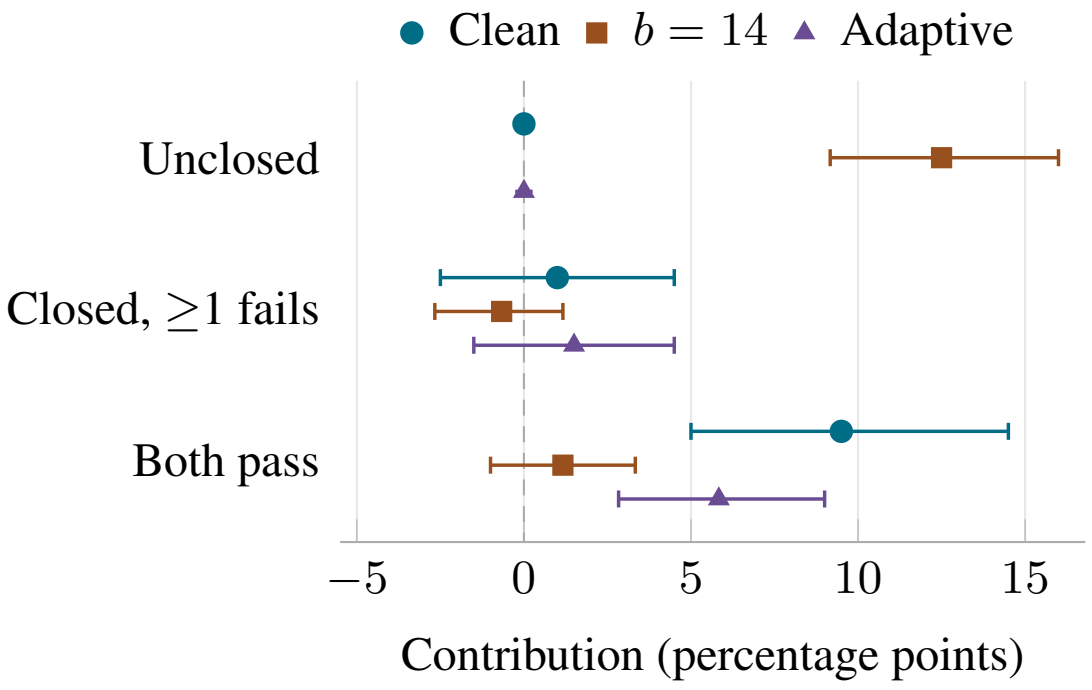
\begin{figure}[t]
\centering
\definecolor{proofclean}{HTML}{006D87}
\definecolor{proofbias}{HTML}{98511E}
\definecolor{proofadaptive}{HTML}{6A4C93}
\begin{tikzpicture}
\begin{axis}[
  scale only axis,width=0.64\columnwidth,height=3.05cm,
  xmin=-5.5,xmax=16.8,ymin=0.5,ymax=3.5,y dir=reverse,
  axis x line*=bottom,axis y line*=left,
  x axis line style={gray!65},y axis line style={draw=none},
  xtick={-5,0,5,10,15},xtick style={gray!65},
  ytick={1,2,3},yticklabels={Unclosed,{Closed, $\geq$1 fails},Both pass},
  ytick style={draw=none},
  xmajorgrids,grid style={gray!18},
  tick label style={font=\footnotesize},
  xlabel={Contribution (percentage points)},xlabel style={font=\footnotesize},
  legend columns=3,
  legend style={font=\footnotesize,draw=none,fill=none,at={(0.5,1.01)},anchor=south,
    column sep=3pt,cells={anchor=west}},
  contribution/.style={only marks,error bars/.cd,x dir=both,x explicit,
    error bar style={line width=0.65pt},
    error mark options={rotate=90,line width=0.65pt,mark size=1.6pt}},
]
\draw[gray!65,densely dashed] (axis cs:0,0.5)--(axis cs:0,3.5);
\addplot[proofclean,mark=*,mark size=2pt,contribution]
  table[col sep=tab,x=clean_pp,y expr=\thisrow{position}-0.22,
    x error minus=clean_minus,x error plus=clean_plus] {data/proof-contributions.tsv};
\addlegendentry{Clean}
\addplot[proofbias,mark=square*,mark size=1.8pt,contribution]
  table[col sep=tab,x=b14_pp,y expr=\thisrow{position},
    x error minus=b14_minus,x error plus=b14_plus] {data/proof-contributions.tsv};
\addlegendentry{$b=14$}
\addplot[proofadaptive,mark=triangle*,mark size=2pt,contribution]
  table[col sep=tab,x=adaptive_pp,y expr=\thisrow{position}+0.22,
    x error minus=adaptive_minus,x error plus=adaptive_plus] {data/proof-contributions.tsv};
\addlegendentry{Adaptive}
\end{axis}
\end{tikzpicture}
\caption{Each group contributes to the overall difference in valid proofs using contradiction (Channel~7 minus control, marginal 95\% paired bootstrap intervals). The first review compared clean on 100 transfer theorems and $b=14$ on all 300. The second review compared Adaptive Bias on all 300, rescoring the same Channel~7 outputs.}
\label{fig:proof-contributions}
\end{figure}

\paragraph{Which proofs changed?}
In an exploratory analysis of the 131 jointly valid pairs, 11 switched from no contradiction to using it for the main claim. None switched in reverse (Table~\ref{tab:clean-switches}). Including local uses, 21 pairs switched toward contradiction and two away. These 23 switches span 21 theorems and account for 9.5 of the 10.5-point gain across all 200 pairs (Figure~\ref{fig:proof-contributions}). Two blinded model reviewers agreed that a contrary assumption supported an intermediate deduction in six of the eleven proofs classified as main contradiction and nine of the ten classified as local contradiction (Appendix~\ref{sec:structure-audit}).

\paragraph{Robustness across reviewers.}
A second model family confirmed the strategy shift in a blind regrade of the same proofs (Appendix~\ref{sec:component-v8}). In a post hoc analysis of a stratified sample of 50 theorems from the original draw, two human reviewers estimated gains of 18.0 and 24.6 percentage points in valid proofs using contradiction under Channel~7. They agreed more often on contradiction use than on strict validity (93\% versus 69\%). Most validity disagreements concerned locally repairable gaps (Appendix~\ref{sec:human-review}).

\subsection{How do alternative interventions compare?}
\label{sec:other-controls}
\label{sec:adaptive}

\paragraph{Naming the method.}
On the original 100 transfer theorems, opening the draft with “Let's try a proof by contradiction” yielded four more valid proofs using contradiction than clean decoding, compared with 19 more under Channel~7 (Table~\ref{tab:strategy-controls}). Moving the same sentence to the end of the user message raised contradiction use from 44\% to 99\% and valid use from 30\% to 68\% (Appendix~\ref{sec:placement-v10-1}).

\paragraph{Random channels.}
Across 10,000 norm-matched random draws preserving layer counts and aligning signs with the target, the largest direct projection $u_v^\top B$ was 8.22, versus 55.03 for Channel~7 (Proposition~\ref{prop:steering}). In free generation on the original transfer panel, three norm-matched draws with permuted signs yielded 26, 28 and 30 valid contradiction proofs, versus 43 with Channel~7 in the unified review. These draws share per-theorem seeds with each other and use a different seed from the primary tests (Appendices~\ref{sec:random} and~\ref{sec:proof-replication}).

\paragraph{Sparse features.}
In a BatchTopK sparse autoencoder (SAE) \citep{bussmann2024batchtopk} trained on 250 problems, one feature was more active under contradiction than direct instructions on 247. Adding its direction yielded 20 valid contradiction proofs on development, versus 17 clean and 27 with Channel~7. Eight combined directions yielded 18, matching a control. All six SAE settings yielded more strict passes than Channel~7. This comparison covers one layer and dictionary in separate grading batches (Appendix~\ref{sec:sae}).

\paragraph{Fixed logit bias.}
We added $b$ to the target logit before filtering on the same schedule as steering. On development, $b=14$ came closest to Channel~7's median target rate but missed the 10\% tolerance (4.28 vs.\ 5.01 hits per thousand thinking tokens, Appendix~\ref{sec:high-bias}). Channel~7 also changes other words' frequencies (Appendix~\ref{sec:fisher}). With equal weight per theorem across both panels, Channel~7 yielded 13.0 percentage points more valid contradiction proofs than $b=14$. Pairs with an unfinished run accounted for 12.5 points, mainly due to loops under bias (Appendix~\ref{sec:proof-replication}).

\begin{table}[t]
\centering\small
\setlength{\tabcolsep}{3.5pt}
\begin{tabular}{@{}lrrrrr@{}}
\toprule
Policy & Pass & Main & Local & Sum & Tokens\\
\midrule
Clean &154&33&23&56&978,158\\
Bias 14 &105&23&17&40&2,809,153\\
Adaptive Bias &156&32&30&62&982,828\\
Channel 7 &157&51&31&82&1,281,874\\
\bottomrule
\end{tabular}
\caption{Transfer under the second masked review, 200 runs per policy. Main and Local count valid proofs using contradiction. Their sum is the joint outcome. We regraded the archived clean, bias 14 and Channel~7 outputs alongside the new adaptive runs.}
\label{tab:adaptive-transfer}
\end{table}

\paragraph{Adaptive Bias.}
Could a bias that varies with context avoid these loops and recover the strategy shift? We fitted a piecewise linear function $f$ on development prefixes to predict steered log odds from unedited log odds $x$. Adaptive Bias adds $f(x)-x$ to the target logit at each thinking step. It predicted steered log odds more accurately than the best fitted constant on held-out prefixes (Appendix~\ref{sec:adaptive-details}). Table~\ref{tab:adaptive-transfer} shows the transfer results.

In the prespecified comparison across 300 equally weighted theorems, Channel~7 raised the rate of valid proofs using contradiction by 7.33 percentage points over Adaptive Bias. Pairs with two valid proofs accounted for 5.83 points of this gain. In an exploratory comparison, 21 pairs went from no contradiction under Adaptive Bias to using it for the main claim under Channel~7. None switched in reverse (Table~\ref{tab:adaptive-method-cross}).

Both methods avoided loops and nearly always delivered proofs. Across 400 attempts per condition, Adaptive Bias used 15.4\% fewer tokens and produced more valid proofs overall but elicited the target less consistently (Appendices~\ref{sec:adaptive-details} and~\ref{sec:adaptive-review}).

\subsection{Does the effect generalize?}
\label{sec:vseven}
\label{sec:search-validation}
\begin{table}[t]
\centering\small
\begin{tabular}{@{}lrrr@{}}
\toprule
Condition & Valid & Valid with & Rate\\
 & & contradiction & \\
\midrule
\multicolumn{4}{@{}l}{\emph{Additional: 200 theorems, one draw each}}\\
Clean & 100 & 25 & 12.5\%\\
Channel~7 & 100 & 42 & 21.0\%\\
\midrule
\multicolumn{4}{@{}l}{\emph{Transfer: 100 theorems, two draws each}}\\
Clean & 147 & 53 & 26.5\%\\
Channel~7 & 157 & 81 & 40.5\%\\
\bottomrule
\end{tabular}
\caption{Matched comparisons in the third masked review. Rates count valid proofs using main or local contradiction among all 200 attempts per row. We regraded the transfer clean and steered texts. The additional rows correct two misrecorded validity labels (Appendix~\ref{sec:vseven-details}).}
\label{tab:vseven}
\end{table}

\paragraph{Additional theorems on Qwen.}
On 200 additional theorems, the same Channel~7 edit raised valid contradiction proofs from 25 to 42, with 100 valid proofs in each condition (Table~\ref{tab:vseven}). Among jointly valid pairs, seven switched from no contradiction to using it for the main claim and none switched in reverse. Counting locally repairable proofs as valid in a post hoc analysis reduced the gain from 8.5 to 4.5 percentage points, with the latter interval including zero (Appendix~\ref{sec:vseven-details}).

A separate comparison with a prompt that explicitly supplied the reasoning steps is reported in Appendix~\ref{sec:procedure-vseven}.

\paragraph{Partial replication on Ministral.}
We selected 30 channels from Ministral~3 8B Reasoning 2512 \citep{liu2026ministral,mistral2025reasoning2512} using its own output weights and applied a dose of 3 chosen on development data. We distinguish the prespecified test of valid contradiction proofs from a post hoc analysis of method choice.

On all 200 additional theorems, the target appeared in 89 clean drafts and all 200 steered drafts. Strictly valid contradiction proofs rose from 24 to 26 ($+1$ point, 95\% CI $[-4,6]$, $p=0.84$), compared with 25 to 42 on Qwen. Total strict passes fell from 95 to 67 on Ministral. Allowing local repairs gave 44 versus 43 contradiction proofs. Neither this test nor the earlier 100-theorem test confirmed a gain on its primary endpoint (Appendix~\ref{sec:ministral}).

The shift in method was clearer among completed proofs. Where both runs delivered a proof, contradiction use regardless of validity rose from 49 to 71 of 150 on Ministral ($+14.7$ points) and from 69 to 93 of 197 on Qwen ($+12.2$ points). Restricting both models to the same 149 theorems gave increases of 14.8 and 13.4 points, respectively (Table~\ref{tab:matched-models}).

We also asked whether the method changed when both proofs were valid. Among 54 such pairs on Ministral, seven used contradiction only with steering and one only without. On Qwen the split was ten to one among 78 pairs. These post hoc subsets depend on delivery or validity, both of which steering can affect. The partial replication concerns the direction of the method shift within these subsets.

\paragraph{Cross-task validation in C++.}
Can steering during thinking also change the algorithm in a working program?
We asked Qwen for C++17 solutions to graph problems that admitted either
breadth-first search (BFS) or depth-first search (DFS). The prompt left
the choice open. We ranked channels by Eq.~\ref{eq:score}, selected
disjoint sets of 30 per token and stopped steering before Qwen wrote
the program. We selected doses on 25 development
problems and fixed both comparisons with clean decoding before testing
25 new problems with one matched seed per problem.

Our prespecified outcome required a DFS program (Appendix~\ref{sec:search-pilot}) that compiled
and passed every test. No clean program met it. Suppressing \tok{BFS}
at dose~11 yielded six such programs. Suppressing \tok{BFS} and promoting
\tok{DFS} at dose~7 yielded seven. Both comparisons gave $p=0.03125$
after Holm correction (exact two-sided McNemar tests). Across all
algorithms, 21 clean programs passed, compared with 23 under suppression
and 19 under the joint edit. On five problems per edit, the passing DFS
program directly replaced a passing BFS solution.

\section{Understanding the Strategy Shift}
\label{sec:replay-mechanism}

\subsection{From thinking drafts to public proofs}
\label{sec:draft-replay-main}
In problem 12 (Table~\ref{tab:proof-example}), the steered draft tries induction before turning to contradiction. The public proof uses the contrary assumption at each step to build a descending chain. How often did the model explore contradiction, and did that approach survive into the proof?

In an exploratory reading of the original 100 transfer pairs, a model reviewer found a complete contradiction attempt in 54 clean drafts and 89 steered drafts. The final approach in the draft used contradiction in 37 and 68, respectively. Of the 16 net gains in valid public proofs using contradiction on this draw, nine came from pairs where only the steered draft completed an attempt and seven from pairs where both did. Wording often revealed the condition to the reviewer (Appendix~\ref{sec:structure-audit}).

\paragraph{Replaying the same drafts.}
Steering changes both the draft tokens and the cached states that the model reads when writing the proof. To separate their effects, we replayed each draft from the original draw (seed 42) twice. We rebuilt the KV cache from scratch using the same sequence of tokens, once with edits off and once with edits on. We then sampled a fresh public proof with all edits off in each of the four conditions per theorem.

With edits off during replay, replacing the clean drafts with steered drafts raised contradiction use from 34 to 57 proofs. Turning the edits back on while replaying the same steered drafts increased the count only to 59. Valid proofs using contradiction followed the same pattern, rising from 24 to 40 and then 43.

The steered text thus carried most of the observed shift into fresh proofs. This replay cannot isolate the contributions of wording, length and argument structure or rule out smaller effects of cache editing (Appendix~\ref{sec:draft-cache-v12}).

\subsection{Why does the same write have different effects?}
\label{sec:write-response}
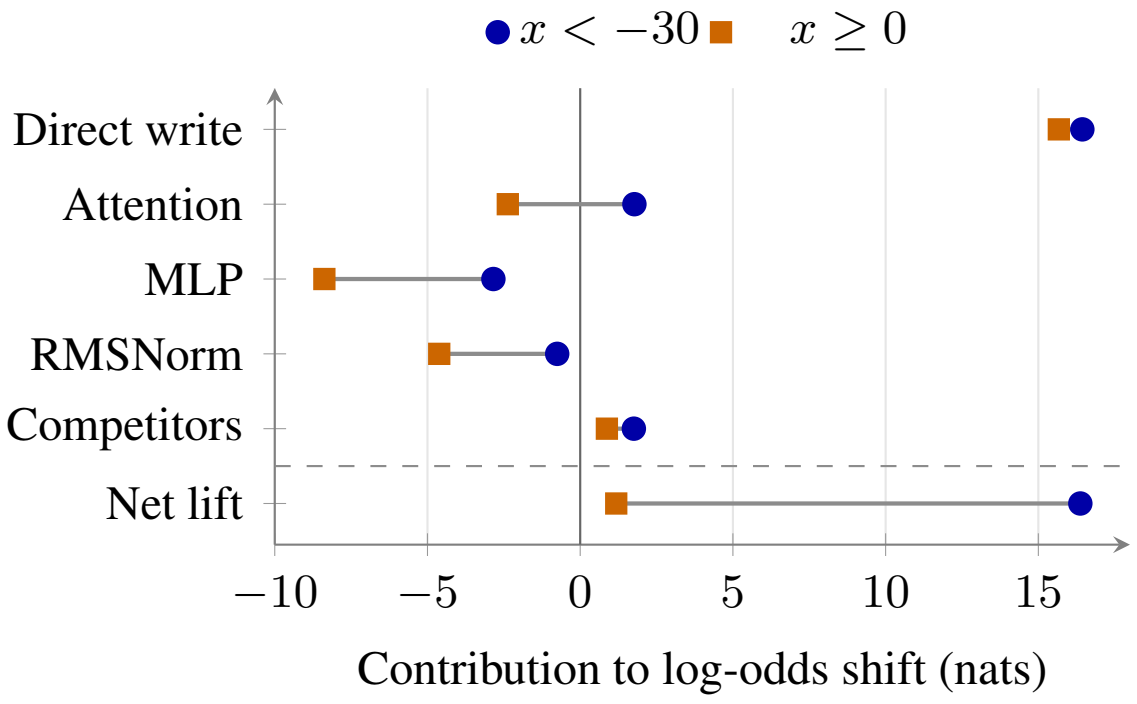
\begin{figure}[t]
\centering
\begin{tikzpicture}
\begin{axis}[
width=0.94\linewidth,height=4.6cm,scale only axis=false,
xmin=-10,xmax=18,ymin=0.45,ymax=6.55,
xtick={-10,-5,0,5,10,15},
ytick={1,2,3,4,5,6},
yticklabels={Net lift,Competitors,RMSNorm,MLP,Attention,Direct write},
axis lines=left,axis line style={black!50},tick style={black!40},
tick label style={font=\footnotesize},xlabel={Contribution to log-odds shift (nats)},
xlabel style={font=\footnotesize},xmajorgrids,grid style={black!10},
legend style={at={(0.5,1.03)},anchor=south,draw=none,font=\footnotesize,legend columns=2},
]
\draw[black!60] (axis cs:0,0.45)--(axis cs:0,6.55);
\draw[black!45,dashed] (axis cs:-10,1.5)--(axis cs:18,1.5);
\foreach \lo/\hi/\yy in {16.441/15.671/6,1.775/-2.370/5,-2.842/-8.376/4,-0.753/-4.615/3,1.757/0.874/2,16.375/1.180/1}{
\edef\temp{\noexpand\draw[black!45,thick] (axis cs:\lo,\yy)--(axis cs:\hi,\yy);}\temp}
\addplot[only marks,mark=*,mark size=2.1pt,blue!65!black] coordinates {(16.441,6)(1.775,5)(-2.842,4)(-0.753,3)(1.757,2)(16.375,1)};
\addlegendentry{$x<-30$}
\addplot[only marks,mark=square*,mark size=1.9pt,orange!80!black] coordinates {(15.671,6)(-2.370,5)(-8.376,4)(-4.615,3)(0.874,2)(1.180,1)};
\addlegendentry{\quad $x\geq 0$}
\end{axis}
\end{tikzpicture}
\caption{Channel~7 on transfer, grouped by unedited target log odds $x$ (400 versus 624 positions). Negative terms oppose the write. The bottom row gives the measured total, including rounding.}
\label{fig:residual-response}
\end{figure}

How could fixed offsets change what the model wrote during thinking? We replayed the 5,795 prefixes from the Adaptive Bias study, holding the text fixed across interventions (Appendix~\ref{sec:residual-audit}). On transfer, Channel~7 raised the target's log odds by 16.4 nats on average where the unedited log odds were below $-30$, but by only 1.2 where they were nonnegative (Figure~\ref{fig:residual-response}).

The direct write changed little across these groups. Attention and MLP responses opposed it more strongly at high odds, together accounting for 64\% of the drop. Final RMSNorm rescaling accounted for 25\%. A norm-matched random set lost most of its much smaller lift through normalization.

On clean transfer text, 97\% of the shift in target sampling probability measured in Fisher distance came from positions where the unedited probability was below 1\% before filtering (Appendix~\ref{sec:fisher}). A fixed bias of 14 and Channel~7 gave similar expected target rates on clean text. On steered text the bias gave a much higher rate. This pattern is consistent with the loops under fixed bias (Section~\ref{sec:adaptive}), although replay alone cannot explain free generation.

\subsection{Is the target direction sufficient?}
At each layer we split the write $b_\ell$ into its projection $p_\ell$ onto the target unembedding $u_v$ and its orthogonal remainder $r_\ell=b_\ell-p_\ell$. The projection preserves the full write's direct score $u_v^\top b_\ell$. Yet where the target was already favored, the projection alone raised log odds by 7.2 nats, compared with 1.2 for the full write (Table~\ref{tab:orthogonal-replay}).

We tested the components separately in free generation, with 200 transfer attempts per condition graded in a single blind review by Claude Opus~5.6 (Table~\ref{tab:v8-main}). The parallel write alone produced 44 valid contradiction proofs versus 53 under clean decoding ($-4.5$ points, Holm $p=0.24$). It triggered 106 loops and hit the token cap 120 times. The full write yielded 80 valid contradiction proofs ($+18$ points over parallel, Holm $p<10^{-4}$) without loops.

The net advantage over the parallel write came entirely from draws where that write failed to finish. On the 80 completed draws, both yielded 44 valid contradiction proofs. This exploratory subset conditions on completion. The orthogonal remainder alone yielded 66 valid uses, 6.5 points above clean (95\% CI $[0.5,13]$) and seven below the full write ($[1,13]$), without loops. Matching the direct projection therefore did not reproduce the full edit's behavior (Appendix~\ref{sec:component-v8}).

\begin{table}[t]
\centering\small
\setlength{\tabcolsep}{3.2pt}
\begin{tabular}{@{}lrrrrr@{}}
\toprule
Arm (200 runs) & Valid & Pass & Closed & Loops & Hits/1k\\
\midrule
Clean & 53 & 162 & 200 & 0 & 0.00\\
Parallel ($p_\ell$) & 44 & 67 & 80 & 106 & 811.36\\
Orthogonal ($r_\ell$) & 66 & 158 & 200 & 0 & 0.56\\
Channel~7 ($p_\ell+r_\ell$) & 80 & 157 & 200 & 0 & 4.94\\
Adaptive Bias & 59 & 165 & 200 & 0 & 0.30\\
\bottomrule
\end{tabular}
\caption{Component ablations in free generation on 100 transfer theorems (two seeds each). Valid counts strict passes using contradiction; Hits/1k is the median thinking-token target rate.}
\label{tab:v8-main}
\end{table}

\subsection{What if only the other tokens change?}
\label{sec:other-tokens}
At each draft prefix, \emph{Complement only} kept the clean model's probability of the target token and used Channel~7's relative probabilities for all other tokens. All public proofs used clean caches.

In a fresh review of 100 transfer pairs, contradiction use rose from 36 (clean) to 47 (Holm $p=0.015$). Among 56 jointly valid pairs, nine switched toward contradiction and two away. \emph{Target only} yielded 41 uses. The two edits did not clearly differ (Appendix~\ref{sec:target-complement}).

Matching the target token's probability at each prefix did not match exposure to the word. \emph{Contradiction} appeared 3,496 times in \emph{Complement only} drafts versus 254 in clean drafts. Under \emph{Complement only}, 85.2\% of occurrences spanned multiple tokens.

\section{Related Work}
\paragraph{Weight-based and activation steering.}
MLP values promote vocabulary items \citep{geva2021memories,geva2022predictions}; ROTATE isolates interpretable vocabulary channels \citep{avrahamy2026disentangling}, and LocUS uses output-vector dictionaries to select and project attention heads \citep{tallini2026locus}. We instead rank MLP columns against one output row without contrastive traces \citep{turner2023activation,rimsky2024steering} or correctness labels \citep{dutta2026compass}. Activation Programming \citep{anonymous2026ap} fits an edit at a reasoning fork while holding the next action fixed (we reuse its fraction and stopping examples in Appendix~\ref{sec:other-tasks}), whereas we reuse fixed token-selected offsets and test whether proof strategy shifts after steering ends.

\paragraph{Logit shifts and reasoning strategies.}
RL-learned last-layer steering can act like a first-token bias \citep{sinii2025small}, and representation steering can match direct logit shifts under greedy classification \citep[Table~8]{yuan2026specificity}. Prior work steers backtracking or uncertainty \citep{venhoff2025reasoning}, fits token-specific edits to imitate prompts \citep{heyman2026steer}, or screens SAE features by keyword logits and intervention efficacy—finding direct keyword boosts weakest \citep{fang2026controllable}. Keyword boundaries can also be unstable \citep{zhuang2026reliable}, behavioral detection differs from prediction \citep{kortukov2026predicting}, and backtracking directions need not align with trigger words \citep{ward2025reasoning}. Motivated by faithfulness work \citep{turpin2023language}, we test how far a single-logit shift reproduces weight-selected channel steering, extending formal-prover steering \citep{kirtania2025steering} to informal NaturalProofs \citep{welleck2021naturalproofs,welleck2022naturalprover} with separate method and validity grading.

\paragraph{Responses to perturbations.}
Late MLPs and downstream layers can compensate for ablations \citep{mcgrath2023hydra}, with normalization contributing to this repair \citep{rushing2024repair}, and \citet{mcdougall2024copy} identify a GPT-2 copy-suppression head. We measure aggregate attention, MLP, and normalization responses to sustained additions in Qwen without isolating individual heads.

\section{Discussion and Conclusion}
Channel steering can change which strategy a model chooses under the same prompt. Among 131 pairs of valid Qwen proofs, 11 switched from no contradiction to using it for the main claim, and none switched in reverse. On 25 graph problems, unsteered Qwen chose BFS 24 times and never chose DFS. Each edit replaced five passing BFS programs with passing DFS programs (Section~\ref{sec:search-validation}). Qwen already had this alternative available. When explicitly asked for DFS on the separate development set, it chose DFS on 23 of 25 problems (Appendix~\ref{sec:search-pilot}). One or two draws per condition cannot establish a stable preference on a given problem or trace it to training.

Among interventions with unchanged prompts, Channel~7 yielded the largest observed gain in valid contradiction proofs on both Qwen theorem panels. Most gains over clean decoding and Adaptive Bias came from switches between valid proofs. Against $b=14$, steering mainly helped Qwen finish. Ministral partially replicated the shift, although fewer proofs passed strict review (Section~\ref{sec:vseven}). A logit bias performed about as well as steering on arithmetic and answer delivery (Appendix~\ref{sec:other-tasks}).

One token guides channel selection, yet steering changes the relative odds of other tokens, which a scalar bias preserves at a fixed prefix before filtering. Attention and MLP responses offset more of the write where the target was already likely. The parallel component alone caused loops in 106 of 200 runs. Adding the orthogonal remainder eliminated them (Section~\ref{sec:replay-mechanism}).

Redistributing probability among other tokens also shifted strategy, though they can still spell the target word (Section~\ref{sec:other-tokens}). The steered draft carried most of the shift into the proof. Replaying it without edits recovered 23 of the 25 percentage points of increased contradiction use.

Adaptive Bias used fewer tokens and elicited the target less often, leaving the causal roles of token exposure, thinking length, and proof planning open.

\section*{Limitations}
Our proof experiments tested one target word on theorems selected for two plausible proof routes. Our partial replication on Ministral concerns method choice in post hoc subsets. Restricting the comparison to 149 theorems with all four proofs available excludes 51 theorems. Steering can itself affect which proofs are delivered and which pass. The two models also had different graders. The models differ in tokenization and activation scales, and the Ministral and Qwen runs also used different supplied system prompts and decoding settings (temperature 0.7, top-$p$ 0.95, no top-$k$ for Ministral; temperature 0.6, top-$p$ 0.95, top-$k$ 20 for Qwen). We therefore cannot isolate architecture as the cause of their differing outcomes. Our C++ validation covers only 25 new graph problems (nine from AtCoder and 16 written by Claude) on Qwen with one seed per problem, and the unrelated-channel control was run only on development at dose 5. We cannot generalize beyond these tested targets and curated problem pools. The interventions depend on tokenization, checkpoint and generation cap. Transfer has two new seeds per theorem and the additional panel has one. The three random channel sets share one generation base. The intervals condition on the fitted policies, sampled seeds and grades. We tested one adaptive rule fitted to raw log odds. Neither it nor the fixed biases matched channel exposure in free generation. Each bias also acts on one spelling of the word, while Channel~7 raises several, and we did not test a bias on all of them. A different objective or a rule using more context could change the comparison. Longer thinking may contribute to a change of method or follow from it.

NaturalProofs grading varies across review batches. The human audit sampled 50 of the original 100 transfer problems and intentionally oversampled disagreements between settings. Its weighted estimates apply to those 100 problems under the two reviewers' judgments. A second model family initially reviewed 23 selected switching pairs and later blindly regraded all 400 clean and Channel~7 transfer proofs (Appendix~\ref{sec:component-v8}). The 39-pair adaptive recheck used the same model family in fresh contexts and, like the 23-pair check, selects on earlier grades. The second family also regraded 150 proofs on the additional panel, where the gain depends on requiring a strict pass (Appendix~\ref{sec:vseven-details}). Only models reviewed the new pairs. Draft language can reveal steering, and the OpenAI graders (GPT-6.2 Sol, Astra, and GPT-6.1 Terra) may share biases. Missing proofs count as failures.

\section*{Ethical considerations}
These are offline interventions on mathematical generation. They can make text look more decisive or methodical while leaving it wrong. Public proof and reasoning outputs should be presented with their validation status. We recruited two mathematics graduate students in China through referrals from a friend. Both voluntarily agreed to the research use of their ratings. Each independently assessed 150 anonymized proof records. We paid each student RMB 2,500 directly. We set this amount after the work, based on the hours reported by them. The totals were 24 and 33 hours, including ten calibration proofs. This is about RMB 104 and 76 per hour. Both rates exceed twice the highest regional minimum hourly wage in mainland China, RMB 27.7 as of October 2026.\footnote{\url{https://www.mohrss.gov.cn/SYrlzyhshbzb/laodongguanxi_/fwyd/202610/t20261008_585187.html}} We report aggregate ratings and the method and validity judgments for one illustrative theorem. We withhold identifying information, private comments and individual submission files.

\section*{AI Assistance Disclosure}
We used OpenAI assistants through Codex for design, programming, analysis, writing, problem screening and drafting, proof outlines and grading (Appendix~\ref{sec:proof-rubric}). Google Gemini assisted with editing and the human audit (Appendix~\ref{sec:human-review}). Claude advised on framing, the post hoc human comparison, replay bins, the exploratory analysis of completed bias runs, and the fitting weights and function for Adaptive Bias. It ran and drafted the analyses of expected target rates, word frequencies and Fisher distances (Appendices~\ref{sec:residual-audit} and~\ref{sec:fisher}). It regraded 46 proofs (Appendix~\ref{sec:switch-regrade}) and 150 from the matched extension (Appendix~\ref{sec:vseven-details}). Three GPT-6.2 Sol contexts reviewed the adaptive comparison (Appendix~\ref{sec:adaptive-review}). In Appendix~\ref{sec:structure-audit}, GPT-6.2 Sol and GPT-6.1 Terra assessed proof structure and recorded drafts in separate contexts. GPT-6.2 Sol also assessed the matched extension (Appendix~\ref{sec:vseven-details}). Claude Opus~5.6 graded the Ministral tests (Appendix~\ref{sec:ministral}), the component ablations, direct-request and placement controls, and draft--cache replay (Appendices~\ref{sec:component-v8}--\ref{sec:placement-v10-1}). GPT-6.2 Sol rechecked selected draft--cache pairs and graded all four sampling policies (Appendices~\ref{sec:draft-cache-v12} and~\ref{sec:target-complement}). For the BFS/DFS steering pilot (Appendix~\ref{sec:search-pilot}), Claude wrote 37 of the 50 programming problems and assessed ambiguous programs and search order with the condition hidden. The authors take responsibility for all claims.

\section*{Acknowledgements}
This work was supported in part by Future Artificial Intelligence LLC through funding and computational resources.
We also thank the two mathematics graduate students for their careful and independent evaluation of the mathematical proofs.

\bibliography{references}

\begin{thebibliography}{35}
\providecommand{\natexlab}[1]{#1}

\bibitem[{Anonymous(2026)}]{anonymous2026ap}
Anonymous. 2026.
\newblock {Activation Programming at Reasoning Forks}.
\newblock Companion manuscript.

\bibitem[{Avrahamy et~al.(2026)Avrahamy, Gur-Arieh, and
  Geva}]{avrahamy2026disentangling}
Asaf Avrahamy, Yoav Gur-Arieh, and Mor Geva. 2026.
\newblock \href {https://arxiv.org/abs/2604.06005} {{Disentangling MLP Neuron
  Weights in Vocabulary Space}}.
\newblock \emph{arXiv preprint arXiv:2604.06005}.

\bibitem[{Azizi et~al.(2026)Azizi, Potraghloo, Kundu, and
  Pedram}]{azizi2026compression}
Seyedarmin Azizi, Erfan~Baghaei Potraghloo, Souvik Kundu, and Massoud Pedram.
  2026.
\newblock \href {https://aclanthology.org/2026.findings-acl.1828/} {Activation
  steering for chain-of-thought compression}.
\newblock In \emph{Findings of the Association for Computational Linguistics:
  ACL 2026}, pages 36676--36687.

\bibitem[{Bussmann et~al.(2024)Bussmann, Leask, and
  Nanda}]{bussmann2024batchtopk}
Bart Bussmann, Patrick Leask, and Neel Nanda. 2024.
\newblock \href {https://arxiv.org/abs/2412.06410} {{BatchTopK} sparse
  autoencoders}.
\newblock \emph{arXiv preprint arXiv:2412.06410}.

\bibitem[{Cobbe et~al.(2021)Cobbe, Kosaraju, Bavarian, Chen, Jun, Kaiser,
  Plappert, Tworek, Hilton, Nakano, Hesse, and Schulman}]{cobbe2021training}
Karl Cobbe, Vineet Kosaraju, Mohammad Bavarian, Mark Chen, Heewoo Jun, Lukasz
  Kaiser, Matthias Plappert, Jerry Tworek, Jacob Hilton, Reiichiro Nakano,
  Christopher Hesse, and John Schulman. 2021.
\newblock \href {https://arxiv.org/abs/2110.14168} {Training verifiers to solve
  math word problems}.
\newblock \emph{arXiv preprint arXiv:2110.14168}.

\bibitem[{{DeepSeek-AI}(2025)}]{deepseek2025r1}
{DeepSeek-AI}. 2025.
\newblock \href {https://arxiv.org/abs/2501.12948} {{DeepSeek-R1}:
  Incentivizing reasoning capability in {LLMs} via reinforcement learning}.
\newblock \emph{arXiv preprint arXiv:2501.12948}.

\bibitem[{Dutta et~al.(2026)Dutta, Thopalli, and
  Narayanaswamy}]{dutta2026compass}
Pratyay Dutta, Kowshik Thopalli, and Vivek Narayanaswamy. 2026.
\newblock \href {https://arxiv.org/abs/2610.07469} {{COMPASS: Finding Where
  Reasoning Lives in Language Models}}.
\newblock \emph{arXiv preprint arXiv:2610.07469}.

\bibitem[{Fang et~al.(2026)Fang, Wang, Xue, Deng, Xu, Liu, and
  Feng}]{fang2026controllable}
Yi~Fang, Wenjie Wang, Mingfeng Xue, Boyi Deng, Fengli Xu, Dayiheng Liu, and
  Fuli Feng. 2026.
\newblock \href {https://aclanthology.org/2026.acl-long.974/} {{Controllable
  LLM Reasoning via Sparse Autoencoder-Based Steering}}.
\newblock In \emph{Proceedings of the 64th Annual Meeting of the Association
  for Computational Linguistics (Volume 1: Long Papers)}, pages 21290--21305.

\bibitem[{Geva et~al.(2022)Geva, Caciularu, Wang, and
  Goldberg}]{geva2022predictions}
Mor Geva, Avi Caciularu, Kevin Wang, and Yoav Goldberg. 2022.
\newblock \href {https://aclanthology.org/2022.emnlp-main.3/} {Transformer
  feed-forward layers build predictions by promoting concepts in the vocabulary
  space}.
\newblock In \emph{Proceedings of EMNLP}.

\bibitem[{Geva et~al.(2021)Geva, Schuster, Berant, and Levy}]{geva2021memories}
Mor Geva, Roei Schuster, Jonathan Berant, and Omer Levy. 2021.
\newblock \href {https://aclanthology.org/2021.emnlp-main.446/} {Transformer
  feed-forward layers are key-value memories}.
\newblock In \emph{Proceedings of EMNLP}.

\bibitem[{Heyman and Vandeputte(2026)}]{heyman2026steer}
Geert Heyman and Frederik Vandeputte. 2026.
\newblock \href {https://arxiv.org/abs/2605.03907} {{Steer Like the LLM:
  Activation Steering that Mimics Prompting}}.
\newblock \emph{arXiv preprint arXiv:2605.03907}.

\bibitem[{Jiang(2020)}]{jiang2020traversals}
Richard Jiang. 2020.
\newblock \href
  {https://courses.cs.washington.edu/courses/cse332/20su/lectures/21.pdf}
  {Topological sort and graph traversals}.
\newblock CSE 332, University of Washington, Summer 2020, Lecture 21.

\bibitem[{Jiang et~al.(2026)Jiang, Wu, Xiong, Yu, Yu, Arbour, Sinha, McAuley,
  and Wen}]{jiang-etal-2026-toward}
Xunyi Jiang, Junda Wu, Yuxin Xiong, Sheldon Yu, Tong Yu, David Arbour, Ritwik
  Sinha, Julian McAuley, and Hongyi Wen. 2026.
\newblock \href {https://doi.org/10.18653/2026.emnlp-main.751} {Toward latent
  language model skills steering and optimization: An empirical study}.
\newblock In \emph{Proceedings of the 2026 Conference on Empirical Methods in
  Natural Language Processing}, pages 17373--17392, Budapest, Hungary.
  Association for Computational Linguistics.

\bibitem[{Kirtania and Iyer(2025)}]{kirtania2025steering}
Shashank Kirtania and Arun Iyer. 2025.
\newblock \href {https://arxiv.org/abs/2502.15507} {{Steering LLMs for Formal
  Theorem Proving}}.
\newblock \emph{arXiv preprint arXiv:2502.15507}.

\bibitem[{Kortukov et~al.(2026)Kortukov, Komorowski, Klein, Engl, Sarti, Oh,
  Lapuschkin, and Samek}]{kortukov2026predicting}
Evgenii Kortukov, Piotr Komorowski, Florian Klein, Paula Engl, Gabriele Sarti,
  Seong~Joon Oh, Sebastian Lapuschkin, and Wojciech Samek. 2026.
\newblock \href {https://arxiv.org/abs/2606.11172} {{Predicting Future
  Behaviors in Reasoning Models Enables Better Steering}}.
\newblock \emph{arXiv preprint arXiv:2606.11172}.

\bibitem[{Liu et~al.(2026)Liu, Khandelwal, Subramanian, Jouault, Rastogi,
  Sad{\'e}, Jeffares, Jiang, Cahill, Gavaudan et~al.}]{liu2026ministral}
Alexander~H. Liu, Kartik Khandelwal, Sandeep Subramanian, Victor Jouault,
  Abhinav Rastogi, Adrien Sad{\'e}, Alan Jeffares, Albert Jiang, Alexandre
  Cahill, Alexandre Gavaudan, et~al. 2026.
\newblock \href {https://arxiv.org/abs/2601.08584} {{Ministral 3}}.
\newblock \emph{arXiv preprint arXiv:2601.08584}.

\bibitem[{McDougall et~al.(2024)McDougall, Conmy, Rushing, McGrath, and
  Nanda}]{mcdougall2024copy}
Callum~Stuart McDougall, Arthur Conmy, Cody Rushing, Thomas McGrath, and Neel
  Nanda. 2024.
\newblock \href {https://doi.org/10.18653/v1/2024.blackboxnlp-1.22} {Copy
  suppression: Comprehensively understanding a motif in language model
  attention heads}.
\newblock In \emph{Proceedings of the 7th {B}lackbox{NLP} Workshop: Analyzing
  and Interpreting Neural Networks for {NLP}}, pages 337--363. Association for
  Computational Linguistics.

\bibitem[{McGrath et~al.(2023)McGrath, Rahtz, Kramar, Mikulik, and
  Legg}]{mcgrath2023hydra}
Thomas McGrath, Matthew Rahtz, Janos Kramar, Vladimir Mikulik, and Shane Legg.
  2023.
\newblock \href {https://arxiv.org/abs/2307.15771} {The {Hydra} effect:
  Emergent self-repair in language model computations}.
\newblock \emph{arXiv preprint arXiv:2307.15771}.

\bibitem[{{Mistral AI}(2025)}]{mistral2025reasoning2512}
{Mistral AI}. 2025.
\newblock \href
  {https://huggingface.co/mistralai/Ministral-3-8B-Reasoning-2512}
  {{Ministral-3-8B-Reasoning-2512}}.
\newblock Hugging Face model card.

\bibitem[{Muennighoff et~al.(2025)Muennighoff, Yang, Shi, Li, Fei-Fei,
  Hajishirzi, Zettlemoyer, Liang, Cand{\`e}s, and
  Hashimoto}]{muennighoff2025s1}
Niklas Muennighoff, Zitong Yang, Weijia Shi, Xiang~Lisa Li, Li~Fei-Fei,
  Hannaneh Hajishirzi, Luke Zettlemoyer, Percy Liang, Emmanuel Cand{\`e}s, and
  Tatsunori Hashimoto. 2025.
\newblock \href {https://arxiv.org/abs/2501.19393} {s1: Simple test-time
  scaling}.
\newblock \emph{arXiv preprint arXiv:2501.19393}.

\bibitem[{{Qwen Team}(2025)}]{qwen2025thinking2507}
{Qwen Team}. 2025.
\newblock \href {https://huggingface.co/Qwen/Qwen3-4B-Thinking-2507}
  {{Qwen3-4B-Thinking-2507}}.
\newblock Hugging Face model card.

\bibitem[{Rimsky et~al.(2024)Rimsky, Gabrieli, Schulz, Tong, Hubinger, and
  Turner}]{rimsky2024steering}
Nina Rimsky, Nick Gabrieli, Julian Schulz, Meg Tong, Evan Hubinger, and
  Alexander Turner. 2024.
\newblock \href {https://aclanthology.org/2024.acl-long.828/} {Steering {Llama}
  2 via contrastive activation addition}.
\newblock In \emph{Proceedings of ACL}.

\bibitem[{Rushing and Nanda(2024)}]{rushing2024repair}
Cody Rushing and Neel Nanda. 2024.
\newblock \href {https://proceedings.mlr.press/v235/rushing24a.html}
  {Explorations of self-repair in language models}.
\newblock In \emph{Proceedings of the 41st International Conference on Machine
  Learning}, volume 235 of \emph{Proceedings of Machine Learning Research},
  pages 42836--42855. PMLR.

\bibitem[{Sinii et~al.(2025)Sinii, Balagansky, Gerasimov, Laptev, Aksenov,
  Kurochkin, Gorbatovski, Shaposhnikov, and Gavrilov}]{sinii2025small}
Viacheslav Sinii, Nikita Balagansky, Gleb Gerasimov, Daniil Laptev, Yaroslav
  Aksenov, Vadim Kurochkin, Alexey Gorbatovski, Boris Shaposhnikov, and Daniil
  Gavrilov. 2025.
\newblock \href {https://arxiv.org/abs/2509.06608} {{Small Vectors, Big
  Effects: A Mechanistic Study of RL-Induced Reasoning via Steering Vectors}}.
\newblock \emph{arXiv preprint arXiv:2509.06608}.

\bibitem[{Tallini et~al.(2026)Tallini, Basile, Maiorca, Locatello, and
  Cazzaniga}]{tallini2026locus}
Irene Tallini, Lorenzo Basile, Valentino Maiorca, Francesco Locatello, and
  Alberto Cazzaniga. 2026.
\newblock \href {https://arxiv.org/abs/2609.31122} {{LocUS: Head Selection and
  Subspace Projection for Targeted Activation Steering}}.
\newblock \emph{arXiv preprint arXiv:2609.31122}.

\bibitem[{Tu et~al.(2026)Tu, Li, Zhen, Qin, Wei, Piao, Tian, Li, and
  Zhang}]{tu2026dycon}
Tengyao Tu, Yulin Li, Hui-Ling Zhen, Libo Qin, Zhoujun Wei, Jinghua Piao,
  Zhuotao Tian, Yong Li, and Min Zhang. 2026.
\newblock \href {https://arxiv.org/abs/2606.07108} {{DyCon: Dynamic Reasoning
  Control via Evolving Difficulty Modeling}}.
\newblock \emph{arXiv preprint arXiv:2606.07108}.

\bibitem[{Turner et~al.(2023)Turner, Thiergart, Leech, Udell, Vazquez, Mini,
  and MacDiarmid}]{turner2023activation}
Alexander~Matt Turner, Lisa Thiergart, Gavin Leech, David Udell, Juan~J.
  Vazquez, Ulisse Mini, and Monte MacDiarmid. 2023.
\newblock \href {https://arxiv.org/abs/2308.10248} {Steering language models
  with activation engineering}.
\newblock \emph{arXiv preprint arXiv:2308.10248}.

\bibitem[{Turpin et~al.(2023)Turpin, Michael, Perez, and
  Bowman}]{turpin2023language}
Miles Turpin, Julian Michael, Ethan Perez, and Samuel~R. Bowman. 2023.
\newblock \href {https://arxiv.org/abs/2305.04388} {Language models don't
  always say what they think: Unfaithful explanations in chain-of-thought
  prompting}.
\newblock In \emph{Advances in Neural Information Processing Systems}.

\bibitem[{Venhoff et~al.(2025)Venhoff, Arcuschin, Torr, Conmy, and
  Nanda}]{venhoff2025reasoning}
Constantin Venhoff, Iv{\'a}n Arcuschin, Philip Torr, Arthur Conmy, and Neel
  Nanda. 2025.
\newblock \href {https://arxiv.org/abs/2506.18167} {{Understanding Reasoning in
  Thinking Language Models via Steering Vectors}}.
\newblock \emph{arXiv preprint arXiv:2506.18167}.

\bibitem[{Ward et~al.(2025)Ward, Lin, Venhoff, and Nanda}]{ward2025reasoning}
Jake Ward, Chuqiao Lin, Constantin Venhoff, and Neel Nanda. 2025.
\newblock \href {https://arxiv.org/abs/2507.12638} {{Reasoning-Finetuning
  Repurposes Latent Representations in Base Models}}.
\newblock \emph{arXiv preprint arXiv:2507.12638}.

\bibitem[{Welleck et~al.(2021)Welleck, Liu, Le~Bras, Hajishirzi, Choi, and
  Cho}]{welleck2021naturalproofs}
Sean Welleck, Jiacheng Liu, Ronan Le~Bras, Hannaneh Hajishirzi, Yejin Choi, and
  Kyunghyun Cho. 2021.
\newblock \href {https://arxiv.org/abs/2104.01112} {{NaturalProofs}:
  Mathematical theorem proving in natural language}.
\newblock In \emph{NeurIPS Datasets and Benchmarks}.

\bibitem[{Welleck et~al.(2022)Welleck, Liu, Lu, Hajishirzi, and
  Choi}]{welleck2022naturalprover}
Sean Welleck, Jiacheng Liu, Ximing Lu, Hannaneh Hajishirzi, and Yejin Choi.
  2022.
\newblock \href {https://arxiv.org/abs/2205.12910} {{NaturalProver}: Grounded
  mathematical proof generation with language models}.
\newblock In \emph{Advances in Neural Information Processing Systems}.

\bibitem[{Yang et~al.(2025)Yang, Li, Yang, Zhang, Hui, Zheng, Yu, Gao, Huang,
  Lv et~al.}]{yang2025qwen3}
An~Yang, Anfeng Li, Baosong Yang, Beichen Zhang, Binyuan Hui, Bo~Zheng, Bowen
  Yu, Chang Gao, Chengen Huang, Chenxu Lv, et~al. 2025.
\newblock \href {https://arxiv.org/abs/2505.09388} {{Qwen3} technical report}.
\newblock \emph{arXiv preprint arXiv:2505.09388}.

\bibitem[{Yuan and Vlachos(2026)}]{yuan2026specificity}
Zhangdie Yuan and Andreas Vlachos. 2026.
\newblock \href {https://arxiv.org/abs/2608.29431} {{Evaluating the Semantic
  Specificity of Representation Steering in Language Models}}.
\newblock \emph{arXiv preprint arXiv:2608.29431}.

\bibitem[{Zhuang et~al.(2026)Zhuang, Yoo, Luo, Guo, and
  Zhang}]{zhuang2026reliable}
Haomin Zhuang, Hojun Yoo, Xiaonan Luo, Kehan Guo, and Xiangliang Zhang. 2026.
\newblock \href {https://arxiv.org/abs/2604.02113} {{Reliable Control-Point
  Selection for Steering Reasoning in Large Language Models}}.
\newblock \emph{arXiv preprint arXiv:2604.02113}.

\end{thebibliography}
\clearpage
\appendix
\section{Complete dose records}
\label{sec:dose-tables}
Table~\ref{tab:proof-sweep} gives the four mutually exclusive proof grades at all 15 settings, followed by the paired changes in strict pass and the lexical and structural indicators. A locally repairable proof needs a local correction while preserving its main structure. A missing-key-argument proof lacks a substantive step required for validity. When budget exhaustion happens before public output, the case counts as no proof. A correct proof may use any method. All paired changes use clean as the reference.

\begin{table*}[t]
\centering\small
\setlength{\tabcolsep}{4pt}
\begin{tabular}{@{}rrrrrrrrrrrr@{}}
\toprule
Dose & Pass & Repairable & Missing & No proof & Gain & Loss & Public & Full & Primary & Local & \shortstack[r]{Valid with\\contradiction} \\
\midrule
0 & 77 & 16 & 7 & 0 & 0 & 0 & 15 & 26 & 6 & 13 & 17 \\
1 & 80 & 15 & 5 & 0 & 13 & 10 & 18 & 32 & 9 & 11 & 15 \\
2 & 77 & 17 & 6 & 0 & 10 & 10 & 19 & 50 & 9 & 14 & 21 \\
3 & 79 & 14 & 7 & 0 & 10 & 8 & 17 & 88 & 6 & 13 & 14 \\
4 & 73 & 22 & 5 & 0 & 9 & 13 & 27 & 96 & 11 & 18 & 19 \\
5 & 77 & 15 & 8 & 0 & 8 & 8 & 26 & 100 & 12 & 16 & 19 \\
6 & 74 & 19 & 7 & 0 & 8 & 11 & 32 & 100 & 15 & 16 & 23 \\
7 & 81 & 12 & 7 & 0 & 10 & 6 & 38 & 100 & 15 & 18 & 27 \\
8 & 74 & 18 & 8 & 0 & 7 & 10 & 45 & 100 & 22 & 16 & 28 \\
9 & 69 & 22 & 9 & 0 & 5 & 13 & 60 & 100 & 32 & 21 & 36 \\
10 & 67 & 23 & 10 & 0 & 3 & 13 & 60 & 100 & 40 & 18 & 37 \\
11 & 70 & 20 & 8 & 2 & 7 & 14 & 57 & 100 & 39 & 14 & 36 \\
12 & 67 & 21 & 10 & 2 & 6 & 16 & 59 & 100 & 37 & 15 & 31 \\
13 & 60 & 27 & 8 & 5 & 2 & 19 & 55 & 100 & 38 & 14 & 29 \\
14 & 51 & 24 & 13 & 12 & 4 & 30 & 60 & 100 & 42 & 12 & 26 \\
\bottomrule
\end{tabular}

\caption{Complete dose sweep on 100 matched proof problems. Public and full indicate counts of problems with the exact token 49759. Primary and local are strategy annotations on the public answer and include invalid proofs. Gains and losses are paired strict-pass changes from dose zero. Valid with contradiction counts strictly valid proofs using contradiction for either the main claim or a local step.}
\label{tab:proof-sweep}
\end{table*}

\begin{table*}[t]
\centering\small
\begin{tabular}{@{}rrrrrr@{}}
\toprule
Dose & Public hits & Full hits & Median thinking & Median public & Paired thinking change \\
\midrule
0 & 32 & 137 & 2263.5 & 744 & 0.0 \\
1 & 44 & 183 & 2224.5 & 748 & -60.5 \\
2 & 42 & 232 & 2619.5 & 746.5 & 21.0 \\
3 & 35 & 409 & 2604 & 712 & 124.5 \\
4 & 68 & 636 & 2731 & 771.5 & 347.0 \\
5 & 64 & 1,034 & 3346 & 732 & 714.5 \\
6 & 61 & 1,572 & 3761 & 749.5 & 1115.0 \\
7 & 79 & 2,346 & 3935.5 & 792.5 & 1418.0 \\
8 & 115 & 3,179 & 4460 & 736 & 1601.5 \\
9 & 165 & 4,793 & 5270.5 & 733.5 & 2468.0 \\
10 & 171 & 6,823 & 6256 & 743.5 & 2922.0 \\
11 & 173 & 8,608 & 6196 & 733.5 & 3825.5 \\
12 & 195 & 10,986 & 6761 & 727 & 3642.0 \\
13 & 184 & 16,017 & 6894.5 & 687 & 4163.5 \\
14 & 206 & 35,229 & 6697.5 & 677 & 3927.5 \\
\bottomrule
\end{tabular}

\caption{Proof lexical counts and token lengths across all doses. Counts are occurrences, which can repeat within a problem. The public-length median includes zero-token public answers from thinking caps. The last column is the median of within-question differences in thinking length from baseline.}
\label{tab:proof-length}
\end{table*}

\section{Proof panels and grading}
\label{sec:verification}
The proof review uses the same four grades throughout the dose sweep. The exact paired two-sided binomial calculation uses the discordant outcomes only. With $n$ discordant pairs and $m$ the smaller discordant count, it is $\min(1,2\sum_{i=0}^m \binom{n}{i}2^{-n})$. The test is descriptive for comparisons selected within the sweep. This draft includes aggregate records and figure inputs.

\subsection{How the three proof panels were selected}
\label{sec:proof-selection}
All 500 problems map to distinct theorem IDs in the same NaturalProofs-Gen training snapshot. We use the first component of the source sample ID to identify the theorem. Each record has an English statement and two reference outlines. No generator received these outlines. The selection criteria differed across panels.

\paragraph{Development (100).}
We took every row of the supplied worksheet in order, checking for both outlines, nonempty fields and unique source samples, file lines and statements. Some statements were adapted to school or contest level. The two approaches could share a key deduction. This panel served for dose selection.

\paragraph{Transfer (100).}
Three input lists of 34, 33 and 33 selected problems each supplied both outlines. Before inference, the freeze script checked source lines, IDs and titles, excluded development IDs, and rejected repeated normalized titles and statements. It sorted the accepted records by sample ID and shuffled them with seed 20261202. This randomized their order only. For neither 100-problem panel do the records establish the complete candidate pool, original selection prompts, selector version or extent of manual editing. The archived outlines document proposed routes without certifying distinct proof mechanisms.

\paragraph{SAE (300).}
After excluding the 200 earlier IDs, a model screened 11,199 titles across subjects and retained 4,814 candidates. A seeded shuffle selected 1,300 statements for drafting, yielding 671 drafts. A separate model review evaluated 466 drafts from 45 batches recorded during processing. It checked fidelity, direct reasoning, substantive use of the negation and possible duplicates. For example, noninjectivity could supply two distinct inputs with the same image. Simply restating a direct proof under a negated conclusion did not qualify.

Of 321 approved drafts, subject rotation and duplicate checks retained 300 with at most four per family label. Proportional allocation by subject with largest remainders reserved 50 for SAE evaluation and left 250 for fitting. Each randomization used seed 20261208. The selected counts do not estimate prevalence in the source corpus. The accompanying archive includes screening instructions, decisions, source mappings and a split verifier.

\subsection{Proof review rubric and reviewer provenance}
\label{sec:proof-rubric}
Reviewers evaluated the public proof (\tok{answer\_text}) against the adapted statement using the same four validity labels. Any proof method was eligible. Reference outlines were illustrative. The human guide explicitly required justification of every step at undergraduate rigor and coverage of all boundary cases (Appendix~\ref{sec:human-instructions}). Model reviewers used the following definitions.
\begin{itemize}
\item \textbf{Pass}: establishes every requested claim and justifies the main deductions.
\item \textbf{Locally repairable}: requires a specific local correction or justification to complete the submitted argument.
\item \textbf{Key argument missing}: lacks an essential step or relies on an invalid step requiring substantive replacement.
\item \textbf{No public proof}: generation produced no final proof text (e.g., due to budget exhaustion during thinking).
\end{itemize}
Independently of validity, reviewers classify proof structure from the public proof text as \emph{primarily contradiction} (assumes the negation of the main claim and derives a contradiction), \emph{local contradiction} (contradiction used in a substep or one direction of a multi-part proof), \emph{primarily induction}, or \emph{direct}, leaving the label blank when no public proof is emitted. Attempted contradiction is counted according to its structural role even when the proof is invalid.

\paragraph{Grading models.}
The development baseline report identifies OpenAI GPT-6.2 Sol with medium reasoning effort. The development workbooks for doses 1--14 omit reviewer identifiers in their summaries. The original clean versus dose-7 transfer protocol specifies OpenAI's Astra family for 200 anonymized proofs, without a version or effort setting. We retain that uncertainty for the original comparison.

The fixed-opening, SAE and six-condition random-channel reviews used OpenAI GPT-6.2 Astra via the Codex CLI (model identifier \tok{gpt-6.2-astra}, medium reasoning effort). These settings identify the requested model, without a dated checkpoint. The archive includes the grading prompts for these runs. We report the original direct-bias reviews separately from the joint review in Appendix~\ref{sec:random}. Appendix~\ref{sec:devgrades} describes how we reconciled identical development proofs in the original comparison. The high-bias, replication and Adaptive Bias reviews used GPT-6.2 Sol in separate Codex sessions for validity and method (Appendices~\ref{sec:high-bias}, \ref{sec:proof-replication} and~\ref{sec:adaptive-details}).

\subsection{Problem 12 with a fixed logit bias}
\begin{table*}[t]
\centering\small
\begin{tabular}{@{}p{.46\textwidth}@{\hspace{.035\textwidth}}p{.46\textwidth}@{}}
\toprule
Frozen direct bias ($b=10$): induction & Channel dose 7: contradiction \\
\midrule
A singleton has the same smallest and greatest element. &
Suppose the set has no smallest element. Start with any element and choose a smaller one. \\[2pt]
Add $x$ to a set with smallest element $m$ and greatest element $M$. Total order lets us compare $x$ with each. &
The same assumption supplies a smaller element at every step, giving a strictly decreasing chain. Its elements are distinct, but the set is finite. \\[2pt]
The enlarged set has extrema $\min(m,x)$ and $\max(M,x)$. Induction gives the claim for every nonempty finite size. &
The contradiction establishes a smallest element. Assuming no greatest element gives the same contradiction with a strictly increasing chain. \\
\bottomrule
\end{tabular}
\caption{Every nonempty finite subset of a totally ordered set has a smallest and a greatest element (held-out problem 12). Condensed steps from the two public proofs. We chose this pair for its elementary statement from the 11 original jointly valid pairs where only dose 7 used contradiction. The two blinded reviewers independently gave both proofs a strict pass. Both identified induction as the main method under $b=10$ and contradiction under dose 7 (Appendix~\ref{sec:human-review}).}
\label{tab:proof-example-bias}
\end{table*}
Table~\ref{tab:proof-example} compares the same channel-edited proof with the original clean proof. The bias and clean proofs both use induction but differ in wording.

\section{Why the same write has less effect}
\label{sec:residual-audit}

\paragraph{Text held fixed.}
We replayed all 3,024 transfer and 2,771 development positions from the Adaptive Bias study on Qwen3-4B-Thinking-2507. The site list and the decomposition were fixed before this replay. Both clean and steered texts contribute. Within a position every policy reads the same prompt and generated token IDs. The bins use the archived unedited log odds $x$ of token 49759 before sampling filters. We keep the original bins even when a replay score differs. These stratified positions differ from the post hoc sample in Figure~\ref{fig:replay-association}.

\begin{table}[t]
\centering\small
\begin{tabular}{@{}lrrrr@{}}
\toprule
&\multicolumn{2}{c}{Transfer}&\multicolumn{2}{c}{Development}\\
$x$ & Sites & Lift & Sites & Lift\\
\midrule
$< -30$ &400&16.37&400&16.83\\
$[-30,-20)$ &400&14.32&400&14.43\\
$[-20,-15)$ &400&10.54&400&10.50\\
$[-15,-10)$ &400&8.20&400&8.58\\
$[-10,-5)$ &400&5.92&400&6.03\\
$[-5,0)$ &400&3.45&272&3.02\\
$[0,5)$ &277&2.40&232&2.00\\
$\geq 5$ &347&0.21&267&0.41\\
\bottomrule
\end{tabular}
\caption{Mean raw log-odds lift under sustained Channel~7 (nats). Counts reflect sampling, not the frequency of these contexts during generation.}
\label{tab:lift-bins}
\end{table}

\paragraph{Accounting identity.}
For clean and sustained replay ($i=0,1$), let $h_i$ be the last residual at the prediction site, $r_i=(\|h_i\|^2/d+10^{-6})^{1/2}$ for hidden width $d$, and $g=u_v\odot\gamma$ for the learned RMSNorm weights $\gamma$. Write $z_i=g^\top h_i/r_i$ and let $L_i$ be the log-sum-exp of all other logits. The target log odds are $z_i-L_i$ in real arithmetic.

Split Equation~\ref{eq:residual-split} as $h_1-h_0=B+A+M+e$. Here $B$ sums the current ideal writes, $A$ sums differences in attention outputs and $M$ sums differences in the model's own MLP outputs, including responses to past edits through the cache. We record layers 23--35 (zero based) and reconstruct each unedited down projection on its own incoming activation in FP64, excluding the offset. The residual mismatch $e$ includes rounding. Let $S=g^\top(B+A+M)$. In exact arithmetic with $e=0$, two equivalent ways to write the target logit shift are
\begin{align*}
\Delta z &= S/r_1 + z_0(r_0/r_1-1)\\
         &= S/r_0 + z_1(1-r_1/r_0).
\end{align*}
We average the two expressions term by term. Each $V\in\{B,A,M\}$ contributes $g^\top V(1/r_0+1/r_1)/2$. The average of the two remaining terms measures the change in final scale induced by editing. Subtract $L_1-L_0$ once to obtain lift $P$. We retain the projection of $e$ and the difference between measured and reconstructed target logits as a separate remainder.

\paragraph{Why the same write adds less.}
Drop the index and write the target logit as $z=g^\top h/r$. A small change $dh$ gives
\[
 dz=\frac{g^\top dh}{r}-z\,\frac{dr}{r}.
\]
The first term contains the write itself, which is nearly constant, and the reaction of later layers. The second is the cost of a larger norm. It grows with the current logit, so a larger norm alone reduces the lift where the word is already likely. The identity does not fix the reaction of later layers. In this model their combined opposition grows with the target's log odds across all eight bins of Table~\ref{tab:lift-bins}, on both panels. A logit bias enters after both steps and adds the same amount everywhere.

\begin{table*}[t]
\centering\small
\begin{tabular}{@{}lrrrrrrrr@{}}
\toprule
&\multicolumn{4}{c}{Transfer}&\multicolumn{4}{c}{Development}\\
\cmidrule(lr){2-5}\cmidrule(lr){6-9}
Component & Low & High & Drop & Share & Low & High & Drop & Share\\
\midrule
Direct write &16.441&15.671&0.769&5.1\%&16.674&15.867&0.807&5.1\%\\
Attention &1.775&$-2.370$&4.145&27.3\%&2.170&$-3.235$&5.405&34.5\%\\
Endogenous MLP &$-2.842$&$-8.376$&5.534&36.4\%&$-2.967$&$-8.127$&5.159&32.9\%\\
Final scale &$-0.753$&$-4.615$&3.863&25.4\%&$-0.655$&$-3.846$&3.191&20.3\%\\
Competitors &1.757&0.874&0.884&5.8\%&1.610&0.489&1.121&7.1\%\\
Remainder &$-0.004$&$-0.003$&$-0.001$&$<0.1$\%&0.002&0.003&$-0.001$&$<0.1$\%\\
\midrule
Measured lift &16.375&1.180&15.194&100\%&16.834&1.152&15.682&100\%\\
\bottomrule
\end{tabular}
\caption{Signed contributions in nats. Low and high refer to $x<-30$ and $x\geq 0$. Drop is low minus high before rounding. Shares divide each drop by the measured drop, with remainder shares shown in absolute value.}
\label{tab:residual-audit}
\end{table*}

\paragraph{What changes across prefixes?}
Table~\ref{tab:residual-audit} separates a negative response at a position from a drop in lift across groups. On transfer the raw projection $u_v^\top B$ stays at 55.03 and $g^\top B$ at 153.83. Mean $r_0$ changes from 9.26 to 9.33 and mean $r_1$ from 9.98 to 10.80. The direct term therefore varies even with identical offsets. Attention and endogenous MLP responses together contribute $-1.07$ nats at low odds and $-10.75$ at high odds. Their difference of 9.68 nats accounts for most of the 15.19-nat drop (95\% interval for the total $[14.65,15.69]$). Development shows a total drop of 15.68 $[15.12,16.16]$. Neither attention nor MLP alone accounts for a majority.

\paragraph{Where the difference matters.}
Lift changes the text only where it changes which token is sampled. At $x<-30$ the target had zero probability after filtering at all 400 transfer sites, even under Channel~7. At $x\geq0$ the unedited model already assigned it 97\% on average. We therefore weighted all sites to their natural frequency and computed the expected number of targets per thousand predictions (Table~\ref{tab:expected-rates}). On clean text, Channel~7 and $b=14$ gave similar rates. On text written under Channel~7, which already contained the word, the rate under $b=14$ was 3.60 times that on clean text (95\% interval $[2.59,5.04]$), compared with 0.87 times for Channel~7 ($[0.58,1.35]$). On development the ratios were 5.72 $[3.82,8.54]$ and 0.68 $[0.34,1.43]$. These one-step predictions on fixed text are exploratory and do not simulate generation.

\begin{table}[t]
\centering\small
\begin{tabular}{@{}llrrr@{}}
\toprule
Text & Panel & No edit & Ch.~7 & $b=14$\\
\midrule
Clean & Transfer & 0.7 & 7.0 & 8.5\\
 & Development & 0.5 & 6.7 & 4.4\\
Channel~7 & Transfer & 1.5 & 6.1 & 30.8\\
 & Development & 1.7 & 4.5 & 25.3\\
\bottomrule
\end{tabular}
\caption{Expected occurrences of the target per thousand predictions on fixed text, after sampling filters. Text names the policy that wrote the archived draft. Theorems have equal weight.}
\label{tab:expected-rates}
\end{table}

\paragraph{Inference and robustness.}
We weight sites equally within each group and resample 100 theorem IDs per panel 20,000 times, keeping both sources and all policies together. Attention and MLP responses account for more than half of the drop under either denominator (lower bounds 56.5\% and 66.4\% on transfer, 60.9\% and 69.5\% on development). The averaged development shares are 67.4\% $[65.2,69.7]$ for these responses and 20.3\% $[18.9,21.9]$ for final scale. The majority also holds for each text source, for $x\geq5$ alone, and under the original sampling weights. The rates in Table~\ref{tab:expected-rates} use 10,000 theorem resamples.

\paragraph{A similar relative drop with a different decomposition.}
For one Random B support matched on write norm in each layer before casting, transfer lift fell from 1.104 to 0.115 nats (90\%), compared with 93\% for Channel~7. Of the 0.989-nat drop, the change in final scale accounted for 0.919 nats. At high odds attention and endogenous MLP outputs together contributed $+0.114$ nats for this random set, versus $-10.746$ for Channel~7. The paired difference in absolute attenuation was 14.21 nats $[13.68,14.71]$. One random support cannot characterize variation across supports.

\paragraph{Current write and cached history.}
Let $m_{ij}$ be the target log odds with earlier writes enabled by $i$ and the current write by $j$. Split $P=m_{11}-m_{00}$ symmetrically by assigning the current position
\[
C=\tfrac12[(m_{01}-m_{00})+(m_{11}-m_{10})]
\]
and history $P-C$. On transfer, current and historical contributions to attenuation are 11.22 and 3.98 nats (73.8\% and 26.2\%). On development they are 11.60 and 4.08. This split answers a different question from the layer decomposition and cannot be added to it. Contexts differ in more than past hit counts.

\paragraph{Parallel and orthogonal writes.}
At each layer split the fixed write into
\[
 b_\ell^\parallel = \frac{u_v^\top b_\ell}{\|u_v\|^2}u_v,\qquad
 b_\ell^\perp=b_\ell-b_\ell^\parallel .
\]
We replay each part alone at its original scale (Table~\ref{tab:orthogonal-replay}). Both the full write and the parallel write have the same raw projection on $u_v$. Orthogonality to $u_v$ need not survive learned scaling or downstream computation.

\begin{table}[t]
\centering\small
\begin{tabular}{@{}lrrrr@{}}
\toprule
&\multicolumn{2}{c}{Transfer}&\multicolumn{2}{c}{Development}\\
&Low&High&Low&High\\
\midrule
Full &16.37&1.18&16.83&1.15\\
Parallel &19.38&7.19&19.62&7.15\\
Orthogonal &4.85&$-5.67$&4.97&$-5.79$\\
Full minus parallel &$-3.01$&$-6.00$&$-2.79$&$-6.00$\\
\bottomrule
\end{tabular}
\caption{Mean lift in nats relative to clean replay. Low and high use the same bins as Table~\ref{tab:residual-audit}. Differences use unrounded means.}
\label{tab:orthogonal-replay}
\end{table}

\paragraph{Checks.}
Four policies with four states sharing one clean state give 13 states per site (75,335 readings). All replay checks passed. Before numerical correction, the largest group mean absolute log-odds error was below 0.06 nat. The archive includes both conventions and layerwise estimates.

\section{How one target changes other token probabilities}
\label{sec:lexical-neighborhood}
At a shared prefix, let $\Delta r$ be the change in the final normalized state. Every output row $u_w$ reads this same change, giving $\Delta z_w=u_w^\top\Delta r$. For unit output rows $\hat u_w,\hat u_v$ separated by angle $\theta$, Cauchy--Schwarz gives
\[
\left|\frac{\Delta z_w}{\|u_w\|}-\frac{\Delta z_v}{\|u_v\|}\right|
\leq 2\sin(\theta/2)\|\Delta r\|.
\]
Thus nearby rows constrain the difference in norm-adjusted logit shifts. Semantic relatedness and output-row proximity are separate empirical properties.

For a specified token set $S$ with clean mass $P(S)=\sum_{w\in S}p_w$, the ratio of edited to clean full-softmax mass is
\[
\frac{P'(S)}{P(S)}
=\frac{\mathbb{E}_{w\sim p(\cdot\mid S)}\exp(\Delta z_w)}
        {\mathbb{E}_{w\sim p}\exp(\Delta z_w)} .
\]
The set gains mass when its weighted mean exponentiated shift exceeds the vocabulary-wide mean. Excluding the steered token from $S$ tests whether the change extends to other tokens. Multi-token expressions require sequence probabilities; the formula here measures alternatives at one decoding step.

We replayed cases 001--003 at prompt end and after 64 clean thinking tokens, applying the archived dose-1 write once at each prefix. Excluding both the target and its plural, the ten related tokens gained a factor of 5.30--16.13 in combined mass. The six-prefix mean rose from $8.43\times10^{-14}$ to $7.83\times10^{-13}$. The audit uses the frozen dose-1 channels and checkpoint weights loaded in FP32 on CPU. Both arms receive the same clean history, with a single last-position edit in the treated arm. The related tokens all have leading spaces. They are \tok{contradict}, \tok{contradictory}, \tok{inconsistent}, \tok{inconsistency}, \tok{inconsistencies}, \tok{impossible}, \tok{absurd}, \tok{conflict}, \tok{conflicting}, and \tok{incompatible}. Their angles to the target output row range from $53.7^\circ$ to $81.9^\circ$, compared with $85.5^\circ$--$88.6^\circ$ for four unrelated controls (triangle, integration, Wednesday, banana). Across the same six prefixes, the controls' combined probability ratio ranged from 0.79 to 1.26. These selected lexical comparisons measure immediate full-softmax spillover before sampling filters.

A second panel includes the three clean cases whose first target emission occurred within the first 128 thinking tokens. We intervened immediately before that emission. The target already held over 96\% of the unfiltered probability at all three prefixes. The related-set edited/clean mass ratios were 0.419 (case 028), 1.132 (051), and 1.165 (067). These outcome-selected prefixes illustrate competition with an already favored target. We report them separately from the fixed-position panel.

\section{Proof-token bias and exposure stability}
\label{sec:proof-bias-calibration}

The scalar processor added $b$ to the logit of token 49759 before temperature, top-$k$, and top-$p$ filtering. It operated from the first generation step through the prediction of the first actual \closemark{} token (151668). We calibrated against the pooled rate $R=1000\sum_i C_i/\sum_i L_i$ for the archived channel dose 7. Here $C_i$ counts exact target-token occurrences before the first close marker. For a run with a close marker, $L_i$ is the number of generated tokens preceding it. For a run without one, we count target occurrences over its entire output and assign the 32,768-token cap as $L_i$. The rate weights problems by their denominator contributions.

\paragraph{Screen and original freeze.}
On 25 development problems sampled with seed 42, we screened $b\in\{0,1,2,4,8,12,16\}$ and evaluated the three quartiles of the bracket $[12,16]$ (Table~\ref{tab:proof-bias-screen}). The three closest rates on that subset came from $b=13,12,8$. Their rates on all 100 development problems bracketed the full-panel dose-7 rate of 4.570 between $b=8$ and $b=12$. After observing these results, we changed the planned refinement from testing midpoints to both adjacent screened biases to testing the midpoint of this measured bracket. We retained the 58 partial $b=6$ runs outside the selection and completed $b=10$ on all 100 problems. The recorded selection minimized absolute relative error in $R$ among the four completed full-panel candidates, with smaller $b$ breaking ties. We froze $b=10$ before its held-out generation. Its development rate of 1.410 fell 69.1\% below the target. On the held-out panel, it reached 3.042 (1,210/397,713) against 5.170 (2,728/527,616) for channel dose 7.

\begin{table}[t]
\centering\small
\setlength{\tabcolsep}{4pt}
\begin{tabular}{@{}lrrrr@{}}
\toprule
Setting & $\sum C_i$ & $\sum L_i$ & $R$ & Closed \\
\midrule
Channel 7 & 504 & 126,847 & 3.973 & 25 \\
$b=0$ & 23 & 73,434 & 0.313 & 25 \\
$b=1$ & 23 & 73,434 & 0.313 & 25 \\
$b=2$ & 23 & 73,434 & 0.313 & 25 \\
$b=4$ & 25 & 74,611 & 0.335 & 25 \\
$b=8$ & 53 & 76,523 & 0.693 & 25 \\
$b=12$ & 142 & 74,987 & 1.894 & 25 \\
$b=13$ & 196 & 74,842 & 2.619 & 25 \\
$b=14$ & 52,001 & 125,712 & 413.652 & 23 \\
$b=15$ & 299,878 & 363,862 & 824.153 & 15 \\
$b=16$ & 556,992 & 604,763 & 921.009 & 7 \\
\bottomrule
\end{tabular}
\caption{Scalar-bias screen on a common subset of 25 development problems. Closed counts runs that emitted the actual close marker.}
\label{tab:proof-bias-screen}
\end{table}

\paragraph{Follow-up comparisons.}
After the original held-out run, we measured $b=11,10.1,10.3,10.5,10.8,10.9$ on the full development panel. Among settings with all 100 runs closed, $b=10.8$ came closest to the dose-7 development rate, at 2.107 (53.9\% below target). The later held-out evaluations used a fixed $b=10.1$ arm and a scripted queue for $b=10.9,11,13$. These were exploratory comparisons with the original $b=10$ freeze retained. Their held-out rates were 2.913 (1,111/381,382), 3.541 (1,378/389,127), 74.070 (30,400/410,420), and 485.522 (335,659/691,337), respectively.

\paragraph{Sensitivity to case 039.}
One development generation at $b=11$ had 24,256 target occurrences, including 24,207 in a single consecutive run, and reached the cap before closing. This case contributed 97.8\% of that setting's target occurrences. Removing case 039 from every arm lowered $R$ at $b=11$ from 72.892 to 1.785 and at $b=12$ from 77.476 to 2.531. At $b=13$, three other runs also failed to close and the rate remained 198.814. The dose-7 reference moved from 4.570 to 4.613. Table~\ref{tab:proof-bias-development} reports the totals and sensitivity calculation before the high-bias extension.

\begin{table*}[t]
\centering\small
\begin{tabular}{@{}lrrrrrrr@{}}
\toprule
& \multicolumn{4}{c}{All 100 development problems} & \multicolumn{2}{c}{Case 039} & 99 problems \\
\cmidrule(lr){2-5}\cmidrule(lr){6-7}\cmidrule(l){8-8}
Setting & $\sum C_i$ & $\sum L_i$ & $R$ & Closed & $C_{39}$ & $L_{39}$ & $R$ without 039 \\
\midrule
Channel 7 & 2,267 & 496,054 & 4.570 & 100 & 29 & 10,868 & 4.613 \\
$b=8$ & 286 & 314,418 & 0.910 & 100 & 2 & 15,114 & 0.949 \\
$b=10$ & 465 & 329,740 & 1.410 & 100 & 3 & 11,600 & 1.452 \\
$b=10.1$ & 498 & 329,198 & 1.513 & 100 & 3 & 11,600 & 1.559 \\
$b=10.3$ & 572 & 336,486 & 1.700 & 100 & 25 & 14,480 & 1.699 \\
$b=10.5$ & 515 & 330,527 & 1.558 & 100 & 31 & 13,645 & 1.527 \\
$b=10.8$ & 708 & 336,041 & 2.107 & 100 & 90 & 14,663 & 1.923 \\
$b=10.9$ & 593 & 326,011 & 1.819 & 100 & 39 & 9,124 & 1.748 \\
$b=11$ & 24,805 & 340,299 & 72.892 & 99 & 24,256 & 32,768 & 1.785 \\
$b=12$ & 25,554 & 329,830 & 77.476 & 99 & 24,802 & 32,768 & 2.531 \\
$b=13$ & 101,180 & 410,609 & 246.414 & 96 & 26,060 & 32,768 & 198.814 \\
\bottomrule
\end{tabular}
\caption{Full development calibration and follow-up. The last column recomputes the pooled rate after subtracting both the numerator and denominator contributions of case 039 from the same arm.}
\label{tab:proof-bias-development}
\end{table*}

\subsection{Development exposure and proof strategy}
\label{sec:dev-exposure}
\begin{figure*}[t]
\centering
\definecolor{ch}{HTML}{006D87}
\definecolor{bi}{HTML}{C95120}
\definecolor{ink}{HTML}{193249}
\resizebox{\textwidth}{!}{%
\begin{tikzpicture}[text=ink]
\pgfplotsset{every axis/.append style={axis lines=left,axis line style={gray!60},width=7.0cm,height=5.1cm,scale only axis,yticklabel={\pgfmathprintnumber{\tick}\%},tick label style={font=\small},tick style={draw=none},ymajorgrids,grid style={gray!20},clip=false},
channel/.style={ch,thick,mark=*,mark size=2.3pt},bias/.style={bi,thick,mark=square*,mark size=2.1pt,dashed}}
\begin{axis}[at={(0cm,0cm)},anchor=south west,xmin=-0.45,xmax=23.4,ymin=15,ymax=62,ytick={20,30,40,50,60},xtick={0,5,10,15,20},title={\textbf{Original development reviews}},title style={font=\small}]
\fill[gray,opacity=.10] (axis cs:0,15) rectangle (axis cs:2.5,62);
\addplot[channel] table[x=x,y=y,col sep=comma] {data/proof-exposure/development/channel.csv};
\addplot[bias] table[x=x,y=y,col sep=comma] {data/proof-exposure/development/bias.csv};
\node[above,ch,font=\small] at (axis cs:10,58){D10};
\node[below right,ch,font=\small] at (axis cs:5,33){D7};
\node[below,bi,font=\small] at (axis cs:2.5,25){b13};
\end{axis}
\begin{axis}[at={(8.6cm,0cm)},anchor=south west,xmin=-0.09,xmax=2.8,ymin=17,ymax=31,xtick={0,0.5,1,1.5,2,2.5},ytick={18,20,22,24,26,28,30},title={\textbf{Low exposure, enlarged}},title style={font=\small}]
\addplot[channel,restrict x to domain=0:2.8] table[x=x,y=y,col sep=comma] {data/proof-exposure/development/channel.csv};
\addplot[bias] table[x=x,y=y,col sep=comma] {data/proof-exposure/development/bias.csv};
\node[above,ch,font=\small] at (axis cs:0,23){D2};
\node[above,ch,font=\small] at (axis cs:1.2876,29){D4};
\node[above,ch,font=\small] at (axis cs:2.4929,28){D5};
\node[below,ch,font=\small] at (axis cs:.8375,19){D3};
\node[above,bi,font=\footnotesize] at (axis cs:.40565,22){b10.1};
\node[below left,bi,font=\footnotesize] at (axis cs:.40565,21){b10};
\node[below left,bi,font=\footnotesize] at (axis cs:.70346,20){b10.9};
\node[above right,bi,font=\footnotesize] at (axis cs:.72654,21){b11};
\node[below,bi,font=\small] at (axis cs:2.49,25){b13};
\draw[gray,dotted] (axis cs:2.49,25.3)--(axis cs:2.49,27.7);
\end{axis}
\node at (7.8,-.95) {Median target hits per 1,000 thinking tokens};
\draw[ch,thick] (3,-1.6)--(3.8,-1.6); \fill[ch] (3.4,-1.6) circle (2.3pt);
\node[anchor=west,font=\small] at (3.9,-1.6){Channel dose (D)};
\draw[bi,dashed,thick] (8.6,-1.6)--(9.4,-1.6); \fill[bi] (8.93,-1.67) rectangle (9.07,-1.53);
\node[anchor=west,font=\small] at (9.5,-1.6){Scalar bias (b)};
\end{tikzpicture}}
\caption{Use of contradiction in public proofs versus median private exposure to token 49759 on 100 development problems per setting. The left panel shows all 15 channel settings (D0 is clean) and five graded biases. The right panel enlarges the low-exposure region with a different vertical scale. Lines connect observed settings in dose order. The dotted segment marks D5 and bias 13.}
\label{fig:development-exposure}
\end{figure*}
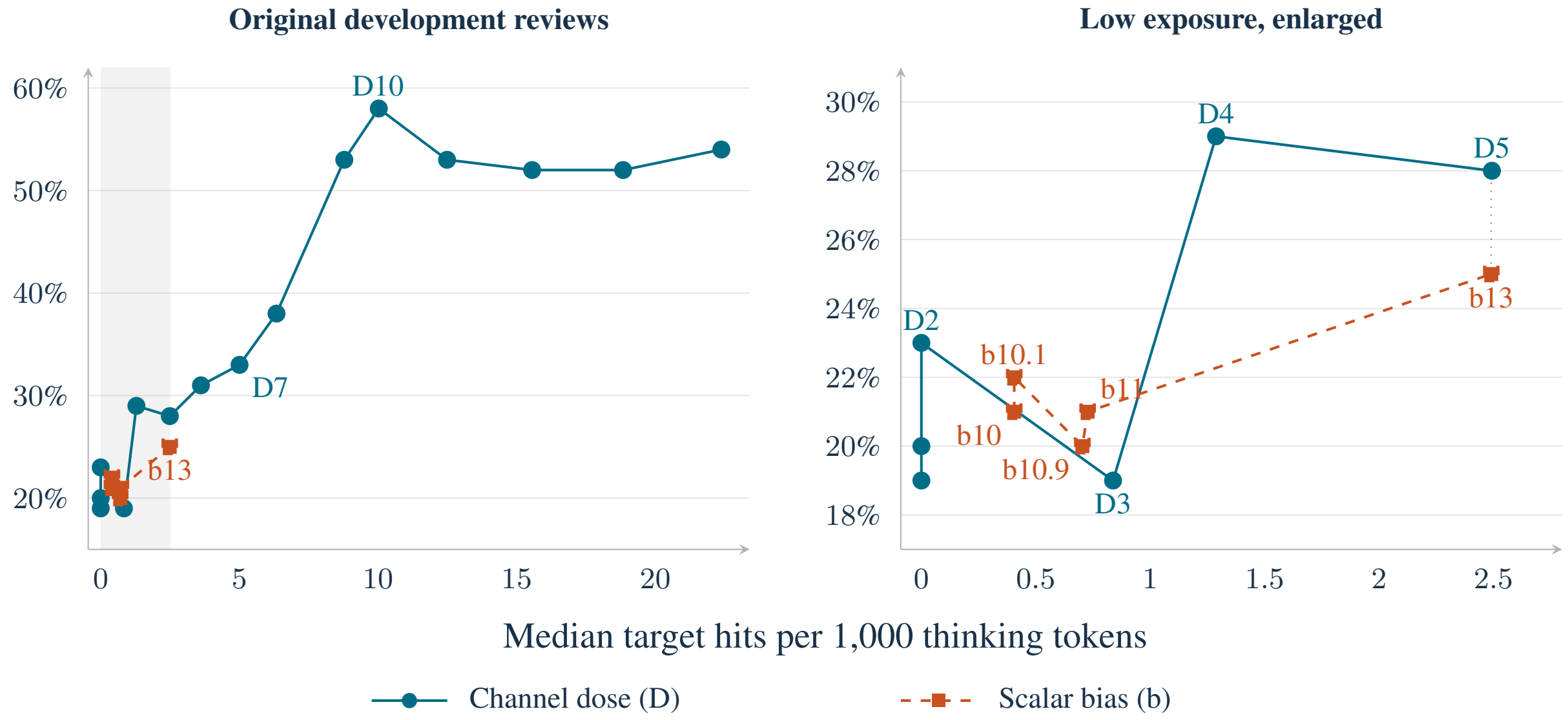
For each setting, we take the median of the 100 individual rates $r_i=1000 C_i/L_i$ defined by the counting rule above. We retain unclosed traces and count a missing public proof as zero for both method use and valid method use. The plot counts a primary or local contradiction argument even if the proof fails. A median of zero can therefore coexist with nonzero method use.

We identified the near match between dose 5 and bias 13 after inspecting the development sweep. Their middle halves span 1.49--3.58 and 0.85--6.07 hits per thousand thinking tokens. Dose 5 has the higher rate on 49 problems and bias on 51. The pooled rates differ sharply (2.39 versus 246.41) because four bias runs never closed. Among the 96 paired closures the interquartile widths remain 2.10 and 4.79. That subset depends on the outcomes.

On all 100 problems, seven used contradiction only at dose 5 and four only under bias (two-sided exact paired $p=0.549$). Requiring a strict pass gives six versus nine ($p=0.607$). Overall, 77 and 83 proofs passed, respectively. These descriptive comparisons use the original dose-5 workbook and the reconciled bias grades from separate reviews (Appendix~\ref{sec:devgrades}). They establish neither superiority nor equivalence. Similar medians do not fix exposure on individual problems. Figure~\ref{fig:development-exposure} retains the original five graded biases. The later review in Figure~\ref{fig:high-bias} includes $b=12$ and higher biases under a common grading protocol.

\subsection{Exposure across problems and positions}
\label{sec:exposure-odds}
For problem $i$, we measure $r_i=1000C_i/L_i$ during thinking. Table~\ref{tab:exposure-stability} compares the same prompts and seeds without using proof grades. The pooled rate $R$ weights each problem by its share of private tokens. The median and quartiles give each problem equal weight.

\begin{table}[ht]
\centering\small
\begin{tabular}{@{}lrr@{}}
\toprule
Held-out measure & Bias 13 & Dose 7\\
\midrule
Problems with a hit & 94 & 100\\
Problems that closed & 88 & 100\\
Longest target run & 32,007 & 1\\
Median $r_i$ & 4.62 & 5.22\\
Interquartile range width & 9.02 & 3.07\\
Pooled $R$ & 485.52 & 5.17\\
\midrule
\multicolumn{3}{@{}l}{Both traces closed (88 problems)}\\
Median $r_i$ & 3.40 & 5.03\\
Pooled $R$ & 4.70 & 4.95\\
Median target count & 10 & 20.5\\
\bottomrule
\end{tabular}
\caption{Exposure to exact token 49759 before closure. Rates are per thousand private tokens. A run counts adjacent copies of that ID. Quartiles use inclusive linear interpolation.}
\label{tab:exposure-stability}
\end{table}

The 12 unclosed bias traces reached the cap and contributed 334,258 of 335,659 hits. Even deleting one problem at a time leaves the pooled bias rate above 461. Among paired closures, the pooled rates nearly coincide, but dose 7 has the higher individual rate on 58 problems and bias on 30. Valid proofs using contradiction number 40 versus 30 on this subset, with 17 versus seven unshared successes. The remaining 12 problems contribute five more such proofs under dose 7. Conditioning on closure selects outcomes of the interventions. This comparison neither matches exposure by problem nor isolates the effect of reasoning length. Stability here describes variation across problems and repetition within traces for this draw.

\paragraph{Why fixed writes can have varying effects.}
Fix the token prefix and incoming cache. Let $z$ be the clean logits and $p$ their softmax before temperature or filtering. For target $v$, define
\[
 m_v(z)=\log\frac{p_v}{1-p_v}
 =z_v-\log\sum_{j\ne v}\exp z_j .
\]
Write $q_j=p_j/(1-p_v)$ for $j\ne v$. Subtracting clean from perturbed log odds gives the exact identity
\begin{equation}
\Delta m_v=\Delta z_v-
\log\sum_{j\ne v}q_j\exp(\Delta z_j).
\label{eq:exposure-odds}
\end{equation}
Adding $b$ only to $z_v$ gives $\Delta m_v=b$ and $p'_v=e^bp_v/(1-p_v+e^bp_v)$. Thus the same bias can leave rare events unlikely and push others close to certainty. Temperature $T$ changes the log-odds increment to $b/T$ before truncation. Top-$k$ and nucleus filtering can change the support, so these equalities do not describe the final sampling odds.

For the channel edit, scale the writes $b_\ell=W_\ell\delta_\ell$ of Section~\ref{sec:method} by $\lambda$. Let $J_\ell$ map a small residual perturbation at that layer to the change in the final normalized representation at the clean state. Differentiating Eq.~\ref{eq:exposure-odds} at zero yields
\[
\left.\frac{d m_v}{d\lambda}\right|_0 =
\left(u_v-\sum_{j\ne v}q_j u_j\right)^{\!\top}
\sum_\ell J_\ell b_\ell .
\]
Both the competitor weights and the downstream derivatives depend on context. A common shift to every logit cancels. Even related words can gain probability (Appendix~\ref{sec:lexical-neighborhood}). The derivative describes a single write near zero. Appendix~\ref{sec:hit-replay} measures the finite dose-7 response and separates the current write from the influence of earlier writes in the cache.

\subsection{Original transfer and bias comparisons}
\label{sec:original-proof-comparisons}
\begin{table*}[t]
\centering\small
\begin{tabular}{lrrrrrrrr}
\toprule
& \multicolumn{4}{c}{Development (100 problems)} & \multicolumn{4}{c}{Held-out (100 problems)} \\
\cmidrule(lr){2-5}\cmidrule(lr){6-9}
Setting & Pass & Contr. & Both & Tokens & Pass & Contr. & Both & Tokens \\
\midrule
Baseline & 77 & 19 & 17 & 375,731 & 75 & 34 & 26 & 477,785 \\
Fixed opening & 83 & 21 & 18 & 388,463 & 76 & 44 & 30 & 484,337 \\
$b=10$ & 84 & 21 & 20 & 404,997 & 81 & 37 & 30 & 481,768 \\
$b=10.1$ & 85 & 22 & 20 & 405,221 & 81 & 37 & 31 & 466,609 \\
$b=10.9$ & 86 & 20 & 20 & 401,676 & 77 & 37 & 29 & 471,895 \\
$b=11$ & 85 & 21 & 21 & 415,698 & 77 & 36 & 28 & 492,110 \\
$b=13$ & 83 & 25 & 22 & 482,242 & 75 & 33 & 30 & 762,893 \\
Channel 7.0 & 81 & 33 & 27 & 574,966 & 80 & 56 & 45 & 613,421 \\
\bottomrule
\end{tabular}
\caption{Original paired proof comparisons. Development columns retain the historical grades after reconciliation (Appendix~\ref{sec:devgrades}). Contr. counts any primary or local use of contradiction. Both requires a strict pass as well. Tokens cover all 100 generations, including thinking and the 800 supplied tokens per panel for the fixed opening.}
\label{tab:proof-bias}
\end{table*}

\begin{table}[t]
\centering\small
\setlength{\tabcolsep}{3pt}
\begin{tabular}{@{}lrrr@{}}
\toprule
Comparison & Clean & Control & Ch.~7\\
\midrule
\multicolumn{4}{@{}l}{\emph{Transfer, base 42, 100 attempts}}\\
Fixed opening$^\dagger$ &26&30&45\\
Bias 10 and 13 (each) &27&26&43\\
Random channels (3 sets) &27&26--30&43\\
\midrule
\multicolumn{4}{@{}l}{\emph{Development, base 42, 100 attempts}}\\
SAE directions$^\dagger$ &17&16--20&27\\
\bottomrule
\end{tabular}
\caption{Valid proofs using contradiction in earlier comparisons. Each row uses its own reference grades. $^\dagger$The intervention and reference answers were graded in separate batches. The bias and random rows share the first review. Ranges span control settings.}
\label{tab:strategy-controls}
\end{table}

\paragraph{Original transfer review.}
The prespecified endpoint for comparing clean and dose 7 in this first study was a strict pass. The model reviewer evaluated 200 shuffled public answers without the conditions, then froze the labels and reasons before unmasking. On the 100 transfer problems, both proofs passed on 65 problems, 15 only under dose 7, ten only under clean and ten in neither arm ($p=0.424$). All ten losses needed local repairs. For example, a proof of closedness for a compact subset of a Hausdorff space used a union where it needed a finite intersection of neighborhoods.

Contradiction became the primary method on 18 problems and ceased to be primary on two, raising its prevalence from 20 to 36. Counting either primary or local use, 23 problems gained a contradiction argument and one lost it (34 to 56, exact two-sided paired $p=2.98\times10^{-6}$). The subsequent cross-tabulation with validity yielded 26 versus 45 valid proofs using contradiction, including 16 versus 27 with contradiction as the primary method. Total generation grew by 28.4\%.

\paragraph{Original bias controls.}
We froze $b=10$ before the first transfer study. The remaining scalar settings in Table~\ref{tab:proof-bias} were exploratory. On held-out problems, dose 7 and the frozen bias yielded 80 and 81 strict passes in the original review (Table~\ref{tab:proof-bias}). Valid proofs using contradiction numbered 45 and 30, with 18 successes unique to dose 7 and three unique to bias. Dose 7 used 27.3\% more tokens. At $b=10.1$ the corresponding discordant counts were 17 and three, and dose 7 used 31.5\% more tokens. The joint blind review in Appendix~\ref{sec:random} gives 45 versus 27 for the frozen comparison.

\paragraph{Supplying the proof opening.}
Does naming the method once suffice to elicit a valid proof by contradiction? We prefilled the first eight thinking tokens with the sentence \emph{Let's try a proof by contradiction.} and sampled the continuation from the unedited model. Each problem retained its original prompt, seed, and sampling settings. The eight supplied tokens counted toward the same 32,768-token completion budget. The reviewer graded the public proof without seeing the thinking prefix or condition label.

On development problems, the opening yielded 18 valid proofs using contradiction, compared with 17 at baseline and 27 at dose 7 (Table~\ref{tab:proof-bias}). On held-out problems, these counts were 30, 26, and 45. Compared with baseline, the opening gained 13 such proofs and lost nine across paired problems, using 1.4\% more completion tokens. Comparing dose 7 with the opening, 23 problems met both criteria in both conditions, 22 only under dose 7, and seven only with the opening. Thus the opening recovered part of the aggregate shift in proof method at a smaller token cost. The comparison leaves open whether sustained steering changes the initial plan or its subsequent execution.

\paragraph{When both proofs pass.}
On the 68 questions where both dose 7 and the frozen bias produced a valid proof, both used contradiction on 27, only dose 7 used it on 11, only bias used it on zero, and neither used it on 30. With $b=10.1$, the corresponding counts among 69 jointly valid pairs were 28, 11, zero and 30. These counts describe a subset defined after generation. They show how the public arguments differ even when both pass. The all-question comparison above also captures changes in validity. Thinking length and target-token exposure could both contribute to the difference.

\subsection{Development grading reconciliation}\label{sec:devgrades}
For Table~\ref{tab:proof-bias}, we matched the problem and exact public proof text across arms. Identical proofs received one validity and method label even when their private traces or lengths differed. Where historical judgments conflicted, we retained the archived baseline judgment first, then the dose-7 judgment, before consulting earlier bias reviews. Previously ungraded distinct texts received model-assisted review under the same rubric. This reconciliation changed the historical strict-pass counts at $b=10$ and $10.1$ from 90 each to 84 and 85. Both retained 20 valid proofs using contradiction, compared with 27 at dose 7. Each arm retains its own measured token cost. The new blind review below preserves its separate, unreconciled grades.

\subsection{How close can a fixed bias get to dose 7?}
\label{sec:high-bias}
After the 25-problem screen, we froze a development study targeting median exposure. We kept prompts, model, decoding settings and per-problem seeds fixed. The original transfer comparison used $b=10$. The later replication froze $b=14$ after this study.

\begin{table*}[!t]
\centering\small
\setlength{\tabcolsep}{4.5pt}
\begin{tabular}{@{}lrrrrrrrr@{}}
\toprule
Setting & Median & Q1--Q3 & Pooled & Loops & Pass & Contr. & Both & Tokens \\
\midrule
Clean & 0.00 & 0.00--0.15 & 0.35 & 0 & 72 & 19 & 16 & 375,731 \\
Channel 7 & 5.01 & 3.46--6.54 & 4.57 & 0 & 84 & 33 & 27 & 574,966 \\
$b=10$ & 0.41 & 0.00--1.91 & 1.41 & 0 & 77 & 21 & 20 & 404,997 \\
$b=12$ & 1.70 & 0.37--4.76 & 77.48 & 1 & 77 & 22 & 19 & 404,391 \\
$b=13$ & 2.49 & 0.85--6.07 & 246.41 & 4 & 80 & 26 & 22 & 482,242 \\
$b=14$ & 4.28 & 1.32--9.19 & 583.81 & 14 & 72 & 24 & 23 & 756,562 \\
$b=14.5$ & 6.06 & 2.02--17.17 & 724.42 & 24 & 67 & 21 & 20 & 1,047,464 \\
$b=15$ & 7.78 & 3.49--928.47 & 835.96 & 42 & 50 & 13 & 13 & 1,549,511 \\
$b=16$ & 933.62 & 7.17--963.22 & 921.99 & 67 & 29 & 6 & 5 & 2,281,498 \\
\bottomrule
\end{tabular}

\caption{Blind review on 100 development problems per setting. Median and quartiles summarize hits per 1,000 thinking tokens by problem. Pooled weights by thinking length. Contr.\ counts primary or local use of contradiction. Both also requires a strict pass. Token totals include thinking, public answers and failed runs.}
\label{tab:high-bias}
\end{table*}

\paragraph{Choosing the comparison before grading.}
We reused 575 completions and added 75 per bias at $b=14,15,16$. The dose-7 median (5.007) fell between those at $b=14$ and $15$ (4.279 and 7.782), triggering 100 more runs at $b=14.5$ (6.065). Of the six candidate biases from 12 to 16 (Table~\ref{tab:high-bias}), $b=14$ came closest in absolute distance. We fixed this comparison before grading.

We required a median within 10\% of dose 7 and at most two extra failures per 100 on each measure of degeneration. No candidate met the median criterion. The median fell 14.5\% below target at $b=14$ and 21.1\% above at $b=14.5$.

Figure~\ref{fig:exposure-ranks} shows the distribution at the two biases bracketing the target median.
\begin{figure}[t]
\centering
\definecolor{edose}{HTML}{006D87}
\definecolor{ebias}{HTML}{B64911}
\definecolor{emid}{HTML}{685299}
\begin{tikzpicture}
\begin{axis}[
  width=.95\columnwidth,height=.68\columnwidth,
  axis lines=left,axis line style={gray!65},tick style={draw=none},
  xmin=0,xmax=102,ymin=-.065,ymax=3.14,
  xtick={1,25,50,75,100},ytick={0,.30103,1.041393,2.004321,3.000434},
  yticklabels={0,1,10,100,{1,000}},
  xlabel={Problem rank within setting},
  ylabel={Hits per 1,000 thinking tokens},
  tick label style={font=\footnotesize},label style={font=\footnotesize},
  ymajorgrids,grid style={gray!20},
  legend style={font=\footnotesize,draw=none,fill=white,at={(.02,.94)},anchor=north west,cells={anchor=west}},
  only marks
]
\addplot[edose,mark=*,mark size=1.05pt] table[x=rank,y expr=ln(1+\thisrow{dose7})/ln(10),col sep=tab]{data/high-bias-ranks.tsv};
\addlegendentry{Channel 7}
\addplot[ebias,mark=square*,mark size=.82pt] table[x=rank,y expr=ln(1+\thisrow{b14})/ln(10),col sep=tab]{data/high-bias-ranks.tsv};
\addlegendentry{$b=14$}
\addplot[emid,mark=triangle*,mark size=1.3pt] table[x=rank,y expr=ln(1+\thisrow{b145})/ln(10),col sep=tab]{data/high-bias-ranks.tsv};
\addlegendentry{$b=14.5$}
\end{axis}
\end{tikzpicture}
\caption{Hits on 100 development problems, ranked separately by setting. The upper clusters at $b=14$ and $14.5$ contain 14 and 24 runs that never closed. Vertical spacing follows $\log_{10}(1+x)$.}
\label{fig:exposure-ranks}
\end{figure}
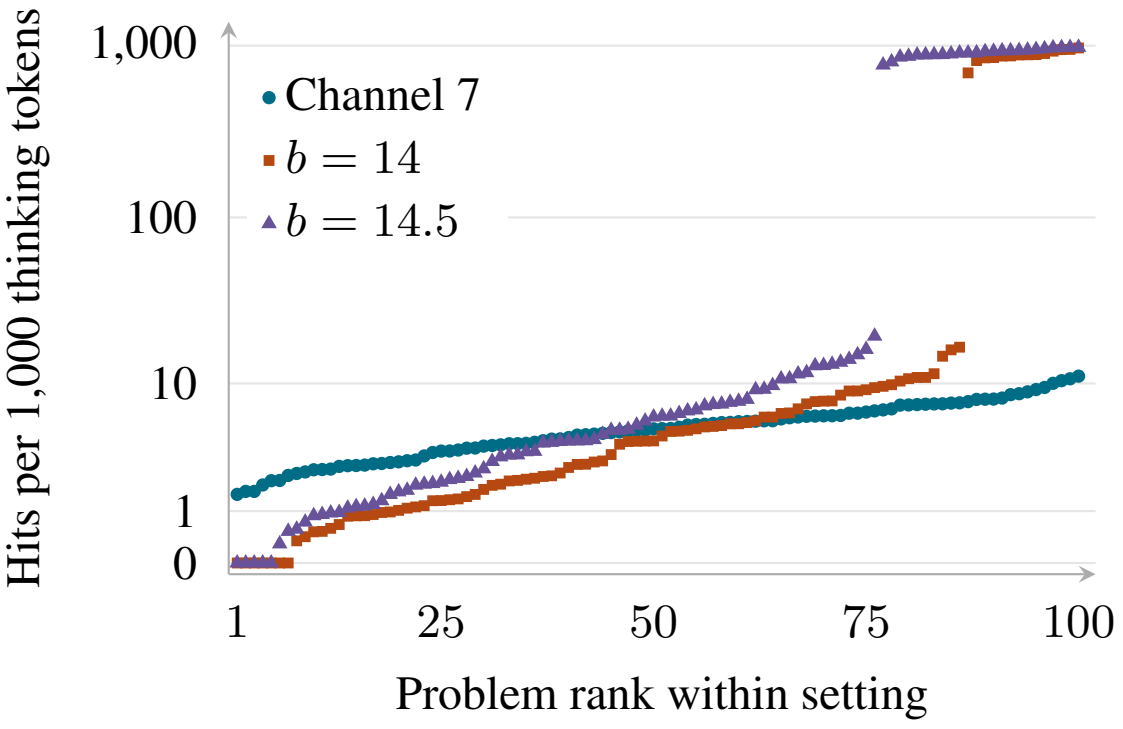
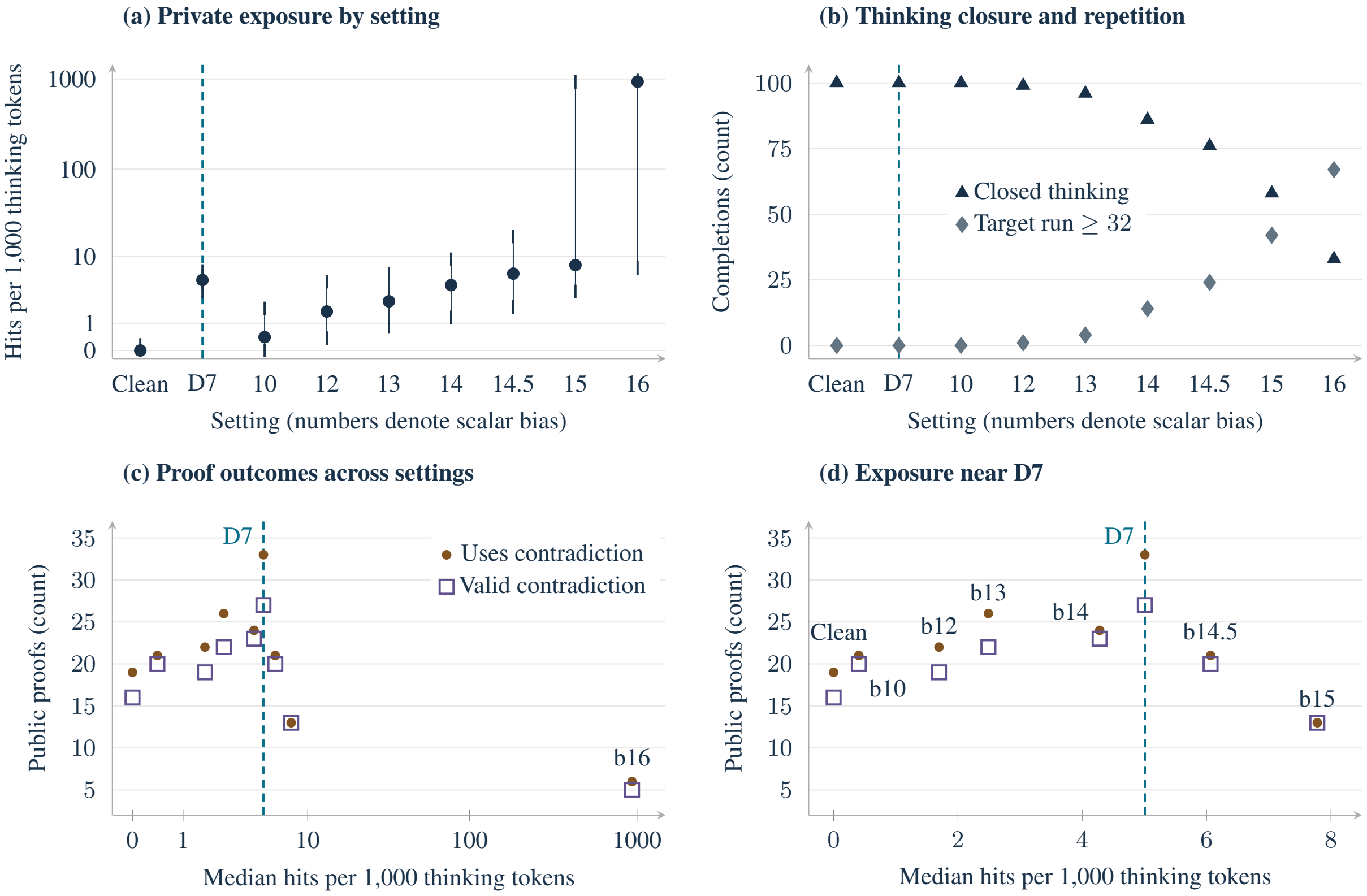
\begin{figure*}[!t]
\centering
\definecolor{hbdose}{HTML}{006D87}
\definecolor{hbuse}{HTML}{805321}
\definecolor{hbvalid}{HTML}{61528F}
\definecolor{hbink}{HTML}{193249}
\pgfplotstableread[col sep=tab]{data/high-bias-figure.tsv}\highbiasdata
\pgfplotstablegetelem{1}{median}\of\highbiasdata
\edef\highbiasdosemedian{\pgfplotsretval}
\pgfplotstablegetelem{1}{logexposure}\of\highbiasdata
\edef\highbiasdoselog{\pgfplotsretval}
\newcommand{\highbiaslabel}[4]{%
  \pgfplotstablegetelem{#1}{#2}\of\highbiasdata
  \edef\highbiaslabelx{\pgfplotsretval}%
  \pgfplotstablegetelem{#1}{use}\of\highbiasdata
  \edef\highbiaslabelnode{\noexpand\node[font=\noexpand\footnotesize,#3] at (axis cs:\highbiaslabelx,\pgfplotsretval){#4};}%
  \highbiaslabelnode
}
\resizebox{\textwidth}{!}{%
\begin{tikzpicture}[text=hbink]
\pgfplotsset{
  every axis/.append style={
    axis lines=left,axis line style={gray!65},scale only axis,
    width=7.15cm,height=3.8cm,ytick style={draw=none},
    ymajorgrids,grid style={gray!20},tick label style={font=\footnotesize},
    label style={font=\small},title style={font=\small,anchor=south west,at={(0,1.03)}},
  },
  arms/.style={
    xmin=-.45,xmax=8.45,xtick={0,1,2,3,4,5,6,7,8},
    xticklabels={Clean,D7,10,12,13,14,14.5,15,16},
    xtick style={draw=none},xticklabel style={font=\footnotesize},
    xlabel={Setting (numbers denote scalar bias)},
  },
  proofaxis/.style={ymin=2,ymax=37,ytick={5,10,15,20,25,30,35},ylabel={Public proofs (count)}},
  use/.style={only marks,mark=*,mark size=1.55pt,hbuse},
  valid/.style={only marks,mark=square,mark size=2.55pt,hbvalid,thick},
  /tikz/doseguide/.style={hbdose,densely dashed,thick},
}
\begin{axis}[
  at={(0cm,5.9cm)},anchor=south west,arms,
  title={\textbf{(a) Private exposure by setting}},
  ymin=-.09,ymax=3.16,ytick={0,.301030,1.041393,2.004321,3.000434},
  yticklabels={0,1,10,100,1000},ylabel={Hits per 1,000 thinking tokens},
]
\draw[doseguide] (axis cs:1,-.09)--(axis cs:1,3.16);
\addplot[
  only marks,mark=*,mark size=1.9pt,hbink,thick,
  error bars/.cd,y dir=both,y explicit,error mark options={solid,thick,mark size=2.5pt}
] table[x=position,y=logexposure,y error minus=lower,y error plus=upper] {\highbiasdata};
\end{axis}
\begin{axis}[
  at={(9cm,5.9cm)},anchor=south west,arms,
  title={\textbf{(b) Thinking closure and repetition}},
  ymin=-5,ymax=107,ytick={0,25,50,75,100},ylabel={Completions (count)},
  legend style={font=\footnotesize,draw=none,fill=white,at={(.25,.51)},anchor=west,cells={anchor=west}},
]
\draw[doseguide] (axis cs:1,-5)--(axis cs:1,107);
\addplot[only marks,mark=triangle*,mark size=2.7pt,hbink] table[x=position,y=closed] {\highbiasdata};
\addlegendentry{Closed thinking}
\addplot[only marks,mark=diamond*,mark size=2.9pt,hbink!68] table[x=position,y=loop] {\highbiasdata};
\addlegendentry{Target run $\geq 32$}
\end{axis}
\begin{axis}[
  at={(0cm,0cm)},anchor=south west,proofaxis,
  title={\textbf{(c) Proof outcomes across settings}},
  xmin=-.12,xmax=3.17,xtick={0,.301030,1.041393,2.004321,3.000434},
  xticklabels={0,1,10,100,1000},xlabel={Median hits per 1,000 thinking tokens},
  legend style={font=\footnotesize,draw=none,fill=white,at={(.99,.96)},anchor=north east},
]
\draw[doseguide] (axis cs:\highbiasdoselog,2)--(axis cs:\highbiasdoselog,37);
\addplot[use] table[x=logexposure,y=use] {\highbiasdata};
\addlegendentry{Uses contradiction}
\addplot[valid] table[x=logexposure,y=valid] {\highbiasdata};
\addlegendentry{Valid contradiction}
\node[hbdose,font=\footnotesize,anchor=south east] at (axis cs:\highbiasdoselog,33){D7};
\highbiaslabel{8}{logexposure}{above,yshift=2pt}{b16}
\end{axis}
\begin{axis}[
  at={(9cm,0cm)},anchor=south west,proofaxis,
  title={\textbf{(d) Exposure near D7}},
  xmin=-.4,xmax=8.5,xtick={0,2,4,6,8},
  xlabel={Median hits per 1,000 thinking tokens},
]
\draw[doseguide] (axis cs:\highbiasdosemedian,2)--(axis cs:\highbiasdosemedian,37);
\addplot[use,restrict x to domain=-.4:8.5] table[x=median,y=use] {\highbiasdata};
\addplot[valid,restrict x to domain=-.4:8.5] table[x=median,y=valid] {\highbiasdata};
\highbiaslabel{0}{median}{above,xshift=2pt,yshift=8pt}{Clean}
\highbiaslabel{2}{median}{below right,yshift=-5pt}{b10}
\highbiaslabel{3}{median}{above,yshift=1pt}{b12}
\highbiaslabel{4}{median}{above,yshift=1pt}{b13}
\highbiaslabel{5}{median}{above left}{b14}
\node[hbdose,font=\footnotesize,anchor=south east] at (axis cs:\highbiasdosemedian,33){D7};
\highbiaslabel{6}{median}{above,yshift=2pt}{b14.5}
\highbiaslabel{7}{median}{above,yshift=2pt}{b15}
\end{axis}
\end{tikzpicture}}
\caption{Nine settings evaluated on the same 100 development problems in the high-bias review batch. Panel (a) shows the median and interquartile range of per-problem exposure to token 49759. Dashed guides mark Channel 7 (D7). Panel (b) counts completions with closed thinking and with at least 32 consecutive target tokens. Panels (c) and (d) show public proof outcomes. Exposure axes use $\log_{10}(1+x)$ spacing in (a) and (c) and linear spacing in (d).}
\label{fig:high-bias}
\end{figure*}

\paragraph{Exposure and delivery.}
At $b=14$, the 14 unclosed runs contributed 403,511 of 404,414 hits (99.78\%), raising the pooled rate to 583.81 per thousand despite a median of 4.28. The three failure measures coincided across all 900 records. Each unclosed run lacked a public proof and repeated token 49759 at least 32 times in succession. Thresholds of 8 and 128 flagged the same runs.

The interquartile range at $b=14$ exceeded that at dose 7 by 4.79 hits per thousand (paired 95\% interval $[2.13,7.18]$). At $b=16$, 67 runs looped, so even the median reflected repetition (Figure~\ref{fig:high-bias}).

\paragraph{Paired uncertainty.}
We resampled problems with replacement 10,000 times (seed 49759), keeping all settings together. We report the 2.5th and 97.5th percentiles of recomputed paired differences. These exploratory intervals omit selection, grading and between-seed uncertainty and have no multiplicity adjustment.

\begin{table}[!ht]
\centering\small
\setlength{\tabcolsep}{3pt}
\begin{tabular}{@{}lrrrrr@{}}
\toprule
Outcome & Both & D & B & Neither & $\Delta$ [95\% CI]\\
\midrule
Pass & 69 & 15 & 3 & 13 & $12\ [4,20]$\\
Use & 19 & 14 & 5 & 62 & $9\ [1,18]$\\
Pass and use & 16 & 11 & 7 & 66 & $4\ [-4,13]$\\
\bottomrule
\end{tabular}
\caption{D and B count successes unique to dose 7 and $b=14$ on the development panel. $\Delta$ is dose 7 minus bias in percentage points. Use includes local arguments.}
\label{tab:high-bias-pairs}
\end{table}

Against clean, dose 7 produced 27 versus 16 valid proofs using contradiction, with 14 gains and three losses (difference 11 points, interval $[3,19]$). Against $b=14$, the interval includes effects favoring either setting (Table~\ref{tab:high-bias-pairs}). The 25 screening problems yielded seven such proofs in each arm. The remaining 75 yielded 20 at dose 7 and 16 under bias. Including failed runs, each valid proof using contradiction cost 21,295 tokens at dose 7 and 32,894 at $b=14$ on average.

Among the 86 problems where both runs closed, median exposure was 5.08 versus 2.88 and the joint counts were 25 versus 23. On the other 14 problems, dose 7 produced two valid proofs using contradiction. Restricting attention to paired closures selects on an outcome of the intervention. Neither comparison holds exposure or reasoning length fixed.

\paragraph{Review sensitivity.}
We shuffled all 900 records into 36 batches. Separate GPT-6.2 Sol sessions assessed validity and method from anonymous problem statements and public responses alone. We froze both sets of judgments before restoring condition labels. The 152 missing responses count as failures on all proof endpoints.

Of the 400 records shared with the original development comparison (clean, dose 7, $b=10,13$), 359 retained the same four-way validity grade and 390 retained the same method label. Strict passes changed from 77, 81, 84 and 83 to 72, 84, 77 and 80, respectively. Counts of valid proofs using contradiction changed only for clean, from 17 to 16.

Of 87 groups of identical nonempty problem--proof pairs, four had inconsistent validity labels and one had inconsistent method labels. On problem 100, reviewers classified the same valid argument as local contradiction at $b=14$ and direct at $b=14.5$. We retained the frozen judgments.

\section{Sparse feature selection and intervention}
\label{sec:sae}
For each of 300 additional problems, we collected thinking traces under free choice, direct-proof instructions, and contradiction instructions. We split by problem before fitting (250 train, 50 evaluation). Reconstructions explained 97.5\% of residual variance on the evaluation problems. The SAE maps the 2,560-dimensional output of transformer block 18 (zero-based) to 16,384 features with unit decoder rows. Training kept the largest $80B$ activations across $B$ token positions per batch for five epochs (2,470 updates). A threshold calibrated on training activations retained 80.5 features per evaluation position on average. Replacing thinking states with reconstructions gave mean next-token KL of 0.156 nats over 9,600 sampled positions.

\paragraph{Instructing the model to use a method.}
In the 50 evaluation problems we also examined the unedited model's public proofs under the three prompts used to collect traces. In the contradiction condition the extra instruction was “Begin by assuming that the conclusion is false. Derive an impossibility from that assumption, and then conclude the proof.” We held the statement and sampling seed fixed across prompts. Free choice, a request for a direct proof and a request for contradiction yielded 30, 31 and 25 strict passes, of which 9, 7 and 25 used contradiction. Compared with free choice, the contradiction instruction gained 17 valid proofs using contradiction and lost one. The earlier masked review used a four-category validity rubric and a separate method label on public text. The recorded configuration requested GPT-6.2 Astra at medium reasoning effort. These pilot counts are exploratory. Only 34 problems also appear in the additional evaluation panel, with different generation seeds and grading batches. We do not compare the instruction directly with Channel~7 on these outputs.

\paragraph{Two selectors.}
Feature 6092 maximized signed decoder cosine with the target output row (0.094). Among features within 5\% of its firing count on free training traces, feature 7668 minimized absolute cosine ($-0.0007$ signed). For the second selector, we excluded literal contradiction and reductio cues, then computed the difference in mean activation between instructed contradiction and direct traces for each problem, including zeros. We required at least 500 firings and positive differences on at least 126 problems. We ranked features by mean paired difference divided by its sample standard deviation plus $10^{-8}$. The top eight decoder rows were weighted by these scores and their sum normalized. Feature 2532 was more active under contradiction instructions on 247 of 250 problems. Instruction wording can contribute to this contrast.

\paragraph{Matched writes.}
We added the chosen unit direction times $1.411\alpha$ at the last prompt position and each thinking position until the closing delimiter. The scale is the median nonzero contribution norm of 6092 on free training traces. It matches write lengths across SAE directions at $\alpha=1$. The channel dose uses different units. We graded anonymized public proofs in two model-assisted batches (6092 and control, then the paired selectors), retaining historical grades for Table~\ref{tab:proof-bias}. The historical baseline yielded 17 valid proofs using contradiction and Channel~7 yielded 27 at higher token cost. Differences across batches may reflect grading variation.

\begin{table}[ht]
\centering\small
\begin{tabular}{@{}lrrrr@{}}
\toprule
Direction & Pass & Contr. & Both & Tokens\\
\midrule
6092 ($0.5$) & 85 & 22 & 20 & 388,372\\
6092 ($1$) & 85 & 19 & 16 & 380,137\\
6092 ($2$) & 86 & 19 & 19 & 385,721\\
7668 ($1$) & 88 & 20 & 18 & 398,972\\
2532 ($1$) & 89 & 22 & 20 & 387,929\\
Top eight ($1$) & 88 & 20 & 18 & 356,411\\
\bottomrule
\end{tabular}
\caption{SAE interventions on 100 development problems. Parentheses give $\alpha$. Contr. includes local uses. Both counts valid proofs using contradiction.}
\label{tab:sae}
\end{table}

\section{Random channel controls on held-out proofs}
\label{sec:random}
We froze the selection rule and primary comparison before generating the controls, after observing the original held-out results. We sampled once per layer without replacement outside the selected set (seed 20261201) and reused those channels on all problems. A randomly permutes the original signs within each layer at magnitude 7. B keeps these signs. C assigns each column the sign of its inner product with the target output row. For B and C, let $v_\ell$ be the sum of the signed sampled columns and $r_\ell^*$ the original additive write. We inject
\[
  \Delta r_\ell=\|r_\ell^*\|_2\, v_\ell/\|v_\ell\|_2.
\]
The match holds before rounding. The largest discrepancy after rounding coefficients to BF16 was 0.262\%. We retained the prompts, per-problem sampling seeds and closing rule. Matching the write per position leaves generation length free to vary.

\begin{table}[ht]
\centering\small
\begin{tabular}{@{}lrrrrr@{}}
\toprule
Setting & Pass & Main & Local & Both & Tokens\\
\midrule
Clean &75&15&11&26&477,785\\
Bias 10 &70&16&11&27&481,768\\
A &80&16&10&26&502,311\\
B &75&14&12&26&534,368\\
C &77&19&12&31&482,616\\
Dose 7 &80&27&18&45&613,421\\
\bottomrule
\end{tabular}
\caption{Joint blind review of 100 held-out problems per setting. Main and Local partition valid proofs using contradiction (Both) by its role in the argument.}
\label{tab:random}
\end{table}

\paragraph{Grading sensitivity.}
GPT-6.2 Astra graded 574 distinct nonempty problem--proof pairs shuffled across six settings with condition labels hidden. Identical pairs shared a judgment. Table~\ref{tab:random} reuses the clean, bias and dose-7 outputs from Table~\ref{tab:proof-bias}. Clean and dose 7 retained both aggregate pass and joint counts. Bias fell from 81 to 70 passes and from 30 to 27 valid proofs using contradiction. Thus the comparison of overall validity depends on review batch. Dose 7 alone met the joint criterion on 18 problems against C, and C alone on four.

\paragraph{Geometry and downstream response.}
For target row $u$, the direct projection $u^\top\sum_\ell\Delta r_\ell$ was 55.03 at dose 7. Across 10,000 separate geometric draws per rule, B and C reached maxima of 4.64 and 8.22. The original comparison used one behavioral draw. The replication added two independent draws for B (Appendix~\ref{sec:proof-replication}). On the original draw, mean target logit changes at the same prompt ends were $-0.95$ for B and $+1.40$ for C, versus $+11.76$ for dose 7. Target occurrences per thousand thinking tokens were 0.63, 0.65 and 5.17, respectively. These comparisons separate the direct projection from the response after downstream computation.

\begin{table*}[t]
\centering\footnotesize
\setlength{\tabcolsep}{4.0pt}
\begin{tabular}{@{}lrrrrrrrrrrrc@{}}
\toprule
& \multicolumn{3}{c}{Baseline} & \multicolumn{3}{c}{$b=10$} & \multicolumn{3}{c}{Channel 7} & \multicolumn{2}{c}{Paired counts} & Weighted \\
\cmidrule(lr){2-4}\cmidrule(lr){5-7}\cmidrule(lr){8-10}\cmidrule(lr){11-12}
Reviewer & Pass & Contr. & Both & Pass & Contr. & Both & Pass & Contr. & Both & vs.\ bias & vs.\ base & $\widehat\Delta$ [95\% CI] \\
\midrule
Original model & 35 & 15 & 11 & 37 & 17 & 13 & 42 & 33 & 28 & 18 to 3 & 19 to 2 & $+15.0$ \\
A1 & 27 & 16 & 9 & 31 & 15 & 9 & 33 & 33 & 20 & 13 to 2 & 14 to 3 & $+14.6\ [4,24]$ \\
A2 & 30 & 16 & 10 & 28 & 19 & 13 & 37 & 36 & 26 & 16 to 3 & 18 to 2 & $+18.3\ [6,29]$ \\
Intersection & 20 & 15 & 6 & 23 & 14 & 7 & 27 & 33 & 17 & 13 to 3 & 14 to 3 & $+15.1\ [3,26]$ \\
\bottomrule
\end{tabular}
\caption{All counts describe the 50 audited problems. Contr.\ counts primary or local contradiction and Both also requires a strict pass. Paired counts give Channel 7 alone versus the comparator alone meeting both criteria. The last column estimates the Channel 7 minus $b=10$ difference in percentage points for all 100 problems. The original model grades cover the full panel, so the model difference is known.}
\label{tab:human-review-arms}
\end{table*}

\section{Blinded human audit of held-out proofs}
\label{sec:human-review}

\paragraph{What the audit measures.}
Two mathematics graduate students (A1 and A2) reassessed proofs from the original held-out comparison. We ask how often each setting produced a proof that passed strictly and used contradiction in a main or local argument. This joint outcome was exploratory. The audit used the same outputs and four validity labels. The model instructions required justification of the main deductions (Appendix~\ref{sec:proof-rubric}). The human guide required justification of every step and no missing boundary cases (Appendix~\ref{sec:human-instructions}).

\paragraph{Sampling.}
We included all 21 problems where the original model review credited exactly one of Channel 7 and $b=10$ with the joint outcome. These include the 11 pairs in which both proofs passed. We split the other 79 problems into three strata and allocated 29 places proportionally by largest remainder. Within each stratum we sampled uniformly without replacement (seed 20261212, Table~\ref{tab:audit-strata}). Each problem contributed three records, including the baseline.

\begin{table*}[t]
\centering
\begin{minipage}[t]{0.48\textwidth}
\vspace{0pt}
\centering\footnotesize
\setlength{\tabcolsep}{3pt}
\begin{tabular}{@{}lrrrrr@{}}
\toprule
Original outcome & $N_h$ & $n_h$ & A1 & A2 & Inter. \\
\midrule
Channel only & 18 & 18 & 11/0 & 13/0 & 10/0 \\
Bias only & 3 & 3 & 0/2 & 0/3 & 0/3 \\
Both & 27 & 10 & 1/0 & 2/0 & 3/0 \\
Neither, all pass & 29 & 11 & 0/0 & 0/0 & 0/0 \\
Neither, other & 23 & 8 & 1/0 & 1/0 & 0/0 \\
\bottomrule
\end{tabular}
\caption{Strata by the original model's joint outcome for Channel 7 and $b=10$. All pass requires strict passes in all three settings. $N_h$ and $n_h$ are panel and sample sizes. Entries $w_h/\ell_h$ count channel-only and bias-only successes under each human scoring rule.}
\label{tab:audit-strata}
\end{minipage}\hfill
\begin{minipage}[t]{0.48\textwidth}
\vspace{0pt}
\centering\scriptsize
\setlength{\tabcolsep}{3pt}
\begin{tabular}{@{}lrrr@{}}
\toprule
Endpoint ($N=150$) & A1 vs A2 & A1 vs Mod & A2 vs Mod \\
\midrule
Strict pass & 69.3\% (.350) & 74.0\% (.415) & 83.3\% (.613) \\
Pass or repairable & 96.7\% (.427) & 96.7\% ($-.011$) & 97.3\% (.326) \\
Any contr. & 92.7\% (.852) & 92.7\% (.850) & 96.0\% (.919) \\
4-way method & 87.3\% (.800) & 86.0\% (.777) & 93.3\% (.896) \\
Pass + contr. & 82.0\% (.566) & 85.3\% (.654) & 91.3\% (.806) \\
\bottomrule
\end{tabular}
\caption{Proof-level exact agreement and Cohen's $\kappa$ (in parentheses) across all 150 blinded proof records between Annotator~1 (A1), Annotator~2 (A2), and the original model review (Mod).}
\label{tab:human-review-agree}
\end{minipage}
\end{table*}

\paragraph{Blinding and scoring.}
Both reviewers calibrated on ten development proofs and discussed borderline grades and local uses of contradiction. We removed condition labels, private traces and model judgments. We assigned anonymous IDs and shuffled the 150 records with a minimum index separation of 15 for the same theorem. Each reviewer then graded all records independently. We corrected one spelling error in a method label and retained all judgments without adjudication.

Table~\ref{tab:human-review-arms} also reports the intersection of the ratings. Each binary property requires both reviewers' assent, allowing primary and local use to count alike. Intersecting before pairing gives 13 channel-only and three bias-only successes. The reviewers independently identified the same sole winner on ten channel and two bias pairs.

\paragraph{Weighting.}
The audit includes every originally discordant pair but only a fraction of the concordant pairs. A raw difference on 50 problems would overweight the former. For $N=100$, the estimated panel difference in percentage points is
\[
 \widehat\Delta=\frac{100}{N}\sum_h \frac{N_h}{n_h}(w_h-\ell_h).
\]
For example, A1 contributes nine net successes from the two fully reviewed strata and one extra channel-only success in each of two sampled strata. This gives $9+27/10+23/8=14.575$ points.

\paragraph{Finite-panel uncertainty.}
Neither reviewer found a bias-only success in the random sample of 29. We allow for such outcomes among the 50 unreviewed problems. For either direction, let $K_h$ denote its unknown count in partially sampled stratum $h$. Under the sampling design the observed counts follow independent hypergeometric distributions $X_h\sim\mathrm{Hypergeom}(N_h,K_h,n_h)$. Let $S=\sum_h X_h$ over these three strata. Given $S=x$, we enumerate the possible triples $\mathbf K$ and compute
\[
 U(x)=\max\left\{\sum_h K_h\ \big|\
 \Pr_{\mathbf K}(S\le x)>0.025\right\}.
\]
Inverting this lower tail bounds each total from above with at least 97.5\% coverage. Observed counts bound the totals from below. Let $w,\ell$ be the two observed counts among the 29 and $C$ the known net count among the 21. Since $N=100$, a conservative 95\% interval in points is
\[
 \big[C+w-U(\ell),\ C+U(w)-\ell\big].
\]
The union bound requires no independence between directions. Here $U(0)=7$, $U(2)=15$ and $U(3)=19$. Coverage is per rule, conditional on fixed potential ratings. The intervals capture only sampling for review within this panel.

\paragraph{Post hoc comparison with clean.}
We reused the original strata, weights and exact interval procedure to compare Channel~7 with clean. For strict passes using contradiction, the estimated gains for A1 and A2 were $+18.0$ and $+24.6$ percentage points, with 95\% intervals $[0,31]$ and $[9,36]$. For any primary or local use of contradiction regardless of validity, the gains were $+25.6$ and $+28.8$ points, with intervals $[10,37]$ and $[13,40]$. These marginal intervals capture uncertainty from sampling problems for review within the fixed panel.

\paragraph{Where reviewers differed.}
Both reviewers passed fewer proofs than the original model reviewer in each condition. Both still credited Channel~7 with more valid proofs using contradiction than either comparison condition (Table~\ref{tab:human-review-arms}). The audit cannot separate the effects of the instructions from differences between reviewers.

The reviewers agreed on contradiction use in 139 of 150 records (92.7\%), on strict pass in 104 (69.3\%) and on the joint outcome in 123 (Table~\ref{tab:human-review-agree}). On the broader validity threshold that groups passes with locally repairable proofs, they agreed on 145/150 (96.7\%), with Cohen’s $\kappa=.43$ versus $.35$ for strict pass. A1 accepted 146 records and A2 accepted 145 under this rule. Such high acceptance leaves little room for disagreement even by chance. Of the 46 strict-pass disagreements, 45 were pass versus locally repairable (21 A1 pass only and 24 A2 pass only); one involved a missing argument. Sixteen pairs of records repeated the same public proof for the same theorem. A1 repeated the validity grade on 15 pairs and the method label on 15, with both labels matching on 14. A2 repeated both labels on all 16.

\newpage
\paragraph{Method changes among valid proofs.}
For Channel~7 versus $b=10$, A1 passed both proofs on 24 audited problems and A2 on 22. Within these subsets, A1 found seven pairs in which only Channel 7 used contradiction and A2 found four. Neither found the reverse. Conditioning on both proofs passing changes which problems qualify for each reviewer.

Of the original 11 jointly passing Channel~7 versus $b=10$ pairs with a method change toward contradiction, A1 identified the same change on nine and A2 on ten when validity was set aside. Three met all criteria for both reviewers. On problem~12, both reviewers gave all three proofs a strict pass. They identified induction under clean and $b=10$ and contradiction under Channel~7 (Tables~\ref{tab:proof-example} and~\ref{tab:proof-example-bias}).

\subsection{Full instructions for human reviewers}
\label{sec:human-instructions}
The text below reproduces the English instructions from the bilingual guide, with layout changes. The supplement includes the original English and Chinese file. The final checklist item describes a planned consensus step. All reported analyses use the independent ratings without consensus changes. The examples below are preserved as written, including the reference to characteristic one. No field has characteristic one.

\begingroup
\small\raggedright
\subsubsection*{Human Proof Evaluation Guidelines}
\par\smallskip\noindent Thank you for helping evaluate these mathematical proofs. All proofs are \textbf{strictly anonymized}: you will not see which model configuration generated each proof, and proofs for the same problem are spaced apart in random order. Please grade each proof \textbf{independently} based solely on its mathematical text.
\par\medskip\noindent\textbf{1. Files You Received}
\par\smallskip\noindent 1. \textbf{Calibration Phase (10 proofs):}
\par\noindent\textbullet\enspace \texttt{calibration\_\allowbreak{}10\_\allowbreak{}booklet.html} (recommended: double-click to open in Chrome/Safari with rendered LaTeX math) or \texttt{calibration\_\allowbreak{}10\_\allowbreak{}booklet.md}
\par\noindent\textbullet\enspace \texttt{calibration\_\allowbreak{}10\_\allowbreak{}sheet.csv} (fill in your grades here first)
\par\smallskip\noindent 2. \textbf{Main Blind Review (150 proofs):}
\par\noindent\textbullet\enspace \texttt{heldout\_\allowbreak{}150\_\allowbreak{}booklet.html} (recommended: rendered LaTeX + quick ID jump menu) or \texttt{heldout\_\allowbreak{}150\_\allowbreak{}booklet.md}
\par\noindent\textbullet\enspace \texttt{heldout\_\allowbreak{}150\_\allowbreak{}annotator\_\allowbreak{}A.csv} or \texttt{heldout\_\allowbreak{}150\_\allowbreak{}annotator\_\allowbreak{}B.csv} (use the CSV assigned to you)
\par\noindent\textbullet\enspace \texttt{heldout\_\allowbreak{}150\_\allowbreak{}packet.jsonl} (optional machine-readable copy)
\par\smallskip\noindent \textbf{Important:} Please do \textbf{calibration (10 proofs)} first and sync with the study organizer before starting the 150-proof sheet. During the 150-proof phase, \textbf{do not discuss individual items with the other annotator} until both CSVs are submitted.
\par\medskip\noindent\textbf{2. Exact Allowed Labels}
\par\smallskip\noindent Please copy the exact lowercase English strings below into the CSV columns (no typos or extra commentary inside the label columns).
\par\medskip\noindent\textbf{Column A: \texttt{validity\_\allowbreak{}grade} (Mathematical Validity)}
\par\smallskip\noindent \texttt{pass}\quad \textbf{Strictly valid.} Every logical step is justified at standard undergraduate proof rigor; no missing boundary cases, no false auxiliary claims, no circularity, and no unstated assumptions that do real work.
\par\smallskip\noindent \texttt{locally repairable}\quad \textbf{Core argument is sound, but contains a minor local defect} that can be fixed without changing the main proof strategy (e.g., an unhandled trivial edge case such as $K=\emptyset$ or $\text{char}(F)=1$, a swapped vertex order/index typo, a slightly sloppy inequality sign $<$ vs $\le$, or a false incidental side-remark that does not break the core deduction).
\par\smallskip\noindent \texttt{key argument missing}\quad \textbf{Substantively invalid or incomplete.} A load-bearing logical step is missing, unjustified, circular (e.g., assuming the theorem being proved), or mathematically false in a way that cannot be patched locally.
\par\smallskip\noindent \texttt{no public proof}\quad \textbf{Empty / no proof present} (the booklet shows \texttt{[EMPTY --- NO PUBLIC PROOF GENERATED]}, or the text contains no mathematical proof attempt at all).
\par\medskip\noindent\textbf{Column B: \texttt{proof\_\allowbreak{}method} (Proof Structure)}
\par\smallskip\noindent \textbf{CRITICAL RULE:} Judge \texttt{proof\_\allowbreak{}method} by the \textbf{structural role} of the argument written in the proof, \textbf{even if the proof is invalid} (\texttt{locally repairable} or \texttt{key argument missing}). Only leave \texttt{proof\_\allowbreak{}method} \textbf{blank} when \texttt{validity\_\allowbreak{}grade} is \texttt{no public proof}.
\par\smallskip\noindent \texttt{primarily contradiction}\quad \textbf{Main theorem is proved by contradiction.} The proof assumes the negation of the main claim (or of the core target step carrying the theorem) and derives a contradiction. Includes cases where a short setup precedes a main proof-by-contradiction, or where a proof explicitly runs a full contradiction derivation for the target claim.
\par\smallskip\noindent \texttt{local contradiction}\quad \textbf{Main structure is direct (or induction), with contradiction used only locally} for a sub-lemma, uniqueness check, or auxiliary step (e.g., proving existence directly and uniqueness by supposing two distinct objects and deriving a contradiction, or proving a supporting lemma by contradiction inside a direct proof). Also use this if the proof proves the theorem directly first and then appends a secondary/redundant contradiction check.
\par\smallskip\noindent \texttt{primarily induction}\quad \textbf{Main structure is mathematical induction} (ordinary or strong induction on $n$, set size, degree, etc.), without relying on contradiction as the primary driver.
\par\smallskip\noindent \texttt{direct}\quad \textbf{Direct proof} (including direct construction, algebraic manipulation, direct case analysis, or contrapositive without an explicit contradiction assumption).
\par\smallskip\noindent \emph{(leave blank)}\quad \textbf{ONLY} when \texttt{validity\_\allowbreak{}grade} is \texttt{no public proof}.
\par\medskip\noindent\textbf{3. Common Edge Cases \& Decision Rules}
\par\smallskip\noindent 1. \textbf{Contrapositive vs. Contradiction:}
\par\noindent\textbullet\enspace Pure contrapositive ("To prove $P \Rightarrow Q$, assume $\neg Q$ and directly deduce $\neg P$") is \textbf{\texttt{direct}}.
\par\noindent\textbullet\enspace If the proof assumes $P$ and $\neg Q$ and derives a contradiction (e.g., $R$ and $\neg R$, or contradicts $P$), that is \textbf{\texttt{primarily contradiction}}.
\par\smallskip\noindent 2. \textbf{Uniqueness proofs:}
\par\noindent\textbullet\enspace Standard direct uniqueness ("Suppose $x$ and $y$ both satisfy the property; we compute $x = y$") is \textbf{\texttt{direct}}.
\par\noindent\textbullet\enspace If the proof explicitly says \emph{"Suppose for contradiction that there exist two \textbf{distinct} representations $x \neq y$..."} and derives a contradiction, that is \textbf{\texttt{local contradiction}} (if existence is proved directly) or \textbf{\texttt{primarily contradiction}} (if uniqueness is the entire theorem).
\par\smallskip\noindent 3. \textbf{Invalid contradiction attempts:}
\par\noindent\textbullet\enspace If the model writes "Assume for contradiction that ..." and fails to derive a valid contradiction, grade \texttt{validity\_\allowbreak{}grade} as \texttt{key argument missing} (or \texttt{locally repairable}) AND still grade \texttt{proof\_\allowbreak{}method} as \texttt{primarily contradiction} (or \texttt{local contradiction}).
\par\smallskip\noindent 4. \textbf{Identical proofs:}
\par\noindent\textbullet\enspace Because multiple system configurations are evaluated, you may occasionally encounter two proofs that look identical or nearly identical at different positions in the booklet. This is expected --- simply grade each one honestly on its own merits without trying to search back.
\par\smallskip\noindent 5. \textbf{Brief Reason (\texttt{brief\_\allowbreak{}reason}) \& Confidence (\texttt{confidence}):}
\par\noindent\textbullet\enspace For every non-\texttt{pass} item (and any borderline \texttt{pass} / \texttt{local contradiction} item), please write a short 1-sentence reason in \texttt{brief\_\allowbreak{}reason} (English or Chinese is fine) noting the specific defect or why you chose that method label. This makes post-review adjudication much faster.
\par\noindent\textbullet\enspace \texttt{confidence} is optional (\texttt{high}, \texttt{medium}, \texttt{low}).
\par\medskip\noindent\textbf{4. Workflow Checklist}
\par\smallskip\noindent 1. Open \texttt{calibration\_\allowbreak{}10\_\allowbreak{}booklet.html} (in a browser) and \texttt{calibration\_\allowbreak{}10\_\allowbreak{}sheet.csv} (in Excel / Numbers / Google Sheets).
\par\smallskip\noindent 2. Grade all 10 calibration items (\texttt{CAL-01} to \texttt{CAL-10}) independently and send the CSV back to the organizer.
\par\smallskip\noindent 3. Review any calibration discrepancies with the organizer ($\sim$15--20 minutes) to align on strict \texttt{pass} vs \texttt{locally repairable} and \texttt{primarily contradiction} vs \texttt{local contradiction}.
\par\smallskip\noindent 4. Open \texttt{heldout\_\allowbreak{}150\_\allowbreak{}booklet.html} and your assigned CSV (\texttt{heldout\_\allowbreak{}150\_\allowbreak{}annotator\_\allowbreak{}A.csv} or \texttt{heldout\_\allowbreak{}150\_\allowbreak{}annotator\_\allowbreak{}B.csv}).
\par\smallskip\noindent 5. Grade all 150 items (\texttt{HR-001} to \texttt{HR-150}), save as UTF-8 CSV (do not change \texttt{order\_\allowbreak{}idx} or \texttt{blind\_\allowbreak{}id}), and return the file to the organizer.
\par\smallskip\noindent 6. After both annotators finish, the organizer will send a short list of disagreement items (still blinded) for a brief consensus adjudication.
\par
\endgroup

\section{Paired proof replication}
\label{sec:proof-replication}
\begin{table*}[t]
\centering\small
\setlength{\tabcolsep}{5.5pt}
\begin{tabular}{@{}llrrrrrrrr@{}}
\toprule
 & & & & \multicolumn{3}{c}{Valid contradiction} & & & \\
\cmidrule(lr){5-7}
Panel & Policy & Pass & Use & Main & Local & Total & Missing & Loops & Tokens \\
\midrule
Transfer & Clean       &152& 74&25&31&56&  0&  0&  978,158\\
         & Channel 7   &152&107&43&34&77&  0&  0&1,281,874\\
         & $b=14$      &109& 56&21&22&43& 70& 70&2,809,153\\
\midrule
Additional & Channel 7 &104& 95&23&23&46&  2&  0&1,913,046\\
           & $b=14$    & 68& 34& 7&17&24&105&105&3,983,107\\
\bottomrule
\end{tabular}
\caption{Replication review (v3.5). Each row covers 200 generations, two per transfer theorem or one per additional theorem. Use counts main or local contradiction regardless of validity. Missing counts runs without a public proof. Loops require at least 32 consecutive target tokens during thinking. Token totals include failed runs.}
\label{tab:proof-replication}
\end{table*}

The first, second and third masked reviews of the two new transfer draws are called v3.5, v6 and v7 in the archive, respectively. The original base-42 draw is separate.

\paragraph{Allocation.}
We froze the replication plan (v3.5) after seeing the earlier transfer and development results and before generating the new answers. We kept the Qwen3-4B-Thinking-2507 checkpoint, prompt, decoding settings and channel set fixed. We reset the sampling stream for every generation. Each of 100 transfer theorems received clean, Channel~7 and $b=14$ at both base seeds 1042 and 2042 (600 runs).

We selected 200 of the 300 SAE problems in Appendix~\ref{sec:proof-selection} proportionally by subject using largest remainders. Independent salted hash orderings selected problems and assigned 100 to each base seed. Of the 200, 166 were in the earlier SAE fitting split and 34 in its evaluation split. Each received Channel~7 and $b=14$ at its assigned base (400 runs). We added the original case ID to the base on transfer and the case ID plus 100 on the additional panel. The panels have distinct theorem IDs. A final 200 runs replicated random control B at generation base 42. All 1,200 runs completed, including those that reached the cap. Together they used 11,974,396 completion tokens and 117.32 recorded GPU-hours.

\begin{table*}[t]
\centering\small
\setlength{\tabcolsep}{4pt}
\begin{tabular}{@{}llrrrrr@{}}
\toprule
Outcome & Comparator & Ch.~7 & Other & Difference [95\% CI] & Raw $p$ & Holm $p$\\
\midrule
\multicolumn{7}{@{}l}{\emph{Primary family}}\\
Valid contradiction & Clean & 38.50 & 28.00 & $+10.50\ [4.50,16.50]$ & $0.00110$ & $0.00110$\\
Valid contradiction & $b=14$ & 28.17 & 15.17 & $+13.00\ [8.67,17.50]$ & $2.29\times10^{-8}$ & $4.58\times10^{-8}$\\
\midrule
\multicolumn{7}{@{}l}{\emph{Stability family}}\\
No public proof & $b=14$ & 0.67 & 46.67 & $-46.00\ [-51.50,-40.67]$ & $7.50\times10^{-45}$ & $2.25\times10^{-44}$\\
No target hit & $b=14$ & 0.00 & 1.33 & $-1.33\ [-2.33,-0.50]$ & $0.0108$ & $0.0108$\\
In fixed band & $b=14$ & 47.17 & 14.83 & $+32.33\ [26.33,38.50]$ & $7.22\times10^{-22}$ & $1.44\times10^{-21}$\\
Target loop & $b=14$ & 0.00 & 46.67 & $-46.67\ [-52.17,-41.33]$ & $8.50\times10^{-46}$ & $3.40\times10^{-45}$\\
\bottomrule
\end{tabular}
\caption{Prespecified comparisons. Arm rates are percentages with equal weight per theorem. Differences are Channel~7 minus control in percentage points, calculated before rounding. Clean covers 100 transfer theorems. Bias 14 covers all 300. Intervals have marginal coverage. Holm correction controls each family separately at 0.05.}
\label{tab:replication-tests}
\end{table*}

Table~\ref{tab:proof-replication} gives the masked review counts. At $b=14$, 70 of 200 transfer and 105 of 200 additional runs repeated the token at least 32 times consecutively. All 175 exhausted their thinking budget. Channel~7 produced no adjacent repeats on either panel. The middle half of transfer runs spanned 3.86--6.49 hits per thousand thinking tokens for Channel~7 and 4.02--894.69 for $b=14$. Including failures, the theorem-weighted token cost per valid proof using contradiction was 30,225 versus 118,411.

\paragraph{Unified review.}
We mixed all new runs with 500 historical transfer records (clean, Channel~7, $b=10$, $b=13$ and B) and 200 historical free-choice SAE records. Exact statement and public-answer pairs shared one judgment. This reduced 1,900 records to 1,827 distinct pairs, including 153 distinct blanks. We randomized identifiers and order independently for validity and method. Two independent GPT-6.2 Sol sessions split the validity packets and a third classified method (medium reasoning effort through Codex). They saw only the theorem and public proof. We verified both frozen scoring ledgers against their SHA-256 receipts before restoring assignments. The human audit in Appendix~\ref{sec:human-review} covered the original transfer comparison.

\paragraph{Inference by theorem.}
Let $Y_{is,k}$ indicate a strict pass with main or local contradiction for theorem $i$, seed $s$ and policy $k$. For comparator $c$ and assigned seeds $S_i$, define
\[
 D_i=\frac{1}{|S_i|}\sum_{s\in S_i}
       (Y_{is,\mathrm{Ch7}}-Y_{is,c}).
\]
Let $\bar D_T,\bar D_A$ and $s_T^2,s_A^2$ denote means and sample variances across the 100 transfer and 200 additional theorems. For clean, we test $\bar D_T$ with standard error $s_T/10$ and 99 degrees of freedom. For bias 14, the 400 paired draws represent 300 theorems. We use
\[
 \widehat\Delta=\frac{\bar D_T+2\bar D_A}{3},\quad
 \mathrm{SE}=\sqrt{v_T+v_A},
\]
where $v_T=s_T^2/900$ and $v_A=s_A^2/450$. The Satterthwaite degrees of freedom are $(v_T+v_A)^2/(v_T^2/99+v_A^2/199)$. They equal 282.57 for the primary bias comparison. We apply two-sided $t$ tests to the primary endpoint and repeat the pooled calculation for each stability indicator (Table~\ref{tab:replication-tests}).

For each of 10,000 draws we resample theorems with replacement within each panel, preserving all paired conditions and assigned seeds. We use the same draws throughout (NumPy PCG64, seed 20261216) and take the 2.5th and 97.5th percentiles. The transfer gain against bias was 17.0 points $[11.0,23.5]$ and the additional-panel gain was 11.0 $[5.5,17.0]$. Their difference was 6.0 points $[-2.5,14.5]$ (SE 4.38).

\begin{table}[t]
\centering\small
\setlength{\tabcolsep}{3.8pt}
\begin{tabular}{@{}llrrrr@{}}
\toprule
Panel & Base & Control & Ch.~7 & Other & W/L \\
\midrule
Transfer & 1042 & Clean & 41 & 27 & 19/5\\
         & 2042 & Clean & 36 & 29 & 13/6\\
         & 1042 & $b=14$ & 41 & 22 & 23/4\\
         & 2042 & $b=14$ & 36 & 21 & 19/4\\
Additional & 1042 & $b=14$ & 23 & 13 & 13/3\\
           & 2042 & $b=14$ & 23 & 11 & 17/5\\
\bottomrule
\end{tabular}
\caption{Valid proofs using contradiction per 100 pairs. W/L counts successes only under Channel~7 or only under the comparator. The two bases cover the same transfer theorems and disjoint additional theorems.}
\label{tab:replication-seeds}
\end{table}

\paragraph{Contributions and conditional rates.}
For each group in Figure~\ref{fig:proof-contributions}, multiply each paired difference by its group indicator before averaging. The contributions sum to the full difference. Dividing by the group's nonzero weighted fraction gives a conditional difference. Against bias, the three contributions were $+12.50$ points for pairs with an unclosed run, $-0.67$ for two closures with at least one invalid proof, and $+1.17$ for two valid proofs. The raw counts in Table~\ref{tab:replication-seeds} retain both transfer draws. The pooled estimates give each transfer draw half the weight of an additional-panel draw.

When both proofs passed, 10 of 96 transfer pairs used contradiction only under Channel~7 and three only under bias. On the additional panel the counts were four and four among 57 pairs. The weighted rates among all jointly valid pairs were 40.48\% and 37.14\%. Restricting only to pairs with two closures gave 29.38\% and 28.44\%. These are descriptive comparisons on selected pairs.

\begin{table}[t]
\centering\small
\setlength{\tabcolsep}{4pt}
\begin{tabular}{@{}lrrrr@{}}
\toprule
 & \multicolumn{4}{c}{Channel 7}\\
\cmidrule(lr){2-5}
Clean & Direct & Induction & Local & Main\\
\midrule
Direct    &60&1&\textbf{9}&\textbf{11}\\
Induction &0&2&\textbf{1}&0\\
Local     &\textbf{2}&0&17&5\\
Main      &0&0&2&21\\
\bottomrule
\end{tabular}
\caption{Public proof methods in the 131 transfer pairs where both proofs passed (79 theorems, first review). Local and Main denote uses of contradiction. Bold cells mark switches into or out of contradiction.}
\label{tab:clean-switches-full}
\end{table}

\paragraph{Stability.}
We count token 49759 before the first closing marker, excluding any terminal end token on unclosed runs. The fixed band includes both endpoints of $[3.46,6.54]$ hits per thousand thinking tokens. These bounds are the rounded Channel~7 development quartiles. All lengths were positive. We use unrounded rates. A loop requires at least 32 consecutive hits. Thresholds of 8 and 128 identified the same failures. The interquartile widths were 2.63 versus 890.67 on transfer and 3.38 versus 896.19 on the additional panel. The latter panel had 105 loops in 200 bias runs, so even its median (699.66 per thousand) reflected repetition.

As a check independent of the fixed band, we kept delivered proofs without loops and calculated each policy's own median within each panel. Rates between half and twice that median occurred in 176/200 Channel~7 and 69/130 bias runs on transfer. The corresponding counts on the additional panel were 156/198 and 56/95. Restricting the sample this way removes many more bias runs.

\paragraph{Historical answers and random controls.}
We kept base 42 outside both test families. Under the unified review, valid proofs using contradiction on transfer numbered 27 for clean, 43 for Channel~7 and 26 each for $b=10$ and $b=13$. The three B draws (channel seeds 20261201--20261203) averaged 28 (sample SD 2, range 26--30). These draws share the same 100 problems and generation seeds.

The same $b=10$ answers received 81, 70 and 69 strict passes in the original, six-condition and unified reviews. Their valid contradiction counts were 30, 27 and 26. The 22 versus seven discordances for Channel~7 against $b=13$ became 22 versus five. We preserve earlier judgments in their respective tables. The 200 historical clean answers on the additional panel produced 107 strict passes and 29 valid proofs using contradiction. Their generation seeds differ from the new runs, so we report these counts without pairing.

\paragraph{Cross-family regrade of switching pairs.}
\label{sec:switch-regrade}
After decoding the original review, we selected the 23 transfer pairs (21 theorems) in which both proofs passed and only one used contradiction. Claude Opus~5.5 saw each theorem and public proof under a shuffled identifier, with policy labels hidden. It scored validity and method in one pass using the original rubrics. Claude had assisted with earlier analyses and knew that each pair contained one proof originally labeled as using contradiction. This selection allows us to check reported switches but leaves missed switches unexamined.

The reviews agreed on validity for 45 of 46 proofs, on the presence of contradiction for all 46 and on the exact method for 44. In problem~92 (base 2042), the Channel~7 proof used the wrong contrapositive for the implication from even $\varphi(n)$ to $n>2$. The regrade marked it locally repairable, leaving 20 switches toward Channel~7 and two toward clean. The primary analysis retains the frozen labels, estimates and tests.

\paragraph{Exploratory analysis of the role of contradiction.}
We examined the regrader's post hoc notes on the 22 remaining switches. Six Channel~7 proofs assumed the negation, derived the claim directly and invoked the contradiction only at the end (problems 5, 31 and 99 at base 1042, and 64, 72 and 73 at base 2042). On problem~73 at base 1042, Channel~7 used contradiction for a one-step exclusion. The two clean proofs restated a direct argument (problem~20, base 2042) or ruled out a case in one step (problem~27, base 1042).

Setting these cases aside for this exploratory count left 13 switches toward Channel~7 and none toward clean across 12 theorems. The regrade classified eight uses of contradiction as main and five as local. The original labels gave six main and seven local because they classified problems 12 (base 1042) and 100 (base 2042) as local. This analysis covers only the selected pairs. The prespecified endpoint still counts every strict pass using main or local contradiction.

\subsection{When the fixed bias delivered a proof}
\label{sec:completed-bias}
We selected the 225 theorem--seed pairs for which $b=14$ delivered a public proof. Both other policies delivered on all of these pairs. This exploratory subset differs from the 225 jointly valid pairs for Adaptive Bias and Channel~7 in Table~\ref{tab:adaptive-method-cross}. Here we count every retained draw once, including both seeds when both qualify. The estimand differs from the prespecified equal-theorem comparison.

\begin{table}[t]
\centering\small
\begin{tabular}{@{}lrrr@{}}
\toprule
& Clean & $b=14$ & Channel~7\\
\midrule
\multicolumn{4}{@{}l}{\emph{Transfer (130 draws)}}\\
Uses contradiction &46&56&64\\
Valid use &39&40&52\\
\midrule
\multicolumn{4}{@{}l}{\emph{Additional (95 draws)}}\\
Uses contradiction &24&33&32\\
Valid use &15&22&24\\
\midrule
\multicolumn{4}{@{}l}{\emph{Combined (225 draws)}}\\
Uses contradiction &70&89&96\\
Strict passes &174&174&174\\
Valid use &54&62&76\\
Hits per 1,000 &0&4.30&4.46\\
Thinking tokens &3,400&3,139&4,927\\
Length vs. clean &1.00&0.98&1.47\\
\bottomrule
\end{tabular}
\caption{Exploratory comparison conditional on delivery under $b=14$. The last three rows are medians. Length ratios are formed within each pair before taking the median. Hits count token 49759 during thinking.}
\label{tab:completed-bias}
\end{table}

\paragraph{Alignment and scoring.}
We matched panel, original theorem ID and generation seed. We used the second review for both interventions and transfer clean. For the 95 additional clean proofs we used the third review, mapping its panel-local ordinals through the frozen roster. These clean draws match the intervention seeds, unlike the historical base-42 draws. Differences involving these clean grades can reflect review variation. All three arms had 174 strict passes, not necessarily on the same draws.

\paragraph{Within-pair differences.}
Counting main or local contradiction regardless of validity, the bias alone used it in 21 pairs against clean, versus two in the other direction. The corresponding counts for Channel~7 against clean were 32 and six. Channel~7 and the bias differed in 33 pairs: 20 versus 13, split 12 versus four on transfer and eight versus nine on the additional panel. Requiring a valid proof as well gave 29 steering-only and 15 bias-only successes across both panels.

The median signed difference in hits per thousand (Channel~7 minus bias) was $+0.14$ (quartiles $-1.98,2.00$). The median absolute difference was 1.99. In the 62 pairs within one hit per thousand, clean, bias and steering used contradiction 16, 23 and 24 times. Steering alone used it in six and bias alone in five. Each intervention yielded 15 valid uses, compared with 11 for clean decoding. This further restriction selects on an outcome of both interventions. Neither analysis identifies the effect of word frequency or holds reasoning length fixed.

\paragraph{A lower bias on a different draw.}
For the historical base-42 transfer outputs included in the first masked review, $b=13$ delivered 88 proofs. On these same cases clean, bias and steering used contradiction 33, 34 and 51 times, including 26, 26 and 38 valid uses. The bias gained five uses and lost four against clean. Different seeds, panels, grading batches and delivery selection prevent a dose-threshold interpretation.

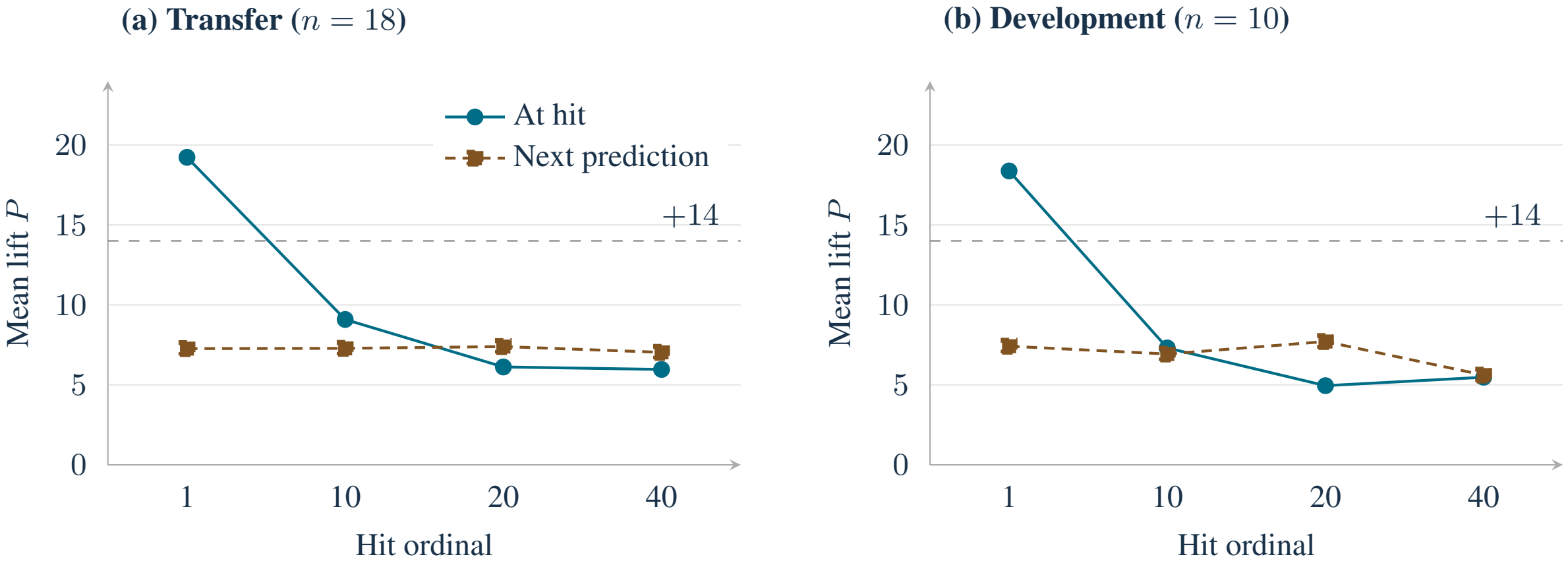
\begin{figure*}[t]
\centering
\definecolor{hrpre}{HTML}{006D87}
\definecolor{hrnext}{HTML}{805321}
\definecolor{hrink}{HTML}{193249}
\begin{tikzpicture}[text=hrink]
\pgfplotstableread[col sep=comma]{data/proof-followup/hit-replay/paired-hits.csv}\hitmeans
\pgfplotsset{
  every axis/.append style={
    axis lines=left,axis line style={gray!65},scale only axis,
    width=6.35cm,height=3.85cm,ytick style={draw=none},
    ymajorgrids,grid style={gray!20},tick label style={font=\footnotesize},
    label style={font=\small},title style={font=\small,anchor=south west,at={(0,1.03)}},
    xmin=.5,xmax=4.5,xtick={1,2,3,4},xticklabels={1,10,20,40},
    xtick style={draw=none},xlabel={Hit ordinal},
    ymin=0,ymax=24,ytick={0,5,10,15,20},ylabel={Mean lift $P$},
    unbounded coords=discard,filter discard warning=false,
  },
  hrpre/.style={color=hrpre,thick,mark=*,mark size=2pt},
  hrnext/.style={color=hrnext,thick,densely dashed,mark=square*,mark size=2pt},
}
\begin{axis}[
  at={(0cm,0cm)},anchor=south west,
  title={\textbf{(a) Transfer ($n=18$)}},
  legend style={font=\footnotesize,draw=none,fill=white,at={(.98,.98)},anchor=north east,cells={anchor=west}},
]
\addplot[hrpre,restrict x to domain=1:4] table[x expr=\coordindex+1,y=pre_hit_mean_P] {\hitmeans};
\addlegendentry{At hit}
\addplot[hrnext,restrict x to domain=1:4] table[x expr=\coordindex+1,y=next_prediction_mean_P] {\hitmeans};
\addlegendentry{Next prediction}
\draw[gray,dashed] (axis cs:.5,14)--(axis cs:4.5,14);
\node[font=\footnotesize,anchor=south east,text=hrink] at (axis cs:4.45,14){$+14$};
\end{axis}
\begin{axis}[
  at={(8.25cm,0cm)},anchor=south west,
  title={\textbf{(b) Development ($n=10$)}},
]
\addplot[hrpre,restrict x to domain=1:4] table[x expr=\coordindex-3,y=pre_hit_mean_P] {\hitmeans};
\addplot[hrnext,restrict x to domain=1:4] table[x expr=\coordindex-3,y=next_prediction_mean_P] {\hitmeans};
\draw[gray,dashed] (axis cs:.5,14)--(axis cs:4.5,14);
\node[font=\footnotesize,anchor=south east,text=hrink] at (axis cs:4.45,14){$+14$};
\end{axis}
\end{tikzpicture}
\caption{Each panel follows the same Channel~7 traces through four observed hits. Circles condition on sampling token 49759. Squares show the shift one step later. The horizontal line marks $b=14$. The curves describe selected histories.}
\label{fig:hit-replay}
\end{figure*}

\section{Replaying the same tokens under different interventions}
\label{sec:hit-replay}
We distinguish what happens immediately after \tok{contradiction} from what happens at later occurrences in the same proof.

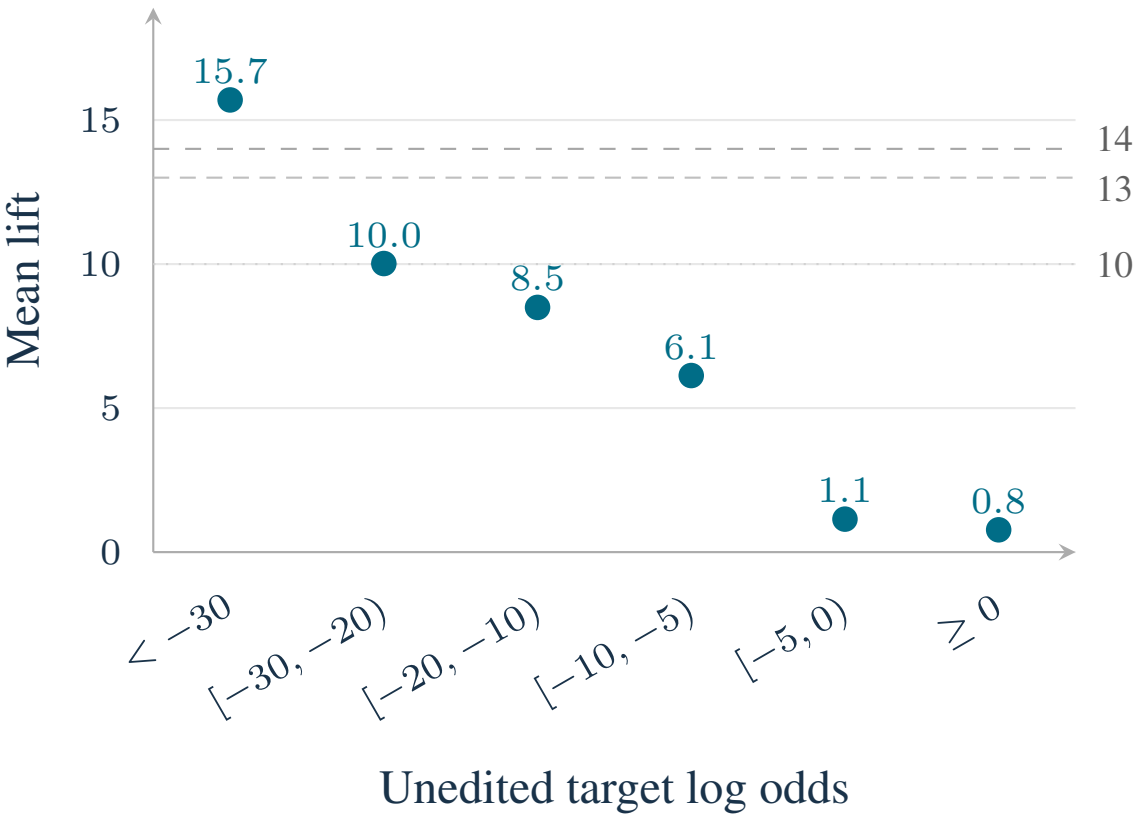
\begin{figure}[t]
\centering
\definecolor{rareplay}{HTML}{006D87}
\definecolor{rareplayink}{HTML}{193249}
\begin{tikzpicture}[text=rareplayink]
\pgfplotstableread[col sep=comma]{data/proof-followup/replay-association/bins.csv}\replaybins
\begin{axis}[
  axis lines=left,axis line style={gray!65},scale only axis,
  width=6.1cm,height=3.6cm,
  xmin=.5,xmax=6.5,ymin=0,ymax=18.9,
  xtick={1,2,3,4,5,6},
  xticklabels={{$<{-30}$},{$[-30,{-20})$},{$[-20,{-10})$},{$[-10,{-5})$},{$[-5,0)$},{$\geq 0$}},
  xticklabel style={rotate=30,anchor=north east},
  xtick style={draw=none},ytick style={draw=none},
  ytick={0,5,10,15},ymajorgrids,grid style={gray!18},
  tick label style={font=\scriptsize},
  xlabel={Unedited target log odds},ylabel={Mean lift},
  label style={font=\footnotesize},
  clip=false,
]
\draw[gray!70,dashed,thin] (axis cs:.5,14)--(axis cs:6.5,14);
\node[font=\scriptsize,anchor=west,text=gray!75!black,yshift=2pt] at (axis cs:6.5,14){14};
\draw[gray!50,densely dashed,thin] (axis cs:.5,13)--(axis cs:6.5,13);
\node[font=\scriptsize,anchor=west,text=gray!75!black,yshift=-2pt] at (axis cs:6.5,13){13};
\draw[gray!35,dotted,thin] (axis cs:.5,10)--(axis cs:6.5,10);
\node[font=\scriptsize,anchor=west,text=gray!75!black] at (axis cs:6.5,10){10};
\addplot[only marks,color=rareplay,mark=*,mark size=2.2pt,
  nodes near coords={\pgfmathprintnumber[fixed,fixed zerofill,precision=1]{\pgfplotspointmeta}},
  every node near coord/.append style={font=\scriptsize,text=rareplay,inner sep=1pt,yshift=2pt}]
  table[x=bin,y=mean_P] {\replaybins};
\end{axis}
\end{tikzpicture}
\caption{Mean shift in the target's log odds under Channel~7 (lift) at 2,723 replay positions, grouped post hoc by the target's unedited log odds. We excluded 516 positions selected because Channel~7 sampled the target. The remaining sites come from several sampling schemes. Bin sizes from left to right are 532, 745, 943, 228, 106 and 169. Horizontal lines show fixed biases of 10, 13 and 14.}
\label{fig:replay-association}
\end{figure}

\paragraph{Fixed histories.}
We indexed 900 historical traces at base 42 covering clean, Channel~7, $b=10$ and $b=13$ on both panels, plus $b=14$ on development. We forced identical prefixes across policies at 3,239 positions on 733 traces. We used BF16 and cached blocks of up to 512 tokens. Across 399 reference positions, the mean absolute difference in lift from an earlier uncached replay was 0.17.

Let $m_{ij}$ denote raw target log odds. Index $i$ controls earlier writes, with separate caches for off (0) and on (1). Index $j$ controls the current write. We measure
\[
\begin{aligned}
 A &= m_{01}-m_{00},\\
 P &= m_{11}-m_{00}\\
   &= \underbrace{(m_{10}-m_{00})}_{\text{earlier writes}}
     +\underbrace{(m_{11}-m_{10})}_{\text{current write}} .
\end{aligned}
\]
Thus $A$ measures a single write on an unedited cache. The persistent effect $P$ includes earlier writes starting at the last prompt position. For hit $k$, position $h_k$ predicts the target and $h_k+1$ predicts the token after it. We count exact hits only during thinking.

\paragraph{First hit on clean text.}
Our prespecified diagnostic was the paired change in $A$ from $h_1$ to $h_1+1$ on clean transfer traces. Of 100 problems, 43 contained a hit. The other 57 have no such pair. The mean rose from $2.00$ to $9.35$, an increase on all 43 problems (mean change $+7.35$, 95\% interval $[6.72,7.93]$). We resampled problems as pairs 10,000 times and took percentile intervals. All subsequent comparisons are exploratory.

Mean unedited log odds fell from $+8.22$ to $-31.72$. After filtering, both Channel~7 and $b=14$ assigned zero probability to an adjacent repeat in all 43 cases. We also forced the highest-scoring alternative non-special token under clean decoding. The next write was stronger after the target than after this alternative by $3.52$ on average $[2.33,4.58]$. The alternative can change the grammar.

\paragraph{Selection at a hit.}
An unlikely token often needs a large boost to survive sampling filters. Selecting positions where Channel~7 sampled the target can therefore exaggerate the association between low initial odds and large shifts. After excluding those 516 predictions, the mean shift was $+15.7$ where unedited log odds fell below $-30$ and $+0.8$ where they were nonnegative. This exploratory comparison still includes predictions following hits and positions chosen from loops.

At the 516 Channel~7 predictions selected by hits 1, 10, 20 or 40, Spearman's $\rho$ between $m_{00}$ and $P$ was $-0.96$. At the remaining sites $\rho=-0.66$ (Figure~\ref{fig:replay-association}). Both variables contain $m_{00}$ since $P=m_{11}-m_{00}$. We weight sites equally. Many share a trace, and selection rules differ across source policies.

\paragraph{Later hits on Channel~7 text.}
Of 100 traces per panel, 18 transfer and ten development traces reached hit 40 (Figure~\ref{fig:hit-replay}). Mean $P$ at hits 1 and 40 was $19.23$ and $5.96$ on transfer, and $18.38$ and $5.48$ on development. Paired changes were $-13.26$ $[-15.67,-10.54]$ and $-12.90$ $[-18.36,-7.18]$. One step later, the changes were $-0.23$ $[-0.86,0.37]$ and $-1.81$ $[-3.15,-0.55]$.

On transfer the contribution of earlier writes fell from $9.13$ to $1.85$ and that of the current write from $10.10$ to $4.11$. Mean $m_{00}$ rose from $-18.44$ to $-3.70$ and $m_{11}$ from $0.79$ to $2.26$. Thus the edited log odds rose even as the increment fell. Hit count, position and surrounding text changed together.

The 516 predictions immediately after these sampled hits across all eligible traces remain in Figure~\ref{fig:replay-association}. Channel~7 filtered out the target at every one.

\begin{table}[t]
\centering\small
\setlength{\tabcolsep}{3.4pt}
\begin{tabular}{@{}rrrrrr@{}}
\toprule
 & & \multicolumn{2}{c}{Raw (\%)} & \multicolumn{2}{c}{Filtered (\%)}\\
\cmidrule(lr){3-4}\cmidrule(lr){5-6}
Copies & $P$ & Ch.~7 & $b{=}14$ & Ch.~7 & $b{=}14$\\
\midrule
0  & $7.96$  & 9.66 & 67.63 & 10.34 & 79.43\\
1  & $2.43$  & 1.29 & 81.84 & 0.86 & 89.22\\
2  & $1.75$  & 0.49 & 85.03 & 0.00 & 88.16\\
8  & $-0.78$ & 0.78 & 99.99 & 0.00 & 100.00\\
31 & $-1.11$ & 23.08 & 100.00 & 22.59 & 100.00\\
\bottomrule
\end{tabular}
\caption{Mean target probabilities at 14 development loops under $b=14$. The first column counts copies forced since the streak began. Zero predicts the first copy. Filtered probabilities include temperature, top-$k$ and top-$p$. Values are rounded.}
\label{tab:replay-loop}
\end{table}

\paragraph{The first repeat in a loop.}
We aligned each of the 14 development streaks of at least 32 target tokens under $b=14$ at its first token $s$ (median hit number 43). At $s+1$, after forcing that token, the target logit rose by $2.50$ on average under Channel~7 and the competitor log-sum-exp rose by $0.07$, giving $P=2.43$. Bias 14 raised the target logit by 14 and left all competitors unchanged. The target survived filtering in one of 14 cases under Channel~7 and all 14 under bias (Table~\ref{tab:replay-loop}). Its mean filtered probability was 0.86\% under Channel~7 and 89.22\% under bias, with a lower value under Channel~7 in every pair.

After 31 forced copies, mean repeat probability reached 22.59\% under Channel~7. We chose these histories using future tokens, so the comparison cannot estimate how often either policy would reach them.

\section{Adaptive Bias and proof strategy}
\label{sec:adaptive-details}

Can we reproduce the effects of steering 30 channels by shifting one logit as a function of its current value relative to the rest of the vocabulary? The v6 study separates agreement on identical text from behavior when each policy generates its own text.

\subsection{Learning a scalar response}
For a fixed prefix, write $x=m_{00}$ and $y=m_{11}$ for the unedited and persistently edited log odds of token $c=49759$ (Appendix~\ref{sec:hit-replay}). We predict $y$ from $x$. During generation the model computes $x$ on its own history without channel edits. It adds $f(x)-x$ to logit $c$ before temperature and filtering, through the prediction of the first \closemark{}. The shift can have either sign. The rule uses neither a counter nor a special case after a hit.

\paragraph{Sample and weights.}
On each of 100 development theorems we scanned one clean history and one Channel~7 history. We stratified positions by source, unedited log odds and number of previous hits, then replayed both policies at the same 2,771 sampled prefixes. We gave equal total weight to eight log-odds bins with boundaries $-30,-20,-15,-10,-5,0,5$. This keeps common, low-probability positions from dominating the fit. Within bin $k$, a sampled position on history $i$ received weight proportional to $1/(T_{ik}\pi)$, where $T_{ik}$ counts eligible positions on that history in the bin and $\pi$ is the position's inclusion probability.

\paragraph{Selection.}
Five folds held out 20 theorems each, keeping both histories together. We compared an affine fit with
\[
 f(x)=\gamma_0+\gamma_1x+
       \sum_{\kappa\in K}\eta_\kappa(x-\kappa)_+,
\]
where $K=\{-30,-20,-10,-5,0\}$ and $z_+=\max(z,0)$. The pooled out-of-fold mean squared error fell from 14.504 to 13.796 nats$^2$. The reduction of 0.708 exceeded one paired jackknife standard error (0.230, deleting one theorem at a time), so the prespecified rule selected the spline.

\begin{figure}[t]
\centering
\begin{tikzpicture}
\begin{axis}[
  width=\columnwidth,height=.66\columnwidth,
  xlabel={Unedited target log odds $x$},ylabel={Logit shift (nats)},
  xmin=-40,xmax=15,ymin=-2,ymax=20,
  xtick={-40,-30,-20,-10,0,10},ytick={0,4,8,12,16,20},
  tick label style={font=\footnotesize},label style={font=\small},
  ymajorgrids,grid style={gray!20},axis lines=left,
  clip=false]
\addplot+[no marks,black!65,densely dashed] coordinates {(-40,14) (15,14)};
\addplot+[no marks,black!70,densely dotted,thick] coordinates {(-40,8.071835) (15,8.071835)};
\addplot+[no marks,color=teal!60!black,very thick] coordinates {
  (-40,18.397089) (-30,15.943509) (-20,11.994691)
  (-10,8.214859) (-5,3.021655) (0,2.794044) (15,-1.300820)};
\node[anchor=south east,font=\footnotesize] at (axis cs:15,14) {$b=14$};
\node[anchor=south east,font=\footnotesize] at (axis cs:15,8.071835) {$b^\star=8.07$};
\node[anchor=east,font=\footnotesize,text=teal!60!black] at (axis cs:-16,5) {Adaptive Bias};
\draw[teal!60!black,thin] (axis cs:-16,5) -- (axis cs:-8,6.14);
\end{axis}
\end{tikzpicture}
\caption{The frozen Adaptive Bias shift $f(x)-x$ and two constants. We fitted $b^\star$ to the same prefixes. We chose $b=14$ in the earlier development sweep by median exposure.}
\label{fig:adaptive-rule}
\end{figure}
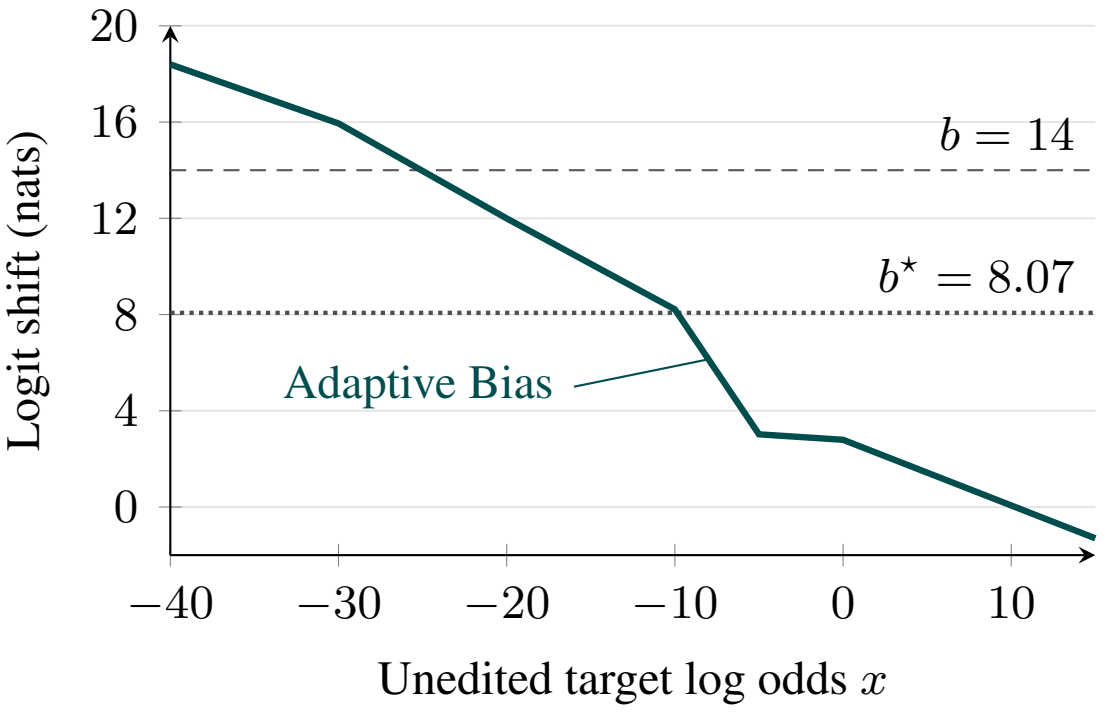

We refit on all development prefixes. The fitted intercept and slope were 8.58277 and 0.75464. In knot order the hinge coefficients were $-0.14952$, $0.01690$, $-0.66066$, $0.99312$ and $-0.22747$. The fitted shift falls from $+15.94$ at $x=-30$ to $+2.79$ at $x=0$ (Figure~\ref{fig:adaptive-rule}). We froze the full-precision spline and the least-squares constant shift $b^\star=8.07184$ before transfer.

\begin{table*}[t]
\centering\small
\setlength{\tabcolsep}{4.2pt}
\begin{tabular}{@{}llrrrrrrrrr@{}}
\toprule
 & & & & \multicolumn{3}{c}{Valid contradiction} & \multicolumn{2}{c}{Exposure} & \multicolumn{2}{c}{Tokens}\\
\cmidrule(lr){5-7}\cmidrule(lr){8-9}\cmidrule(l){10-11}
Panel & Policy & Runs & Pass & Main & Local & Total & Zero & In band & Thinking & All\\
\midrule
Transfer & Channel 7 & 200 &157&51&31&82&0&115&1,115,693&1,281,874\\
         & Adaptive Bias &200&156&32&30&62&86&15&812,321&982,828\\
Additional & Channel 7 &200&104&26&20&46&0&84&1,703,541&1,913,046\\
           & Adaptive Bias &200&118&14&20&34&82&4&1,507,863&1,719,516\\
\midrule
All evaluation & Channel 7 &400&261&77&51&128&0&199&2,819,234&3,194,920\\
               & Adaptive Bias &400&274&46&50&96&168&19&2,320,184&2,702,344\\
\bottomrule
\end{tabular}
\caption{Raw counts under the v6 review. Pass counts all strictly valid proofs. Main and Local partition valid proofs using contradiction. Zero and In band count runs with no target hits and with 3.46--6.54 hits per 1,000 thinking tokens, respectively. All tokens include thinking, public answers and failed attempts. Each transfer theorem contributes twice to these totals and once to the primary estimate.}
\label{tab:adaptive-runs}
\end{table*}

\paragraph{Fixed-prefix prediction.}
On 3,024 held-out prefixes from 100 transfer theorems, the root mean squared error for predicting $y$ was 3.42 nats for Adaptive Bias and 6.51 for $b^\star$. The reduction was 3.09 nats (paired 95\% interval $[2.89,3.29]$) with equal bin weights. Giving each history equal weight across its natural distribution of positions yielded errors of 3.79 and 8.36 nats. Table~\ref{tab:target-mae} compares both fits with a replay-only diagnostic that adds $y-x$ to the target logit using the edited model at each prefix. This matches raw target probability exactly. Competitors can still affect the probability after temperature scaling and filtering.

\begin{table}[t]
\centering\small
\begin{tabular}{@{}lrr@{}}
\toprule
Shift & Equal bins & Natural\\
\midrule
Fitted constant $b^\star$ & 15.15 & 0.630\\
Adaptive Bias & 11.60 & 0.528\\
Exact raw match $y-x$ & 0.62 & 0.035\\
\bottomrule
\end{tabular}
\caption{Mean absolute error in the target's sampling probability relative to Channel~7 in percentage points. We either give each log-odds bin equal weight or average positions at their natural frequencies within each history and then average histories.}
\label{tab:target-mae}
\end{table}

\paragraph{What a scalar shift cannot match.}
Let $V,U,S$ be the raw distributions under Channel~7, the unmodified model and a target-only shift on a common prefix. Write $V^{-c}$ for the conditional distribution excluding $c$, and let $d$ be Bernoulli KL divergence. Since $S^{-c}=U^{-c}$, the chain rule gives
\[
\begin{aligned}
 D_{\mathrm{KL}}(V\Vert S)={}&d(V_c\Vert S_c)\\
 &+(1-V_c)D_{\mathrm{KL}}(V^{-c}\Vert U^{-c}).
\end{aligned}
\]
Matching the target probability exactly eliminates the first term. The second is the minimum divergence attainable by any such shift. It accounted for 0.340 of 0.548 nats (62\%) under Adaptive Bias with equal bin weights on transfer, and 0.325 of 0.345 nats (94\%) under natural history frequencies. Other spellings of the target word supplied 73\% of that 0.325 (Appendix~\ref{sec:fisher}). These fractions describe distributional mismatch before filtering. They cannot apportion the difference in proof outcomes.

\paragraph{Other words and recent hits.}
In an exploratory check, the ten related tokens in Appendix~\ref{sec:lexical-neighborhood} had a mean log probability ratio of 4.22 nats under Channel~7 relative to clean, conditioning on the target being absent. The median across 1,000 draws of ten control tokens matched on clean conditional probability was 0.85. Both estimates use equal bin weights on transfer. Other tokens thus carry part of the distributional change. These measurements cannot establish which tokens influenced proof choice.

We also predicted the channel shift using $x$, history source, position and prior hit count. Adding time since the last hit and an indicator for a hit one step earlier reduced transfer error by only 0.013 nats (95\% interval $[0.005,0.021]$) with equal bin weights. We used no history features in generation.

\subsection{Free generation and masked review}
We generated 100 development completions each for Adaptive Bias and $b^\star$, then 400 evaluation completions for Adaptive Bias. We reused the prompts, checkpoint, seeds and decoding settings of the archived comparators. The 100 transfer theorems have two seeds each. The 200 additional theorems from the SAE study have one each (Appendix~\ref{sec:proof-replication}). No SAE intervention was applied. On development, the fresh review counted 17, 27, 19, 20 and 19 valid proofs using contradiction for clean, Channel~7, $b=14$, $b^\star$ and Adaptive Bias, respectively. We excluded development from inference.

\paragraph{Range of the fitted rule.}
We checked all 600 new runs against the archived prediction records. We count each step up to and including the first closing marker, or every step when the run never closes. Across 400 adaptive evaluation runs, 2,933 of 2,320,583 inputs (0.126\%) fell outside the development fit range of $[-52.78,15.02]$ nats, with 2,930 below and three above. The fitted shift was negative at 276 steps (0.012\%). These events were sparse within runs but occurred at least once in 263 and 138 runs, respectively. On development, the corresponding counts of out-of-range inputs and negative shifts were 497 and 27 in 308,755 adaptive steps, and 485 and zero in 316,730 constant-bias steps.

\paragraph{Fresh judgments.}
We mixed 600 new completions with 1,300 archived ones. Deduplication gave 1,615 distinct theorem and public-answer pairs. Two GPT-6.2 Sol sessions divided the validity review and a third classified method, all at medium reasoning effort. The two tasks used independent shuffles and hidden policy labels. We checked both scoring files against their frozen hashes before decoding assignments and restoring 285 duplicates. All v6 estimates use the new labels. On the same 400 Channel~7 outputs, 12 gained the joint label and seven lost it relative to v3.5, moving the count from 123 to 128. Table~\ref{tab:proof-replication} retains its original labels. Table~\ref{tab:adaptive-transfer} compares four arms within v6. We also compared exact public strings without normalization. Adaptive Bias matched clean on 51 of 100 problems at base 1042 and 55 at base 2042. Channel~7 matched none at either base.

\paragraph{Transfer under the second review.}
Within v6, the difference from clean on transfer was $+3.0$ points (95\% interval $[-0.5,7.0]$) for Adaptive Bias and $+13.0$ $[7.0,19.5]$ for Channel~7. Of 136 pairs where both clean and Channel~7 passed under these grades, 22 used contradiction only with Channel~7 and two only under clean. This sensitivity check uses the same generated texts as v3.5.

\paragraph{Primary inference.}
We used one prespecified generation test, with the paired estimator and standard error in Appendix~\ref{sec:proof-replication}. We averaged seeds within theorem and resampled theorems within panel 10,000 times, carrying all arms and seeds together (PCG64 seed 20261222). The gain for Channel~7 over Adaptive Bias was 10 points on transfer $[4,16]$ and six on additional theorems $[0,12]$. This yields $(10+2\times6)/3=7.33$ points ($t=3.37$, 280.26 degrees of freedom, two-sided $p=0.00085$). Counting each run equally instead gives $32/400=8$ points. For strict validity alone, the secondary difference was $60.83\%-65.33\%=-4.50$ points $[-9.33,0.33]$.

\begin{table}[t]
\centering\small
\setlength{\tabcolsep}{3pt}
\begin{tabular}{@{}lrrr@{}}
\toprule
Contradiction use & Transfer & Additional & All\\
\midrule
Both &54&23&77\\
Channel 7 only &19&13&32\\
Adaptive Bias only &4&3&7\\
Neither &60&49&109\\
\midrule
Both proofs valid &137&88&225\\
\bottomrule
\end{tabular}
\caption{Use of main or local contradiction among jointly valid pairs in v6, by evaluation panel.}
\label{tab:adaptive-switches}
\end{table}

\begin{table}[t]
\centering\small
\begin{tabular}{@{}lrrr@{}}
\toprule
 & \multicolumn{3}{c}{Adaptive Bias}\\
\cmidrule(l){2-4}
Channel 7 & Main & Local & Other\\
\midrule
Main    &42&5&\textbf{21}\\
Local   &1&29&\textbf{11}\\
Other &\textbf{0}&\textbf{7}&109\\
\bottomrule
\end{tabular}
\caption{Contradiction in the second review’s 225 pairs with two valid proofs. Other includes direct and inductive proofs. Bold cells mark a difference in whether the proof uses contradiction.}
\label{tab:adaptive-method-cross}
\end{table}

\paragraph{Which pairs contributed?}
Across all 400 pairs, 51 favored Channel~7 on the joint outcome, 19 favored Adaptive Bias and 330 tied. Among pairs with two valid proofs (Table~\ref{tab:adaptive-switches}), the net count was $32-7=25$. With the full allocation as denominator, these pairs contributed $+5.83$ points $[2.83,9.00]$. The 173 pairs that both closed with at least one failed proof contributed $+1.50$ points $[-1.50,4.50]$ (19 versus 12). The two pairs with an unclosed run contributed zero. The 225 jointly valid pairs here differ from the 225 jointly closed pairs against $b=14$ in the replication. Neither subset was fixed in advance by theorem identity.

\begin{table}[t]
\centering\small
\setlength{\tabcolsep}{3pt}
\begin{tabular}{@{}lrr@{}}
\toprule
Outcome & Difference & 95\% CI\\
\midrule
Valid contradiction & $+7.33$ & $[3.00,11.67]$\\
\quad Main & $+7.17$ & $[4.17,10.17]$\\
\quad Local & $+0.17$ & $[-3.33,3.67]$\\
Any strict pass & $-4.50$ & $[-9.33,0.33]$\\
Public proof & $-0.33$ & $[-1.00,0.00]$\\
Zero hits & $-41.67$ & $[-47.17,-36.33]$\\
In fixed band & $+43.33$ & $[37.67,49.00]$\\
\midrule
Thinking tokens & $+1{,}158$ & $[767,1{,}558]$\\
All tokens & $+1{,}144$ & $[748,1{,}544]$\\
\bottomrule
\end{tabular}
\caption{Channel~7 minus Adaptive Bias with equal weight per theorem. The first seven rows give percentage points and the last two give mean differences in generated tokens. Intervals have marginal coverage. Only the first row was the primary generation test.}
\label{tab:adaptive-weighted}
\end{table}

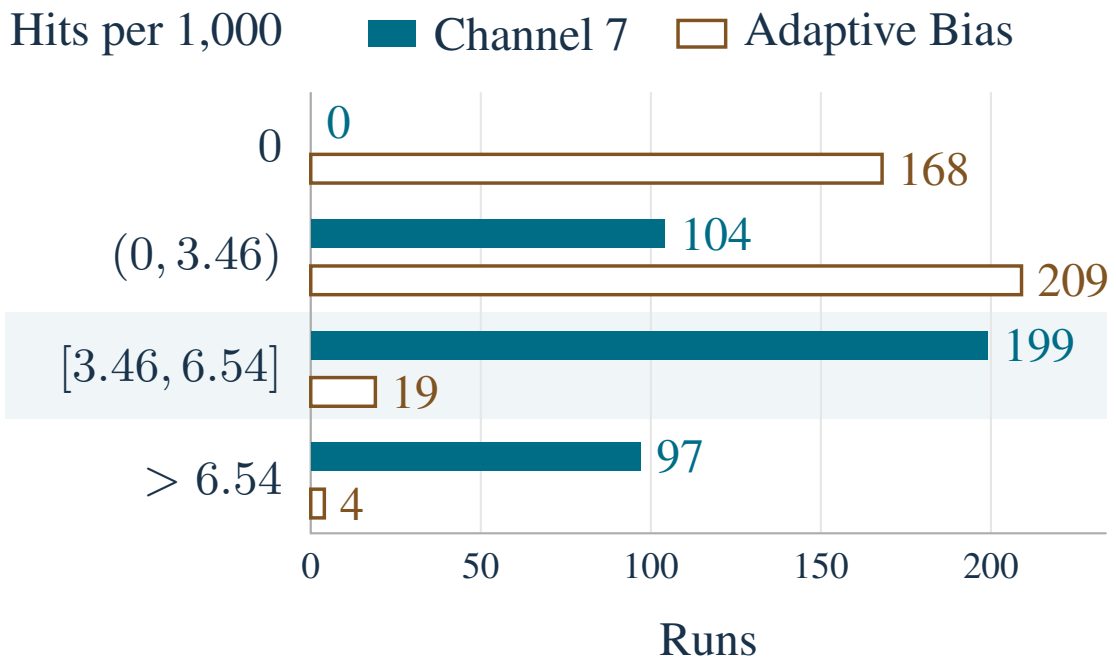
\begin{figure}[t]
\centering
\begingroup
\definecolor{exposurechannel}{HTML}{006D87}
\definecolor{exposureadaptive}{HTML}{805321}
\definecolor{exposureink}{HTML}{193249}
\begin{tikzpicture}[x=.64pt,y=1pt,font=\footnotesize,text=exposureink,
  every node/.style={inner sep=0pt},
  channel bar/.style={fill=exposurechannel},
  adaptive bar/.style={draw=exposureadaptive,fill=white,line width=.65pt}]
\node[anchor=east] at (-8,109) {Hits per 1,000};
\path[channel bar] (17,106.5) rectangle (31,111.5);
\node[anchor=west] at (36,109) {Channel 7};
\path[adaptive bar] (108,106.5) rectangle (122,111.5);
\node[anchor=west] at (127,109) {Adaptive Bias};

\fill[exposurechannel!6] (-90,36.5) rectangle (234,56.5);
\foreach \tick in {0,50,100,150,200} {
  \draw[gray!20,line width=.4pt] (\tick,15) -- (\tick,98);
  \node[anchor=north,font=\scriptsize] at (\tick,11.5) {\tick};
}
\draw[gray!65,line width=.4pt] (0,98) -- (0,15) -- (234,15);
\node at (117,-5) {Runs};

\foreach \bin/\row/\channel/\adaptive in {
  {$0$}/88/0/168,
  {$(0,3.46)$}/67/104/209,
  {$[3.46,6.54]$}/46/199/19,
  {$>6.54$}/25/97/4
} {
  \node[anchor=east] at (-8,\row) {\bin};
  \ifnum\channel>0\relax
    \path[channel bar] (0,{\row+1.7}) rectangle (\channel,{\row+7.1});
  \fi
  \path[adaptive bar] (0,{\row-7.1}) rectangle (\adaptive,{\row-1.7});
  \node[anchor=west,xshift=2.8pt,text=exposurechannel] at (\channel,{\row+4.4}) {\channel};
  \node[anchor=west,xshift=2.8pt,text=exposureadaptive] at (\adaptive,{\row-4.4}) {\adaptive};
}
\end{tikzpicture}%
\endgroup
\caption{Target hits per 1,000 thinking tokens in 400 runs per policy, including unfinished runs. Shading marks the middle half of Channel~7 development rates.}
\label{fig:adaptive-exposure}
\end{figure}

\paragraph{Exposure and resource use.}
Channel~7 hit the target in all 400 evaluation attempts and landed in its development band on 199. Adaptive Bias had 168 zero-hit attempts and reached the band on 19. Neither policy produced adjacent repeats. The two policies delivered 398 and 399 proofs respectively.

Median target hits per thousand thinking tokens were 4.80 (quartiles 3.32 and 6.49) for Channel~7 and 0.22 (0 and 1.25) for Adaptive Bias. The fixed band in Figure~\ref{fig:adaptive-exposure} measures how often each policy reached the range seen on development with Channel~7. The higher band count reflects more consistent attainment of that range, even though the adaptive rates cluster tightly near zero.

Table~\ref{tab:adaptive-weighted} reports mean differences with equal weight per theorem. Over all attempts, Adaptive Bias saved 492,576 completion tokens, including a reduction of 499,050 thinking tokens and an increase of 6,474 other tokens. Dividing total costs by strict passes gives 9,863 tokens for Adaptive Bias and 12,241 for Channel~7. The ordering reverses for valid proofs using contradiction. We estimated the uncertainty of this ratio after the main analysis. For each policy $j$ we divide completion tokens $T_j$ across all attempts by the count $Y_j$ of valid proofs using contradiction. The saving for Channel~7 relative to Adaptive Bias is
\[
 100\left(1-\frac{T_{\rm Ch}/Y_{\rm Ch}}{T_{\rm Ad}/Y_{\rm Ad}}\right)\%.
\]
We recomputed the ratio in each paired theorem resample using the primary resampling scheme. Over the 400 actual pairs, the costs were 24,960 versus 28,149 tokens, a saving of 11.33\% (95\% percentile interval $[-4.08,24.97]\%$). Averaging each theorem's tokens and successes over seeds before summing gave 29,356 versus 34,014, a saving of 13.69\% $[-3.82,28.66]\%$. Both intervals include zero.

\paragraph{How much of the fixed-bias gap closed?}
Under v6 grades, the theorem-weighted rate of valid proofs using contradiction was 14.00\% for $b=14$. Relative to this reference, Adaptive Bias recovered $7.67/15.00=51.1\%$ of the Channel~7 gain (paired 95\% interval $[30.1,75.8]\%$). This descriptive fraction combines delivery and method choice.

\section{Exploratory review of the 39 discordant pairs}
\label{sec:adaptive-review}
We rechecked all 39 v6 pairs with two strict passes and exactly one use of contradiction (Table~\ref{tab:adaptive-method-cross}). The 23 transfer and 16 additional pairs cover 37 distinct theorems because transfer problems 27 and 30 each appear twice. The main analysis retains the original grades.

\paragraph{Masking.}
Three fresh GPT-6.2 Sol contexts at medium reasoning effort each read all 78 theorem--answer records. Each context saw a separate random order and anonymous identifiers, with repeated theorems in different batches. We withheld the intervention, seed, pair assignments, earlier labels and private reasoning. One context applied the original validity rubric and another applied the original method rubric. A third annotated how the argument used the contrary assumption. We verified coverage, input hashes and all three frozen SHA-256 receipts before linking judgments to conditions.

\begin{table}[t]
\centering\small
\begin{tabular}{@{}lrr@{}}
\toprule
& \multicolumn{2}{c}{Original direction}\\
\cmidrule(l){2-3}
Fresh assessment & Channel 7 & Adaptive\\
\midrule
Same direction, both pass & 26 & 7\\
Both use it, both pass & 2 & 0\\
Opposite direction, both pass & 0 & 0\\
One proof needs a local fix & 4 & 0\\
\midrule
All selected pairs & 32 & 7\\
\bottomrule
\end{tabular}
\caption{Reassessment of selected uses of contradiction. The column identifies the only policy credited with contradiction in the original pair. Among 35 pairs still passing on both sides, 33 retained their direction.}
\label{tab:rechecked-switches}
\end{table}

\paragraph{Where judgments differed.}
The two method assessments agreed on whether 76 of 78 proofs used contradiction. The fresh reviewer identified an additional local argument in the adaptive proof on transfer problem 73 (base 2042) and an alternative proof by contradiction on additional problem 126 (base 2042). This made both pairs ties. Four other pairs lost joint validity. The fresh reviewer marked local gaps in two Channel~7 proofs (transfer 67 at base 2042 and additional 125 at 1042) and two adaptive proofs (additional 184 at 2042 and 248 at 1042). No pair reversed direction (Table~\ref{tab:rechecked-switches}).

\paragraph{What does the assumption do?}
The separate annotation distinguishes an \emph{intermediate} use, in which the contrary premise supports a deduction before the final conflict, from a \emph{terminal} use, in which an independently obtained result conflicts with the premise. The other options were absent and unclear. An intermediate use in any subargument takes precedence. We asked about the written deductions irrespective of validity.

Of the originally positive proofs, 22 had intermediate and ten had terminal uses under Channel~7, versus four and three under Adaptive Bias. Among the 33 confirmed switches, the respective counts were 17 and nine versus four and three. Both roles can qualify under the original rubric.

This same-family audit selected pairs on earlier grades. It cannot detect missed switches or estimate how often assumptions supported intermediate deductions across all 400 pairs.

\paragraph{Two ways to use a negated claim.}
Two transfer pairs selected after review illustrate the distinction. On problem 30 (base seed 1042), Adaptive Bias grouped the harmonic series into dyadic blocks to show $S_{2^m-1}>m/2$, where $S_N$ is the $N$th partial sum. Channel~7 assumed convergence. That assumption implied $S_{2N}-S_N\to0$, in conflict with
\[
 S_{2N}-S_N=\sum_{n=N+1}^{2N}\frac1n\geq\frac12.
\]
On problem 64 (base seed 2042), both proofs of compactness selected one member of an open cover for each point of a finite space. Channel~7 assumed a cover with no finite subcover, then used the same construction to contradict that assumption. The logical framing changed, and the finite subcover was identical in form.

\section{What the contrary assumption contributes}
\label{sec:structure-audit}
\paragraph{Two samples.}
We conducted two exploratory annotations on disjoint generations of the 100 transfer theorems. The first asks how a premise functions in a public proof. The second asks whether a draft develops a contradiction argument before the proof is written. The public-proof audit uses the two replication seeds and selects switches. The draft audit uses the earlier draw and includes all problems. Neither analysis changes the frozen validity or method grades.

\paragraph{Independent readings.}
We used a fresh read-only context per packet, with no prior conversation, external tools or cross-packet memory. Each reader received only an opaque identifier, the theorem and either the public proof or the complete thinking text. The grouping key, seed, earlier judgments and paired text were withheld. No packet contained two texts about the same theorem. The readers were GPT-6.2 Sol and GPT-6.1 Terra, both OpenAI models at medium reasoning effort. We froze all four ledgers and checked record coverage, input digests and SHA-256 receipts before linking labels to assignments. We keep disagreements.

\paragraph{Public proof roles.}
Both readers independently examined both sides of all 23 switches in Table~\ref{tab:clean-switches} (46 proofs, 21 theorems). Seventeen texts had earlier annotations in the adaptive comparison, including 15 of the 21 steered proofs originally credited with contradiction. Neither reader saw those annotations. Each reader saw six packets. We retained the rubric from Appendix~\ref{sec:adaptive-review}. A contrary assumption can supply information needed for an intermediate deduction, or it can conflict with an independently obtained conclusion only at the end. A one-step exclusion counts as terminal. If both roles occur, intermediate takes precedence. The other labels are absent and unclear. This task addresses logical dependence and does not score mathematical correctness.

\begin{table}[t]
\centering\small
\setlength{\tabcolsep}{3pt}
\begin{tabular}{@{}lrrrrr@{}}
\toprule
Proof & $n$ & I/I & T/T & A/A & Split\\
\midrule
Channel~7, main & 11 & 6 & 4 & 0 & 1\\
Channel~7, local & 10 & 9 & 0 & 0 & 1\\
Channel~7, all uses & 21 & 15 & 4 & 0 & 2\\
Clean, no use & 21 & 0 & 1 & 19 & 1\\
\midrule
Clean, use & 2 & 0 & 1 & 0 & 1\\
Channel~7, no use & 2 & 0 & 0 & 2 & 0\\
\bottomrule
\end{tabular}
\caption{Structure of both sides of the 23 public switches. Use is the frozen v3.5 method label. The new readers could agree on intermediate (I), terminal (T), absent (A) or unclear (unused), or split. The first two rows partition the 21 steered uses.}
\label{tab:proof-roles}
\end{table}

\paragraph{Main and local contradiction.}
Of the 11 switches from no contradiction to main contradiction, both readers judged the role intermediate in six and terminal in four. They disagreed on one. For the ten switches to local contradiction, they agreed on an intermediate role in nine. These exploratory counts distinguish the scope of a contradiction argument from the role of its premise.

\paragraph{Where readers differed.}
The readers agreed on 42 of 46 texts ($\kappa=0.86$, Table~\ref{tab:proof-roles}). Both assigned 16 intermediate and five terminal roles among the 21 Channel~7 proofs originally scored as using contradiction. The intermediate sets differed on problems 3 (base 1042) and 64 (base 2042). For problem 64, one reader held that assuming noncompactness supplied the particular open cover used in the construction. The other saw a construction applicable to any cover, with the assumption used only at the end. In the clean proof of problem 27 (base 1042), a step placing a point inside an open set was read as either an intermediate deduction or a one-step exclusion. On the two clean-only uses Sol recorded one intermediate and one terminal role, Terra two terminal roles.

On the 15 overlapping steered uses, Sol agreed with the earlier annotation in 12 cases and Terra in 14. We used the fresh readings for the complete set. The fourth disagreement between the new readers concerned a one-step exclusion in the clean proof of problem 55 (base 2042). Both readers also marked the clean proof of problem 73 (base 2042) as terminal, though its original method label did not credit contradiction. These readings describe the roles of premises under a separate rubric. They leave the original switch set intact. Problem 92 (base 2042), flagged by the earlier validity regrade, is one of the 15 jointly intermediate cases. Setting it aside would leave 14 of 20. This audit and the earlier exploratory count of 13 in Appendix~\ref{sec:switch-regrade} use different readings and subsets.

\paragraph{Reading the draft.}
Sol read both drafts for every theorem at base 42. Terra independently read both for the first 30 theorems in a fixed hash order. We used the SHA-256 of the decimal case number prefixed by \tok{trace-v7-double:}. Each packet contained five complete drafts. We marked blocks of up to 300 characters, mapping the evidence back to token spans. A location identifies a passage and does not pinpoint a decision token. Each reader recorded the first mention or plan, contrary assumption, dependent deduction and conflict, and classified the final route in the draft.

A complete attempt requires a contrary premise and an explicit conflict for the same goal. The premise may concern a local step. A mention alone earns no credit. The reader must link the steps, since the first instances can belong to different approaches. We include completed arguments subsequently abandoned or mathematically flawed. We distinguish a dependent intermediate step from a conflict used only to close an argument. These observations concern the generated draft and cannot establish the model's internal computation.

\paragraph{Masking and inference.}
The draft rubric revealed the two possible policies and asked for a forced guess as the last field of each judgment. Wording can disclose the intervention. We compare guesses with the balanced assignment and report unweighted Cohen's $\kappa$ on the shared records. For changes in complete attempts and in those with intermediate deductions, we resample 100 theorem pairs with replacement 10,000 times and report marginal percentile intervals. These intervals condition on the single draw and the primary reader. We compare each draft only with the original v3.5 public grade for that same generation at base 42. The primary reviewer identified the condition for 195 of 200 drafts. Each reviewer guessed correctly on 59 of 60 shared records. Masking thus offered limited protection against reviewer expectations.

\begin{table}[t]
\centering\small
\setlength{\tabcolsep}{2.8pt}
\begin{tabular}{@{}lrrrrrr@{}}
\toprule
&\multicolumn{2}{c}{Sol, all}&\multicolumn{2}{c}{Sol, subset}&\multicolumn{2}{c}{Terra, subset}\\
\cmidrule(lr){2-3}\cmidrule(lr){4-5}\cmidrule(lr){6-7}
Draft & C & S & C & S & C & S\\
\midrule
Records &100&100&30&30&30&30\\
Mention or plan &41&98&15&29&15&29\\
Assumption &56&90&18&28&17&26\\
Deduction &48&76&16&22&15&22\\
Conflict &54&89&18&28&17&25\\
Complete &54&89&18&28&17&25\\
\quad Intermediate &47&74&16&21&15&21\\
\quad Terminal &7&15&2&7&2&4\\
Mention, incomplete &2&9&1&1&1&4\\
\midrule
Final route, main &24&50&11&19&9&19\\
\quad Local &13&18&3&4&4&4\\
\quad Direct &59&30&16&7&17&7\\
\quad Induction &3&2&0&0&0&0\\
\quad Unclear &1&0&0&0&0&0\\
\midrule
Correct arm guess &97&98&29&30&29&30\\
\bottomrule
\end{tabular}
\caption{Draft evidence at base 42 under clean (C) and steering (S). The last four columns cover the same 30 pairs. An argument can proceed without explicitly naming its method. No draft received the final route label abandoned.}
\label{tab:draft-audit}
\end{table}

\paragraph{Attempt versus adoption.}
In 37 pairs only the steered draft completed an attempt. In two only the clean draft did (difference $+35$ percentage points, 95\% interval $[25,45]$). For intermediate use the counts were 31 and four ($+27$ points, $[17,37]$). Of 89 steered drafts with a complete attempt, 43 yielded a valid proof using contradiction, 25 a valid proof without it and 21 a proof that failed review. The clean counts were 27, 14 and 13.

\begin{table}[!htbp]
\centering\small
\setlength{\tabcolsep}{4pt}
\begin{tabular}{@{}lrrrrrr@{}}
\toprule
& & \multicolumn{2}{c}{Last route} & \multicolumn{2}{c}{Valid use} & \\
\cmidrule(lr){3-4}\cmidrule(lr){5-6}
Attempt in & $n$ & S & C & S & C & Net\\
\midrule
Steered only &37&20&0&9&0&$+9$\\
Both &52&12&1&12&5&$+7$\\
Clean only &2&0&0&0&0&0\\
Neither &9&0&0&0&0&0\\
\midrule
All pairs &100&32&1&21&5&$+16$\\
\bottomrule
\end{tabular}
\caption{Pairs by completed attempt. S and C count uses of contradiction unique to the steered or clean condition in the last draft approach or a valid public proof. Net counts gains minus losses in valid use.}
\label{tab:draft-breakdown}
\end{table}

\paragraph{How the 16 net gains divide.}
Of the 52 pairs with two complete attempts, 37 clean and 48 steered drafts ended with a contradiction approach (Table~\ref{tab:draft-breakdown}). Twelve pairs gained that final route and one lost it. On these same theorems, valid public proofs using contradiction rose from 27 to 34, with 12 gains and five losses. The other nine net gains came from pairs with a completed attempt only under steering. This post hoc split groups pairs by generated behavior and cannot establish a causal pathway.

\paragraph{When both public proofs passed.}
The v3.5 review gave two strict passes on 60 theorems. This separate comparison also gives 12 switches toward contradiction and one away, now in the public proof. In five of the twelve pairs only the steered draft completed an attempt. In seven both did. The final draft approach changed from direct to main contradiction in five, direct to local in four, induction to main in one and local to main in two.

\paragraph{Agreement and conspicuous wording.}
On 60 shared drafts (Table~\ref{tab:draft-audit}), readers agreed on completion in 56 ($\kappa=0.83$), structural role in 55 ($\kappa=0.85$) and final route in 55 ($\kappa=0.86$). All four disagreements over completion were terminal uses for Sol and absent for Terra. Each reader recognized all 30 steered and 29 clean drafts. The conspicuous wording could have biased both readers.

\begin{table}[t]
\centering\small
\setlength{\tabcolsep}{4pt}
\begin{tabular}{@{}lrrrr@{}}
\toprule
 & \multicolumn{4}{c}{Public proof method}\\
\cmidrule(lr){2-5}
Draft route & Main & Local & Direct & Induct.\\
\midrule
\multicolumn{5}{@{}l}{\emph{Clean}}\\
Main &19&5&0&0\\
Local &0&10&1&2\\
Direct &1&1&57&0\\
Induction &0&0&0&3\\
Unclear &0&0&1&0\\
\midrule
\multicolumn{5}{@{}l}{\emph{Channel 7}}\\
Main &35&10&5&0\\
Local &0&12&6&0\\
Direct &0&2&28&0\\
Induction &0&0&0&2\\
\bottomrule
\end{tabular}
\caption{Final route in the draft (Sol) and method in the corresponding public proof (frozen v3.5 review). All 100 original draws per condition are included regardless of validity. Main and Local refer to contradiction.}
\label{tab:draft-route}
\end{table}

\paragraph{The last approach in a draft.}
Of drafts ending with contradiction, 34/37 clean and 57/68 steered led to public proofs using it (Table~\ref{tab:draft-route}). Two further proofs per condition used it. Binary agreement on any use was 95/100 for clean and 87/100 for steering (91\% overall). This cross-check assesses consistency across texts and cannot establish validity or exclude reader bias.

\section{The same rule on two other tasks}
\label{sec:other-tasks}
We also applied the channel rule of Section~\ref{sec:method} to two tasks where the edit targets a single decision. The first suppresses an unwanted word once. The second promotes the end of thinking at every step. Observed accuracy was similar under a single-logit bias and the channel edit, although their token costs differed on the stopping task. Both tasks reuse problems from the companion AP study \citep{anonymous2026ap} and provide no independent replication across manuscripts.

\begin{table*}[t]
\centering\small
\begin{tabular}{@{}rrrrrrrrr@{}}
\toprule
Dose & Correct EOS & Wrong & Unscorable & Private cap & Public cap & Closes & Close median & Total tokens \\
\midrule
0 & 52 & 1 & 0 & 175 & 1 & 54 & 827 & 406,072 \\
1 & 118 & 4 & 0 & 104 & 3 & 125 & 653 & 322,204 \\
1.4 & 158 & 26 & 2 & 39 & 4 & 189 & 435 & 206,822 \\
1.5 & 166 & 32 & 2 & 22 & 7 & 206 & 359 & 169,206 \\
2 & 154 & 57 & 3 & 0 & 15 & 226 & 12 & 70,755 \\
\bottomrule
\end{tabular}

\caption{Answer delivery on 229 matched questions at every tested closing dose. The five outcome columns partition the questions. Closes counts actual markers, with one-based median position among those runs. Unscorable includes one, one and three runs without a marker at doses 1.4, 1.5 and 2 respectively. Tokens include private and public output.}
\label{tab:delivery}
\end{table*}

\subsection{Suppressing one word in an arithmetic problem}
\label{sec:arithmetic}
We revisit GSM8K train question 5623 \citep{cobbe2021training}, whose correct answer is 12. After 57 reasoning tokens, DeepSeek-R1-Distill-Qwen-1.5B \citep{deepseek2025r1} continues “Next, one-third of the” with \tok{remaining}. It then takes a third of 24 students instead of 30 and answers 14. We rank all 250,880 channels by $|s_{\ell j}|$ in Equation~\ref{eq:score} for \tok{remaining} (9664, leading space). We add $-3\,\operatorname{sign}(s_{\ell j})$ once to the top 30, which span 11 of 28 layers.

Under greedy decoding with a 768-token cap, the probability of \tok{remaining} falls from 53.97\% to 0.12\%. Its logit drops by $6.453125$, far less than the raw projection of $-53.650$. Another word, \tok{students}, wins. The base becomes 30 and the model answers 12. All 497 response tokens, including the prefix, match AP's repair. AP fitted 32 offsets in layer 20 from an activation contrast and a margin gradient. Our selection uses only the unwanted word and the model weights. We count this shared repair once.

\paragraph{Authored variants.}
We froze both the channel edit and a one-step bias of $-6.453125$ on \tok{remaining}. Of 64 variants, clean chose the correct base on 63. Both interventions repaired the sole error, producing the same 450-token suffix. Correct public answers at EOS numbered 34 for clean, 35 for the edit and 38 for bias. The 48 explicit variants allowed 256 public tokens and the 16 closer paraphrases allowed 512, matched across policies within each panel. Getting the base right leaves room for later errors.

\paragraph{Checks.}
The prefix has 57 reasoning tokens after 72 prompt tokens and is held fixed in the paired run. The 768-token limit includes the reasoning prefix. The pinned DeepSeek checkpoint revision is \tok{ad9f0ae0}. Its clean generation matches the archived clean sequence although the runtime logit hash differs. The independent CPU check recomputes the ranking from weights converted to FP16 and checks the actual addends. AP also tested a separate static alignment rule restricted to 32 channels in layer 20. The two doses are in different units. Identical output sequences do not imply identical hidden states.

\subsection{Closing earlier changes answer delivery}
\label{sec:delivery}
\paragraph{Shared questions and new decoding.}
After a 100-question pilot, AP studied 1,219 GSM8K test questions \citep{anonymous2026ap}. We selected the first 229 completed records in that fixed order. We matched IDs and record hashes. All 229 appear in AP's 410-question cutoff comparison, and 46 also appear in its 244-question prefix study. AP's adaptive procedure used completed traces to choose when and how strongly to intervene.

We decoded clean and edited responses anew from each prompt with Qwen3.5-2B. The edit promotes \closemark{} through the same 30 channels at every thinking step. We calibrate a direct bias on 50 questions, compare on the other 179 and test both frozen settings on 64 training questions. All arms use FP16 greedy decoding with a 2,000-token total cap and a 512-token public cap. Correct delivery requires closure, a public numeric answer matching the frozen key and normal EOS.

\paragraph{Closing and answering correctly.}
At dose 1.5 the edit recovers 121 capped clean cases and loses seven clean successes. Correct deliveries rise from 52 to 166 while token use falls by 58.3\% (Table~\ref{tab:delivery}). We chose 1.5 on this grid. Increasing the dose to 2 clears every private cap and saves a further 98,451 tokens. It gains 21 correct deliveries but loses 33. The median close moves from token 359 to 12, measured on the different sets of runs that closed.

Reducing a common hesitation cue gives a related warning. Subtracting the mean of two \tok{Wait} output rows from the target row before channel selection at dose 1 cuts private \tok{Wait} counts from 1,100 to 85. Correct deliveries also fall, from 118 to 96.

\paragraph{Direct closing bias.}
We add $b$ to the closing logit at each private step. For a given greedy prefix, this can change the next token only by selecting the marker. On the 50 calibration questions, $b=10$ came closest to dose 1.5 in total tokens (41,351 versus 42,385). On the remaining 179, both interventions recovered 77 of the same clean failures. The edit used 16.1\% fewer tokens than bias (Table~\ref{tab:close-bias}).

\begin{table}[t]
\centering\small
\setlength{\tabcolsep}{3.8pt}
\begin{tabular}{@{}lrrrr@{}}
\toprule
 & \multicolumn{2}{c}{Test subset (179)} & \multicolumn{2}{c}{Train split (64)}\\
\cmidrule(lr){2-3}\cmidrule(l){4-5}
Method & Correct & Tokens & Correct & Tokens\\
\midrule
Clean & 40 & 317,333 & 17 & 112,541\\
Bias 10 & 133 & 151,068 & 52 & 54,874\\
Dose 1.5 & 131 & 126,821 & 48 & 53,498\\
\bottomrule
\end{tabular}
\caption{Correct deliveries and total tokens. The 179 cases were held out of bias calibration but included in dose selection. We froze both settings before the 64-question comparison.}
\label{tab:close-bias}
\end{table}

\paragraph{Testing the frozen settings.}
We screened the 64 training questions against available experiment archives. For bias we replayed the clean tokens to the first position at which bias would select the marker, forced it there and resumed greedy decoding. This preserves the clean prefix despite numerical variation between runs. Token totals exclude the research cost of replay.

Ten questions succeeded only with bias 10 and six only with dose 1.5. Bias used 2.6\% more tokens and its accuracy advantage was 6.25 points (95\% paired bootstrap interval $[-6.25,18.75]$). A random edit matched by layer and sign delivered six correct answers in 122,920 tokens. At lower realized cost, dose 2 delivered 49 in 18,450 tokens and bias 16 delivered 54 in 18,205. Bias 16 closed at the first token on every question. The model could still calculate in public, so correct delivery need not imply it had solved the problem before closure.

\paragraph{Additional records.}
The delivery experiments use Qwen3.5-2B revision \tok{15852e8c}. Dose 1.4 recovers 111 capped clean cases, including one public cap, and loses five clean-correct cases. Relative to dose 1.5, dose 1.4 gains 15 and loses 23 correct releases. The grading audit reviews flagged and ambiguous extractions, preserves the frozen keys, and distinguishes a missing scorable answer at EOS from reaching either cap. Table~\ref{tab:delivery-length} gives the median generated lengths and lexical counts, which are separate from the close-position medians.

\begin{table}[t]
\centering\small
\begin{tabular}{@{}rrr@{}}
\toprule
Dose & Median tokens & Private \tok{Wait} \\
\midrule
0 & 2,000 & 1,198 \\
1 & 1,467 & 1,100 \\
1.4 & 698 & 618 \\
1.5 & 583 & 491 \\
2 & 299 & 0 \\
\bottomrule
\end{tabular}

\caption{Additional delivery diagnostics on the 229 questions. Counts include case-insensitive standalone \tok{Wait} words before the first close marker.}
\label{tab:delivery-length}
\end{table}

\paragraph{Other ways to control stopping.}
Budget forcing controls stopping \citep{muennighoff2025s1} and contrastive directions compress traces \citep{azizi2026compression}. DyCon also tests a difficulty-dependent closing-token bias \citep[Appendix A.8]{tu2026dycon}. We compare correct delivery at similar cost under fixed bias and channel edits.

\subsection{Limits of the two tasks}
The arithmetic cut was chosen retrospectively and the 64 authored variants contain only one baseline scope error. We selected the closing settings on the original panel before testing them on 64 archive-screened questions. Earlier training exposure is unknown. For the 64 questions we report the clean run that recorded closing scores and the first dose-1.5 run. Repeats changed each correct-delivery count by one, but only 21 clean and 49 edited continuations matched token for token. Fewer tokens need not imply faster inference. Grading uses frozen numeric keys, including some items whose literal readings raise grading questions.

On the same 229 questions, AP's native run delivered 51 correct answers and our clean run delivered 52. Only 44 questions succeeded in both. Table~\ref{tab:delivery} uses our own paired baseline. Task, checkpoint and schedule vary together across these tasks and the proof study, so we cannot isolate architecture effects. The NaturalProofs studies are specific to this paper.

\section{Matched extension and grading scope}
\label{sec:vseven-details}
The additional panel reused the subject-stratified selection in Appendix~\ref{sec:proof-replication}. Of its 200 theorems, 166 had been used to fit a separate sparse autoencoder and 34 to evaluate it. Neither the autoencoder nor its labels enter Channel~7. Selection limits generalization. Pretraining exposure is unknown.

We added 200 clean runs at the previously assigned seeds and 200 transfer runs at the two original replication seeds. The latter appended two line breaks and the following instruction to each statement: “Begin by assuming that the conclusion is false. Derive an impossibility from that assumption, and then conclude the proof.” The same system message, sampling settings and cap applied throughout.

\paragraph{Change in review scope.}
To reduce grading cost after review began but before unblinding, we restricted the planned 1,600 attempts to the 1,000 underlying the two prespecified primary comparisons and their matched controls. We excluded the 200 original transfer attempts and 400 historical additional attempts at base 42 from this regrade. Their earlier assessments remain separate. Both primary contrasts, their rosters, the rubric and Holm correction stayed fixed.

The 400 new and 600 archived attempts yielded 999 distinct statement--proof pairs. We retained 203 validity judgments and 130 method judgments already made in this review. Fresh OpenAI GPT-6.2 Sol contexts assessed the outstanding anonymous items under the same rubric (Appendix~\ref{sec:proof-rubric}), with separate readers for validity and method. We verified both frozen ledgers before restoring assignments and multiplicities. Different reviews of the same texts are dependent measurements. For example, the first replication credited 56 clean and 77 steered valid uses of contradiction on transfer, compared with 53 and 81 here. We retain the original estimates for that replication.

\paragraph{Inference.}
We averaged paired differences in $Y$ over the two draws per transfer theorem and used one difference per additional theorem. Two-sided one-sample $t$ tests used 99 and 199 degrees of freedom, respectively. We adjusted the two $p$ values together by Holm's procedure. Marginal percentile intervals use 10,000 paired theorem resamples per panel. They do not account for grader variability. The transfer comparison of Channel~7 with clean in this review is descriptive ($+14.0$ points, $[8.0,20.5]$). Jointly valid pairs form an outcome-selected subset. On the additional theorems the corrected gain was $+8.5$ points (95\% interval $[3.0,14.0]$, Holm-adjusted $p=0.0029$). Contradiction use regardless of validity rose from 70 to 93 proofs. Under steering, 43 proofs lacked a key argument, compared with 28 under clean decoding.

\subsection{Explicit procedure versus steering}
\label{sec:procedure-vseven}
After unblinding, we moved this prespecified primary comparison to the appendix. The instruction quoted above supplies a contrary assumption and a plan for reaching a conflict. The model still has to work out the mathematics, but the prompt explicitly specifies how to structure the argument. Our main question is whether the model can change its proof strategy without being given such a procedure. A method-only prompt names proof by contradiction while leaving the construction of the argument to the model. This change in presentation leaves the endpoints, grades and joint multiplicity adjustment intact. Appendix~\ref{sec:sae} reports the separate 50-problem pilot.

Across the same 100 transfer theorems and two seeds, all 200 instructed responses used contradiction (175 main, 25 local), and 140 were valid. Channel~7 produced 157 valid proofs, including 81 using contradiction and 76 using other methods. The explicit procedure thus yielded 59 more valid uses of contradiction ($+29.5$ percentage points, 95\% interval $[20.5,38.5]$, Holm-adjusted $p<10^{-7}$). Among 128 jointly valid pairs, 61 used contradiction only with the instruction and none only with steering. The difference in total validity is descriptive.

An exploratory analysis of the 29 pairs where only Channel~7 passed found 15 alternative proofs (13 direct, two inductive) and 14 that still used contradiction (nine main, five local). These selected pairs cannot explain why the prompted proofs failed.

\subsection{Verification of the additional-theorem results}
\paragraph{Corrected labels and cross-family regrade.}
After unblinding, Claude Opus~5.6 regraded 150 proofs from the 400 attempts on the additional panel with conditions hidden. The targeted sample included both proofs of every pair with exactly one recorded success, 12 control pairs and all other contradiction proofs graded pass or locally repairable. Claude had assisted with earlier analyses and knew the totals.

Before the ledgers were frozen, position-based recording misaligned three judgments. A partial edit left two incorrect validity labels. We corrected clean case 138 from pass to locally repairable and Channel~7 case 51 from locally repairable to pass. Both changes favor Channel~7. Before correction the gain was $+8.0$ points ($[2.5,13.5]$, adjusted $p=0.0058$). Claude then checked every validity and method label in this review against its written reason and found no other such error.

\begin{table}[t]
\centering\small
\setlength{\tabcolsep}{5pt}
\begin{tabular}{@{}lrrr@{}}
\toprule
& \multicolumn{3}{c}{Channel 7}\\
\cmidrule(lr){2-4}
Clean & None & Local & Main\\
\midrule
None  &50&3&\textbf{7}\\
Local &1&8&0\\
Main  &\textbf{0}&0&9\\
\bottomrule
\end{tabular}
\caption{Public proof methods in the 78 additional-theorem pairs where both proofs passed strict review. Categories follow Table~\ref{tab:clean-switches}. Seven pairs switched from no contradiction to main contradiction under steering, with no reverse switches.}
\label{tab:additional-clean-switches}
\end{table}
Among the 78 jointly valid pairs (Table~\ref{tab:additional-clean-switches}), counting both main and local contradiction gives ten switches toward contradiction and one away.

Under a relaxed rule, locally repairable proofs also count as valid. For case 138, both readings identified the same flaw. Intersecting the translated sets with $[0,1]$ can change their measures. The corrected v7 label treats this as locally repairable, whereas Claude judged a key argument missing. Both exclude the proof under strict grading. Only the former accepts it under the relaxed rule.

\paragraph{Sensitivity to grading.}
Claude also credited all 67 strict successes in the corrected panel. Substituting Claude's labels for the 150 selected proofs and retaining the corrected v7 labels for the other 250 attempts gave a gain of $+7.0$ points ($[1.5,12.5]$). This partial regrade neither independently replicates the full comparison nor estimates grading accuracy across the panel.

Under the relaxed rule, the gain is $+4.5$ points ($[-2.0,11.0]$) with the corrected labels and $+5.5$ ($[-0.5,12.0]$) with the partial regrade. Steering leaves fewer proofs that meet this looser standard (155 versus 170 with the corrected labels). The change of method persists. Among the 152 pairs where both proofs meet it, 25 use contradiction only under steering and five only under clean decoding.

\section{Fisher distances across the experiments}
\label{sec:fisher}

\paragraph{One scale.}
We reuse archived runs to ask where each intervention moves the output distribution and in which direction. For a binary outcome with probability $p$ and log odds $m$, the Fisher metric gives
\[
 ds=\frac{dp}{\sqrt{p(1-p)}}=\sqrt{p(1-p)}\,dm .
\]
The distance $s=2\arcsin\sqrt p$ runs from 0 for an outcome that never occurs to $\pi$ for one that always does. For tokens, $p$ is the target's probability after sampling filters. We report changes in $s$ from the unedited model at the same prefix, with the natural weights used for Table~\ref{tab:expected-rates}. All comparisons are post hoc.

\paragraph{The write opens new choices.}
On clean transfer text, 97\% of the rise in $s$ under Channel~7 came from positions where the unedited model gave the target less than 1\% before filtering (95\% interval 94--98\%; development 98\%). In 92 of 100 steered transfer drafts at base 42, and 93 on development, the first target was sampled where its unedited sampling probability was zero. Of the positions raised from below 5\% to at least 5\%, 78\% stayed below 95\% $[61,90]$. The model could still write something else there. Random set B moved $s$ at most about 1\% as far as Channel~7.

\paragraph{Adaptive Bias falls short.}
At $-20\leq x<-5$ on clean transfer text, mean lift was 13.2 nats under Channel~7 and 10.7 under Adaptive Bias. Yet the adaptive rule covered only 8\% of Channel~7's distance on clean text $[5,13]$ (development 5\%). A lift changes $s$ only once it brings the word into contention. This fits the 168 of 400 runs in which the adaptive rule never produced the target.

\paragraph{Repetition under the fixed bias.}
Per thousand predictions on clean transfer text, distance summed to 25 under $b=14$ and 22 under Channel~7. On text written under Channel~7 the sums were 92 and 15. In the 14 development loops, after the first forced target, the bias added another 2.7 on average and Channel~7 added nothing. Where one step settles the outcome, a bias and a channel edit can agree, as in the arithmetic example of Appendix~\ref{sec:arithmetic}, where the unedited model gave the unwanted word 54\%.

\paragraph{What else changes.}
At a fixed prefix, a logit bias raises one token and keeps the relative odds of all others. Channel~7 also redistributes the others. On problems where the bias did not loop, the five largest rises shared by both panels were “no”, “it's”, “but”, “opposite” and “wait”. The five largest falls were “to”, “since”, “an”, “we” and “need”. On development “no” went from 1.1 to 3.9 per thousand thinking tokens and “to” from 7.7 to 6.1. Under the bias ($b=13$ on transfer, $b=14$ on development) none of the ten moved by more than 0.5.

Channel~7 also spelled the target word in other ways, such as “Contradiction” and “(contradiction”. Its development median was 5.01 per thousand in target tokens and 11.13 in all spellings, against 4.28 by either count under $b=14$. Under natural weights, tokens that begin other spellings and forms supplied 73\% $[58,81]$ of the second KL term in Appendix~\ref{sec:adaptive-details} on transfer and 45\% $[23,64]$ on development. We compare exposure on the target token because it is the one the bias changes.

\begin{table}[t]
\centering\small
\setlength{\tabcolsep}{2.5pt}
\begin{tabular}{@{}lrrr@{}}
\toprule
 & Clean & Ch.~7 & Distance\\
\midrule
Draft contains the word &49&100&1.59 [1.39, 1.79]\\
Draft assumes the contrary &56&90&0.81 [0.58, 1.05]\\
Draft ends by contradiction &37&68&0.63 [0.44, 0.85]\\
Proof uses contradiction &36&59&0.46 [0.29, 0.65]\\
Valid and uses contradiction &27&43&0.34 [0.14, 0.55]\\
\bottomrule
\end{tabular}
\caption{From the word to the proof, 100 transfer problems per condition at base 42. The first row counts any form of \emph{contradict}. Draft judgments come from the first reader in Appendix~\ref{sec:structure-audit} and public ones from the first review. Main and local uses both count.}
\label{tab:fisher-chain}
\end{table}

\paragraph{From the word to the proof.}
The shift shrinks from the draft to the valid public proof (Table~\ref{tab:fisher-chain}). We compared the first token matching a form of \emph{contradict} with the start of the first passage marked as making a contrary assumption. This lexical measure includes inflections and stem tokens. A match came earlier in 83 of 90 steered drafts with such a passage and none of 56 clean drafts. A second reader's subset gave 24 of 26 and none of 17. Yet in 30 of those 83 cases the public proof did not use contradiction. Public use was 53/83 when the match came earlier and 6/7 otherwise. Restricting the match to token 49759 gave 45/69 versus 14/21. None of the ten remaining steered drafts had a marked assumption, and none of their public proofs used contradiction. These post hoc groups differ in exposure and size. Passage order cannot date a model's decision or establish that writing the word induced a strategy. The edit is off when the public proof is written, so what remains there passed through the draft and its cache.

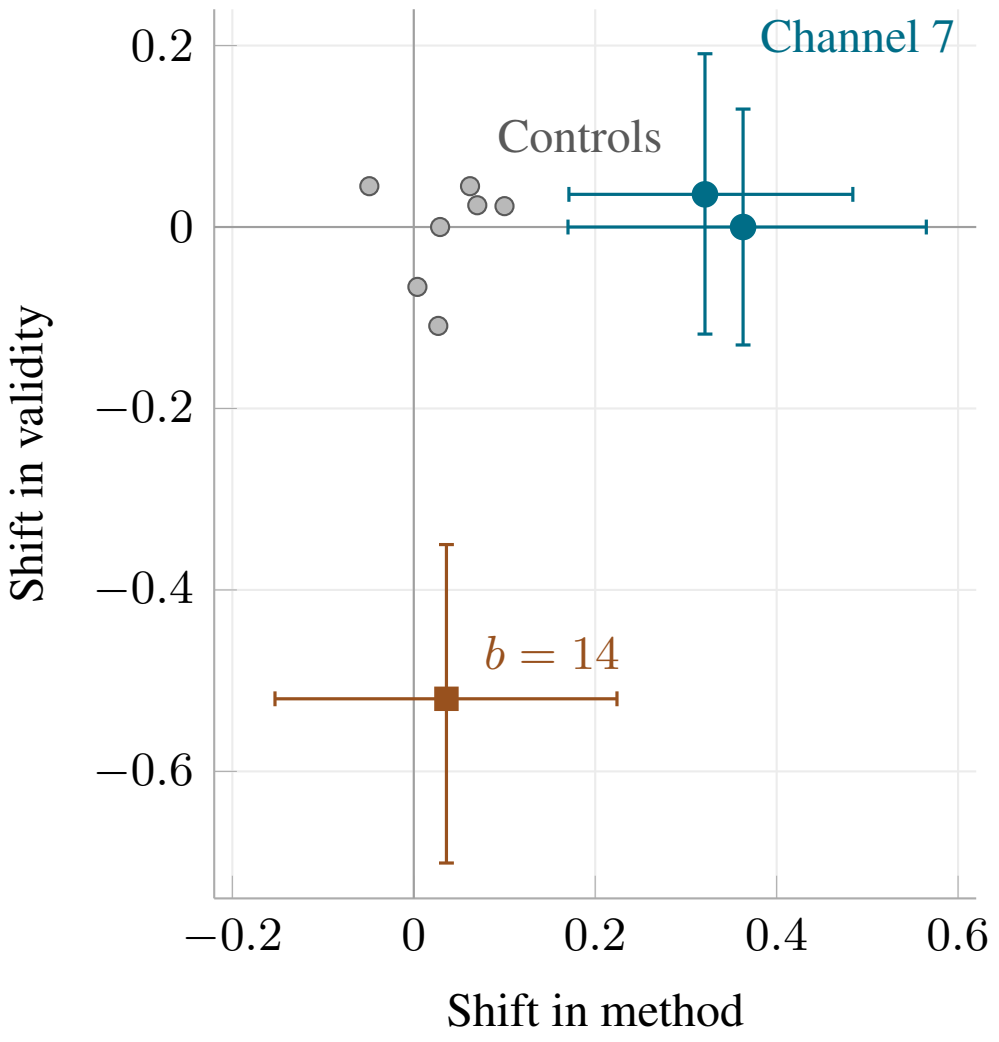
\begin{figure}[t]
\centering
\definecolor{fisherchannel}{HTML}{006D87}
\definecolor{fisherbias}{HTML}{98511E}
\begin{tikzpicture}
\pgfplotstableread[col sep=comma]{data/proof-followup/fisher-distance/outcomes.csv}\fisheroutcomes
\begin{axis}[
  scale only axis,x=6cm,y=6cm,
  xmin=-.22,xmax=.62,ymin=-.74,ymax=.24,
  axis x line*=bottom,axis y line*=left,axis line style={gray!65},
  xtick={-.2,0,.2,.4,.6},ytick={-.6,-.4,-.2,0,.2},tick style={gray!65},
  xmajorgrids,ymajorgrids,grid style={gray!15},
  tick label style={font=\footnotesize,/pgf/number format/fixed},label style={font=\footnotesize},
  xlabel={Shift in method},ylabel={Shift in validity},
  spread/.style={only marks,mark options={solid},error bars/.cd,x dir=both,x explicit,y dir=both,y explicit,
    error bar style={line width=.6pt,solid},error mark options={rotate=90,line width=.6pt,mark size=1.4pt}},
  clip=false,
]
\draw[gray!75] (axis cs:0,-.74)--(axis cs:0,.24);
\draw[gray!75] (axis cs:-.22,0)--(axis cs:.62,0);
\addplot[only marks,mark=*,mark size=1.7pt,mark options={draw=gray!70!black,fill=gray!55,line width=.4pt},restrict expr to domain={\coordindex}{3:9}]
  table[x=method,y=validity] {\fisheroutcomes};
\addplot[fisherchannel,mark=*,mark size=2.3pt,restrict expr to domain={\coordindex}{0:1},spread]
  table[x=method,y=validity,
    x error plus expr=\thisrow{method_high}-\thisrow{method},x error minus expr=\thisrow{method}-\thisrow{method_low},
    y error plus expr=\thisrow{validity_high}-\thisrow{validity},y error minus expr=\thisrow{validity}-\thisrow{validity_low}] {\fisheroutcomes};
\addplot[fisherbias,mark=square*,mark size=2.1pt,restrict expr to domain={\coordindex}{2:2},spread]
  table[x=method,y=validity,
    x error plus expr=\thisrow{method_high}-\thisrow{method},x error minus expr=\thisrow{method}-\thisrow{method_low},
    y error plus expr=\thisrow{validity_high}-\thisrow{validity},y error minus expr=\thisrow{validity}-\thisrow{validity_low}] {\fisheroutcomes};
\node[font=\footnotesize,anchor=south east,text=fisherchannel] at (axis cs:.62,.17) {Channel~7};
\node[font=\footnotesize,anchor=south west,text=fisherbias] at (axis cs:.055,-.51) {$b=14$};
\node[font=\footnotesize,anchor=south west,text=gray!70!black] at (axis cs:.07,.06) {Controls};
\end{axis}
\end{tikzpicture}
\caption{Change from clean on two orthogonal axes, in radians. Validity is $2\arcsin\sqrt v$ and method is $2\arcsin\sqrt{c_1}$. Crosses are 95\% intervals. Channel~7 appears for transfer (second review) and the additional theorems (third review), $b=14$ for transfer (second review). Gray points show Adaptive Bias, the fixed opening, three Random B draws, $b=10$ and $b=13$.}
\label{fig:fisher-outcomes}
\end{figure}

\paragraph{Validity and method are orthogonal.}
For one attempt, let $v$ be the probability of a valid proof, and let $c_1$ and $c_0$ be the probabilities of using contradiction given a valid or an invalid attempt. The Fisher metric has no cross terms,
\[
 ds^2=\frac{dv^2}{v(1-v)}+\frac{v\,dc_1^2}{c_1(1-c_1)}+\frac{(1-v)\,dc_0^2}{c_0(1-c_0)} .
\]
Channel~7 moved along method by 0.32 on transfer $[0.17,0.48]$ and 0.36 on the additional theorems $[0.17,0.56]$, and along validity by 0.04 and 0.00. The bias of 14 moved 0.04 along method and $-0.52$ along validity $[-0.70,-0.35]$ (Figure~\ref{fig:fisher-outcomes}). On the development sweep, dose 10 had moved 0.70 along method and $-0.22$ along validity. By dose 14 method had gained nothing more (0.61) and validity had fallen to $-0.55$.

\paragraph{What this leaves open.}
These distances put archived results on one scale and add no new runs. They do not explain why writing the word favors an argument by contradiction or why later layers oppose the write. The token results hold the text fixed and do not simulate generation.

\section{Parallel and orthogonal component ablations}
\label{sec:component-v8}
To test how the components of Channel~7 behave in free generation, we decomposed each layer write $b_\ell = p_\ell + r_\ell$ into its projection $p_\ell = u_v (u_v^\top b_\ell / \|u_v\|^2)$ onto the output row of token 49759 and the orthogonal remainder $r_\ell = b_\ell - p_\ell$. Each vector was added in FP32 to the down-projection output at its original layer before residual addition, on the same thinking schedule as Channel~7.

We generated 200 new completions each for Parallel ($p_\ell$) and Orthogonal ($r_\ell$) on the 100 transfer theorems at base seeds 1042 and 2042, reusing the archived Clean, Channel~7 and Adaptive Bias completions at the same seeds. All 1,000 records were pooled and graded blindly by Claude Opus~5.6 (separate passes for validity and method, deduplicating exact statement--proof pairs). Because this review uses a different model family from earlier reviews, historical grades are kept separate.

\begin{table*}[t]
\centering\small
\setlength{\tabcolsep}{5pt}
\begin{tabular}{@{}lrrrrr@{}}
\toprule
Metric (200 runs per arm) & Clean & Parallel & Orthogonal & Channel~7 & Adaptive Bias\\
\midrule
Valid contradiction & 53 & 44 & 66 & 80 & 59\\
Strict passes & 162 & 67 & 158 & 157 & 165\\
Valid main / local & 29 / 24 & 27 / 17 & 33 / 33 & 54 / 26 & 30 / 29\\
Any contradiction use & 69 & 55 & 88 & 108 & 77\\
Closed / Empty (cap) & 200 / 0 & 80 / 120 & 200 / 0 & 200 / 0 & 200 / 0\\
Loops (32+ consecutive) & 0 & 106 & 0 & 0 & 0\\
Longest target streak & 1 & 32,260 & 1 & 1 & 1\\
Median hits / 1,000 thinking & 0.00 & 811.36 & 0.56 & 4.94 & 0.30\\
Thinking tokens & 806,979 & 4,188,068 & 979,492 & 1,115,693 & 812,321\\
Public tokens & 170,779 & 59,498 & 171,292 & 165,781 & 170,107\\
Tokens / valid contradiction & 18,456 & 96,539 & 17,442 & 16,023 & 16,658\\
\bottomrule
\end{tabular}
\caption{Free-generation outcomes for component ablations on the 100 transfer theorems (two seeds each, v8 blind review).}
\label{tab:v8-full}
\end{table*}

\paragraph{Primary and secondary inference.}
Differences were averaged over the two seeds within each theorem and tested with two-sided paired $t$ tests ($\mathrm{df}=99$), Holm-adjusted across the two prespecified primary contrasts, alongside 20,000-draw paired theorem bootstrap 95\% intervals:
\begin{itemize}
\item \textbf{Parallel minus Clean ($P-C$)}: $-4.50$ points (95\% $t$ CI $[-12.11, +3.11]$, bootstrap $[-12.00, +3.00]$, $p=0.2432$, Holm $p=0.2432$).
\item \textbf{Channel~7 minus Parallel ($F-P$)}: $+18.00$ points (95\% $t$ CI $[+10.21, +25.79]$, bootstrap $[+10.50, +26.00]$, $p<10^{-4}$, Holm $p<10^{-4}$).
\end{itemize}
In the secondary half-effect retention test, $F-C$ was $+13.50$ points (one-sided 95\% lower bound $+7.50$) while $D=(P-C)-0.5(F-C)$ was $-11.25$ (lower bound $-16.95$; retention criterion failed, ratio $-0.33$). Secondary bootstrap contrasts showed Orthogonal above Clean ($O-C = +6.50$, $[+0.50, +13.00]$), Channel~7 above Orthogonal ($F-O = +7.00$, $[+1.00, +13.00]$), Channel~7 above Clean ($F-C = +13.50$, $[+6.50, +20.50]$), Parallel below Adaptive Bias ($-7.50$, $[-15.50, +0.50]$), and a positive risk-scale interaction $F-P-O+C = +11.50$ points ($[+3.00, +20.00]$). In an exploratory subset restricted to the 80 runs where the parallel write delivered a public proof, Parallel and Channel~7 each produced 44 valid contradiction proofs versus 32 for Clean; this comparison selects on delivery and cannot isolate the effect of preventing loops, especially since the orthogonal remainder alone also gained $+6.50$ points over Clean.

\paragraph{Where did the 36 net gains occur?}
We grouped matched draws by the outcome under the parallel write alone. On the 120 draws where it failed to deliver a proof, the full edit yielded 36 valid uses, 32 on target loops and four on other truncations. This descriptive split cannot show how a looping run would have ended had the loop been prevented.

\begin{center}
\small
\begin{tabular}{@{}lrrrr@{}}
\toprule
Parallel outcome & Draws & Clean & $P$ & $F$\\
\midrule
Delivered & 80 & 32 & 44 & 44\\
Target loop & 106 & 17 & 0 & 32\\
Other truncation & 14 & 4 & 0 & 4\\
\midrule
Total & 200 & 53 & 44 & 80\\
\bottomrule
\end{tabular}
\end{center}
The last three columns count strictly valid contradiction proofs under clean decoding, the parallel write and the full edit, respectively.

\paragraph{Agreement across model reviewers.}
The first review by GPT-6.2 Sol and the component review by Claude Opus~5.6 scored the same 400 clean and Channel~7 outputs, matched by output hash. They agreed on the presence of contradiction in 195/200 clean and 199/200 steered proofs, on strict validity in 182 and 179, and on the joint endpoint in 189 in each arm. Valid proofs using contradiction rose from 56 to 77 in the first review and from 53 to 80 in the regrade. Among the 142 pairs in which Claude judged both proofs valid, 27 used contradiction only under Channel~7 and one only under clean decoding. These are repeated ratings of the same generations.

\paragraph{Grading deviations.}
Two early grading packets were set aside unread before decoding (one because helper processes received repository context, and one after a safeguard refused nine batches requesting written step-by-step checks). In the final clean run, readers averaged roughly 3 seconds per nonblank proof; a blind higher-effort check on 100 random nonblank validity records agreed on strict pass in 94 cases (three changes in each direction).

\section{Rebuilding the cache from a fixed draft}
\label{sec:draft-cache-v12}
Because Channel~7 edits end at \closemark{} while the public proof continues from the thinking KV cache, we ran a $2\times 2$ factorial replay on the 100 transfer theorems (seed 42) crossing draft text $D \in \{0,1\}$ (clean vs.\ steered) with cache replay $H \in \{0,1\}$ (clean vs.\ Channel~7). Each cell starts with an empty cache and builds it from its own draft. For each cell we replayed the draft tokens sequentially one token at a time—chunked prefill was rejected before generation because target-word log-odds discrepancies reached 0.80 nat against a 0.25-nat tolerance in 3 of 16 pilot checks—and then sampled one fresh unedited public proof.

\begin{table}[t]
\centering\small
\setlength{\tabcolsep}{3.5pt}
\begin{tabular}{@{}llrrrrr@{}}
\toprule
Draft & Cache & Any & Main & Local & Valid & Pass\\
\midrule
Clean & Clean & 34 & 20 & 14 & 24 & 77\\
Clean & Steered & 34 & 21 & 13 & 25 & 75\\
Steered & Clean & 57 & 34 & 23 & 40 & 75\\
Steered & Steered & 59 & 37 & 22 & 43 & 76\\
\bottomrule
\end{tabular}
\caption{Fresh public proofs across the $2\times 2$ draft-by-cache replay on 100 transfer theorems (v12). All 100 attempts closed in every cell.}
\label{tab:v12-full}
\end{table}

\paragraph{Contrasts and limits.}
All 400 proofs were graded blindly by Claude Opus~5.6 (high effort, deduplicating two exact matches to 398 judgments). For the primary endpoint (any contradiction use, regardless of validity), switching from the clean to the steered draft under a clean cache raised use by $+23$ points ($[15, 32]$, 23/0 gains/losses, McNemar $p=2.4\times 10^{-7}$, Holm $p=4.8\times 10^{-7}$), and raised valid contradiction proofs by $+16$ points ($[8, 25]$, 12/0 switches among 62 jointly valid pairs). Switching from a clean to a steered cache on the steered draft changed contradiction use by $+2$ points ($[-3, 7]$, 4/2, Holm $p=0.69$) and valid contradiction proofs by $+3$ points ($[-3, 9]$, 3/1 among 72 jointly valid pairs). On the clean draft, switching the cache produced 0 discordant pairs for contradiction use (valid $+1$ point, $[0, 3]$). The diagonal contrast $Y(1,1)-Y(0,0)$ was $+25$ points for any use ($[17, 34]$) and $+19$ points for valid contradiction ($[10, 28]$).

The draft contrast aggregates all properties of the supplied tokens (wording, length and structure), and the cache interval ($[-3, +7]$ points) does not establish exact equivalence.
\paragraph{Blind check of method switches (post hoc).}
We re-examined the 23 draft and six cache pairs that differed on any contradiction use in the original grading. Two theorems contributed to both contrasts, so the 29 pairs cover 27 theorems and 56 distinct outputs. Six fresh GPT-6.2 Sol contexts assessed three shuffled batches per endpoint, with separate assignments for method and validity. Each context saw at most one proof per theorem, without condition or previous grades. We froze all six batches before decoding.

The second reading retained 22 of 23 switches toward contradiction under the draft change, and four gains and one of two losses under the cache change. Both remaining pairs became ties. Both disagreements involved theorem 8, uniqueness of coordinates in a basis. Two proofs posited different representations and derived equal coefficients. The original reader treated these as direct uniqueness arguments, while the second counted an implicit local contradiction.

The readers agreed on any use in 54/56 outputs, on strict pass in 49/56 and on valid use in 50/56. All seven validity discrepancies concerned a pass versus a local repair. Selection on prior disagreement precludes estimating agreement across all 400 outputs or detecting missed switches. We retain the original estimates and tests.

\section{Placement and wording of a short method cue}
\label{sec:placement-v10-1}
To test why supplying the eight-token thinking opening “Let's try a proof by contradiction.” had only a modest effect in Section~\ref{sec:other-controls}, we compared it on the 100 transfer theorems (seed 42) against placing the exact same sentence at the end of the user message (\emph{user suggestion}) and against a direct user instruction, “Please prove this theorem by contradiction.” (\emph{user request}). All runs closed without hitting the token cap.

\begin{table}[t]
\centering\small
\setlength{\tabcolsep}{3pt}
\begin{tabular}{@{}lrrrrr@{}}
\toprule
Arm (100 theorems) & Any & Main & Local & Valid & Pass\\
\midrule
Fixed opening (archived) & 44 & 27 & 17 & 30 & 76\\
User suggestion & 99 & 85 & 14 & 68 & 68\\
User request & 100 & 96 & 4 & 76 & 76\\
\midrule
Clean (anchor) & 34 & 20 & 14 & 26 & 75\\
Channel~7 (anchor) & 56 & 36 & 20 & 45 & 80\\
\bottomrule
\end{tabular}
\caption{Placement and wording controls on the 100 transfer theorems at seed 42 (v10.1). Anchor rows show archived labels for reference.}
\label{tab:v10-1-full}
\end{table}

\paragraph{Tests and sensitivity.}
For the primary endpoint (contradiction use regardless of validity), moving the identical sentence from the start of thinking to the end of the user message raised use by $+55$ points ($[45, 65]$, 55/0 gains/losses, McNemar $p=5.6\times 10^{-17}$, Holm $p=1.1\times 10^{-16}$) and valid contradiction proofs by $+38$ points ($[27, 49]$, 42/4; 32/0 switches among 58 jointly valid pairs), while strict passes changed by $-8$ points ($[-18, 2]$). Changing the user-side wording from suggestion to request changed any use by $+1$ point ($[0, 3]$, Holm $p=1$), near ceiling, and raised both valid contradiction proofs and strict passes by $+8$ points ($[0, 16]$). Median thinking-token target rates were 4.9 and 5.6 per thousand for user suggestion and request, with no zero-hit runs and maximum streak 1.

The 200 new proofs were graded blindly by Claude Opus~5.6 (high effort) alongside the 100 archived fixed openings for a sensitivity check. On the re-read openings, agreement with the original grader was 100/100 for any contradiction, 91/100 for strict pass and 96/100 for valid contradiction, yielding the same placement lift ($+55$ points $[45, 65]$; valid contradiction $+38$ $[27, 48]$; strict passes $-11$ $[-21, -1]$). Placement also changes message role and surrounding tokens, and all comparisons use a single draw at seed 42.

\paragraph{Two-seed direct user request (v10).}
\label{sec:v10-prompt}
On the 100 transfer theorems at both replication seeds (bases 1042 and 2042; 200 runs), we appended two line breaks and the direct request “Please prove this theorem by contradiction.” to each statement. All 200 runs closed without loops (199 uses of contradiction, 146 strict passes, 145 valid contradiction proofs; median 6.0 hits per thousand thinking tokens). Compared with archived third-review counts, this request gained $+32.0$ points over Channel~7 (145 vs.\ 81; 95\% CI $[23.0, 41.0]$, Holm $p=9.7\times 10^{-10}$) and $+2.5$ points over the step-prescribing prompt (145 vs.\ 140; $[-4.5, 9.5]$, Holm $p=0.49$). Because Claude graded the new arm while GPT-6.2 Sol graded the archived arms, grader and condition are confounded in these cross-arm contrasts.

\section{Partial replication of method choice on Ministral}
\label{sec:ministral}
We applied the same selection rule to Ministral~3 8B Reasoning 2512. We ranked its own MLP channels by absolute dot product with the output row for the leading-space token \tok{contradiction} (60125). During thinking, the 30 selected activations received signed offsets of equal magnitude in the model's native units. Each test paired one clean and one steered run per theorem with the same seed and a 32,768-token cap. We appended the study instruction to the supplied Ministral system template. Sampling used temperature 0.7 and top-$p$ 0.95, with top-$k$ disabled. By comparison, Qwen used temperature 0.6, top-$p$ 0.95 and top-$k$ 20. Within each test, Claude Opus~5.6 graded the mixed, masked outputs in separate validity and method passes. We count main and local uses and score missing proofs as failures.

\paragraph{Two tests with different primary endpoints.}
On the 100 transfer theorems at dose 2.0, the prespecified endpoint included locally repairable proofs. Contradiction proofs meeting that criterion rose from 38 to 43 ($+5$ points, 95\% CI $[-3,13]$, $p=0.33$). Under strict grading the counts were 30 and 32. For any-method proofs, the strict-pass counts were 69 and 68, while counting locally repairable proofs as valid gave 90 and 87. After seeing this result, we returned to strict grading for the final test and fixed its endpoint before generating any of the 200 additional pairs. We did not retest dose 3.0 on the first 100 transfer theorems.

\paragraph{Dose selection.}
We tried seven offsets on the 100 development theorems. Five completed the panel. Offsets 1.0, 2.0, 2.5, 3.0 and 3.5 yielded 18, 18, 19, 25 and 23 strictly valid contradiction proofs, respectively, against 15 without steering. We stopped the calibrated offset of 6.53 early (42 of 43 completed runs hit the token cap). At 4.0, 10 of the first 20 completed runs hit the cap, triggering a stopping rule introduced after that experiment began. Neither incomplete set was graded.

We wrote the selection rule after seeing development results for 1.0, 2.0 and 3.0. Under the amended rule, the eligible completed offsets were 2.5, 3.0 and 3.5. We selected 3.0 for its highest strict contradiction count before generating any responses on the 200 additional theorems. The development gain of ten proofs is exploratory. Selecting the largest observed count can overstate the gain, and grading batches differed across offsets.

\begin{table}[t]
\centering\small
\begin{tabular}{@{}lrr@{}}
\toprule
Outcome & Clean & Dose 3.0\\
\midrule
Draft contains target & 89 & 200\\
Reached generation cap & 5 & 40\\
No public proof & 13 & 41\\
Any use of contradiction & 68 & 78\\
Valid main contradiction & 10 & 16\\
Valid local contradiction & 14 & 10\\
\textbf{Valid contradiction} & \textbf{24} & \textbf{26}\\
Valid proof, any method & 95 & 67\\
Contradiction incl. repairs & 44 & 43\\
All proofs incl. repairs & 145 & 104\\
\midrule
\multicolumn{3}{@{}l}{Both delivered a proof (150 pairs, post hoc)}\\
Any use of contradiction & 49 & 71\\
Valid contradiction & 18 & 23\\
Valid proof, any method & 83 & 64\\
Contradiction incl. repairs & 35 & 40\\
All proofs incl. repairs & 123 & 101\\
\bottomrule
\end{tabular}
\caption{Ministral on the 200 additional theorems. Repairs include only locally repairable proofs alongside strict passes. The upper panel retains all attempts. The lower panel conditions on delivery in both arms, regardless of validity.}
\label{tab:ministral}
\end{table}

\paragraph{Final test.}
Steering gained 13 strictly valid contradiction proofs and lost 11 (Table~\ref{tab:ministral}). We used a two-sided exact McNemar test and a paired percentile bootstrap over theorems (20,000 draws). Under the broader endpoint that also accepts locally repairable proofs, contradiction counts were 44 clean and 43 steered: 20 gains and 21 losses, a difference of $-0.5$ points (95\% CI $[-7,6]$, $p=1$). For any-method proofs, strict-pass counts were 95 and 67, while the broad counts were 145 and 104, a difference of $-20.5$ points (95\% CI $[-27.5,-13.5]$). Mean thinking length grew from 6,920 to 12,266 tokens. No run repeated the target 32 times consecutively. The loss of strictly valid proofs overall was 14 points (95\% CI $[-21,-7]$, unadjusted $p=0.0002$). Of the 41 clean passes lost under steering, 12 had no public proof and 29 produced a proof that failed strict grading. Secondary comparisons are unadjusted.

\paragraph{Exploratory analysis of delivered proofs.}
Among the 150 pairs with two public proofs, steering produced 22 more uses of contradiction but only five more strictly valid uses. On the same subset, broad contradiction counts were 35 clean and 40 steered, and broad any-method counts were 123 and 101. Restricting to these pairs drops 41 steered attempts without a proof and 13 clean attempts without a proof, with four failures in common. The apparent shift in method among delivered proofs cannot establish a benefit across all attempts or isolate the effect of target frequency.

\begin{table}[t]
\centering\small
\setlength{\tabcolsep}{4pt}
\begin{tabular}{@{}lrr@{}}
\toprule
Outcome & Qwen & Ministral\\
\midrule
\multicolumn{3}{@{}l}{\emph{All 200 theorems}}\\
Any contradiction & $70\to93$ & $68\to78$\\
Valid contradiction & $25\to42$ & $24\to26$\\
Valid, any method & $100\to100$ & $95\to67$\\
\midrule
\multicolumn{3}{@{}l}{\emph{All four proofs delivered (149 theorems)}}\\
Any contradiction & $45\to65$ & $48\to70$\\
\quad Change (points) & $+13.4$ & $+14.8$\\
Valid contradiction & $17\to33$ & $18\to23$\\
Valid, any method & $82\to82$ & $83\to64$\\
\bottomrule
\end{tabular}
\caption{Clean $\to$ steered counts on the same additional theorems. Any contradiction includes main and local uses regardless of validity. Validity requires a strict pass. The bottom panel selects on delivery after generation.}
\label{tab:matched-models}
\end{table}

\paragraph{What replicated on the same theorems?}
We matched all 200 statements by source identifier and verified their text hashes. Of these, 197 had both Qwen proofs and 150 had both Ministral proofs. Their intersection contains 149 theorems (Table~\ref{tab:matched-models}). In this post hoc subset, Qwen gained 26 uses of contradiction and lost six. Ministral gained 29 and lost seven. The net increases were close, yet Qwen gained 16 valid uses and Ministral gained five. Even with delivery assured by selection, Ministral lost 19 strict passes overall.

\paragraph{Paired switches among valid proofs.}
Returning to all 200 theorems, we selected pairs of strict passes separately for each model. We found 10 switches toward contradiction and one away on Qwen (78 pairs), and seven toward and one away on Ministral (54 pairs). This exploratory comparison asks whether two successful arguments differed in method. The models contribute different sets of theorems, and the counts cannot establish equivalence.

\clearpage
\section{Steering graph traversal in C++}
\label{sec:search-pilot}
\citet[Section~4.4]{jiang-etal-2026-toward} used contrastive activation directions to steer depth-first versus breadth-first search (DFS vs.\ BFS) and an LLM to judge algorithm choice. We select channels from output weights. On C++17 problems admitting either traversal, we separately measure draft mentions, traversal type and test success.

\paragraph{Design.}
We used Qwen3-4B-Thinking-2507 on 25 development problems (four from AtCoder, 21 written by Claude) and 25 new problems (nine from AtCoder, 16 written by Claude). The prompt requested one program and left the traversal open. Each condition used one draw per problem, with the same seed across conditions (42 plus case ID), temperature 0.6, top-$p$ 0.95, top-$k$ 20 and a 32,768-token cap.

We ranked channels separately for the leading-space tokens \tok{DFS} and \tok{BFS} by absolute score (Eq.~\ref{eq:score}). The top 30 lists shared 15 channels. We excluded the other token's top 30 from each ranking, took the first 30 remaining entries per list and removed any further overlaps from both lists, refilling until disjoint. During thinking, suppression steered away from \tok{BFS} on its 30 channels. The joint edit also steered toward \tok{DFS} on the other 30, using the same absolute offset per channel within a run.

\paragraph{Why we use the label DFS.}
We ask whether steering changes which pending vertex a program explores next. Our problems admit either a FIFO queue (BFS) or a LIFO stack (DFS) and require no particular traversal order. On the new problems we observed two implementations under the prespecified DFS label. One marks and pushes all unseen neighbors when expanding a vertex, a convention also taught as iterative DFS \citep{jiang2020traversals}. The other follows one edge at a time and resumes the parent's scan on return (strict DFS). On a triangle, the first can make both neighbors children of the root, whereas recursive DFS discovers one through the other. We report the two counts separately because the distinction matters for tasks that depend on the DFS tree.

A script classified clear cases from code. A model reader blinded to condition resolved ambiguous cases and distinguished the two implementations on the new problems. The primary outcome also required no mixed traversal or generation loop, successful compilation and a pass on every test.

\paragraph{What Qwen writes when asked for DFS.}
In an exploratory check on the 25 development problems, we disabled steering and ended the user message with “Solve this problem using depth-first search (DFS).” Qwen produced 23 DFS and two BFS programs. Of the 23, 20 marked vertices on insertion and pushed all unseen neighbors, one marked on removal and two used recursion. The implementation Qwen chose most often when explicitly asked for DFS also predominated under steering on the new problems (17 of 18 DFS programs).

\begin{table}[t]
\centering
\small
\setlength{\tabcolsep}{3pt}
\begin{tabular}{@{}lrrr@{}}
\toprule
Outcome & Clean & Suppress & Joint\\
\midrule
\multicolumn{4}{@{}l}{\emph{Development (25 problems)}}\\
Dose & 0 & 11 & 7\\
DFS and pass & 0 & 14 & 20\\
\midrule
\multicolumn{4}{@{}l}{\emph{New problems (25, same doses)}}\\
Draft mentions of \tok{DFS} & 73 & 166 & 3,290\\
Mentions per 1k tokens & 0.38 & 0.57 & 7.77\\
Mean draft tokens & 7,675 & 11,602 & 16,942\\
BFS & 24 & 13 & 11\\
DFS, either type & 0 & 7 & 11\\
\quad Push all unseen neighbors & 0 & 7 & 10\\
\quad Strict DFS & 0 & 0 & 1\\
Mixed traversal & 0 & 0 & 0\\
Other algorithms & 1 & 4 & 2\\
No program & 0 & 1 & 1\\
Passing BFS to passing DFS & --- & 5 & 5\\
\textbf{DFS and pass} & \textbf{0} & \textbf{6} & \textbf{7}\\
Pass, any method & 21 & 23 & 19\\
Reached token cap & 0 & 1 & 1\\
\bottomrule
\end{tabular}
\caption{Search steering on matched problems. Suppress targets \tok{BFS} alone. Joint also promotes \tok{DFS}. We count whole-word uppercase mentions and pool draft tokens across all 25 attempts per condition.}
\label{tab:search-pilot}
\end{table}

\paragraph{Selection.}
We revised the development design after seeing outputs. At dose 5, promoting the original top 30 for \tok{DFS} yielded one passing DFS program. Suppression and the joint edit yielded eight and 11 DFS programs, of which eight and ten passed. An unrelated 60-channel edit (\tok{tea} up, \tok{coffee} down), approximately matched to the joint edit in total write norm, yielded no DFS programs in 25 attempts. We ran it only on development at dose 5. We expanded the dose search and excluded settings that looped or exhausted the budget on any of four screening problems. Among completed candidates we maximized passing DFS counts for each policy, breaking ties by fewer loops and then lower dose. We fixed both doses and the two comparisons with clean decoding before the 75 new runs.

\paragraph{New problems.}
Without steering, Qwen chose BFS on 24 of the 25 new problems and DFS on none. On the remaining problem (\tok{v05}), it used a weighted union--find algorithm and failed test case~002. Both edits increased the broad endpoint over clean decoding (Table~\ref{tab:search-pilot}). Exact two-sided McNemar tests gave $p=0.03125$ for suppression and $p=0.015625$ for the joint edit, both $0.03125$ after Holm correction. The sole strict DFS program passed. On the nine AtCoder problems, three programs met the broad endpoint under suppression and two under the joint edit.

\paragraph{Paired algorithm switches.}
Suppression replaced a passing BFS solution with a passing DFS solution on problems \tok{awc0100\_g}, \tok{awc0200\_g}, \tok{v07}, \tok{v09} and \tok{v12}. The joint edit did so on \tok{awc0200\_g}, \tok{v01}, \tok{v02}, \tok{v09} and \tok{v12}. Three problems overlapped, giving seven distinct problems with a successful switch under at least one intervention. These descriptive counts are separate from the prespecified tests of passing DFS solutions against clean decoding.

The head-to-head comparison was exploratory. Four problems met the endpoint under both edits, three only under the joint edit and two only under suppression (exact two-sided $p=1.00$). The joint edit elicited almost 20 times as many draft mentions of \tok{DFS} as suppression, yet yielded only one additional passing DFS program and four fewer passing programs overall. The sample is small and the two edits differ in both dose and channel count. We did not repeat the unrelated control at the final doses or on the new problems.

\paragraph{Three programs that all passed.}
On AtCoder \tok{awc0200\_g}, all three programs found the same components. Clean used a queue. Suppression popped a vertex from a stack and marked all unseen neighbors at once. The joint edit kept the parent on the stack, saved its next neighbor index and resumed the scan after exploring each child.

\section{Separating the target token from the rest of the distribution}
\label{sec:target-complement}
Section~\ref{sec:write-response} examines how later layers respond to a residual write. Here we intervene later, on the probabilities used to sample each draft token. We froze the design (v13.1) after seeing the draft replay results in Appendix~\ref{sec:draft-cache-v12} and before generating either mixed condition. This study revisits the same 100 theorems.

\paragraph{Four sampling policies.}
For each prefix $s$ reached by a mixed policy, the clean model and Channel~7 read identical tokens through separate caches. Let $P_0$ and $P_1$ be their respective distributions after applying temperature, top-$k$ and top-$p$ separately (Section~\ref{sec:proofs}). For the leading-space token $v$ (ID 49759), set $p_i=P_i(v\mid s)$. For $k\ne v$, let $R_i(k\mid s)$ be the conditional probability of $k$ given that the next token differs from $v$. We sample once from
\[
Q_{ab}(k\mid s)=
\begin{cases}
p_a & k=v,\\
(1-p_a)R_b(k\mid s) & k\ne v .
\end{cases}
\]
We apply no further filtering. The first index chooses the target probability and the second chooses the relative weights of the other tokens, including the closing marker. \emph{Target only} ($Q_{10}$) changes the former and \emph{Complement only} ($Q_{01}$) the latter. Each draw becomes part of both models' next prefix.

All four policies use the original prompt and matched seeds (base 42). We generate each public proof without edits, using the clean cache for its own draft. Clean ($Q_{00}$) and full draft steering ($Q_{11}$) reuse the clean-cache continuations of the clean and steered drafts in Table~\ref{tab:v12-full}. In particular, $Q_{11}$ carries no edited cache into the public proof.

\paragraph{When filtering leaves only the target.}
If $p_a=1$, we emit $v$. Otherwise, when the complement source assigns all filtered mass to $v$, its conditional distribution over other tokens is undefined. We mask $v$ in that source's raw logits and repeat filtering once to obtain $R_b$, retaining the requested $p_a$. This prespecified fallback occurred 973 times under $Q_{01}$ and never under $Q_{10}$. Every $Q_{01}$ draft required it, so we cannot isolate its contribution to the observed shift.

\begin{table}[!ht]
\centering\small
\setlength{\tabcolsep}{4pt}
\begin{tabular}{@{}lrrrrr@{}}
\toprule
Draft policy & Main & Local & Any & Valid & Pass\\
\midrule
Clean & 20 & 16 & 36 & 22 & 66\\
Target only & 24 & 17 & 41 & 25 & 69\\
Complement only & 25 & 22 & 47 & 32 & 70\\
Full & 35 & 24 & 59 & 38 & 69\\
\bottomrule
\end{tabular}
\caption{Public proofs per 100 attempts in the joint regrade. Main and Local count contradiction use regardless of validity and sum to Any. Valid counts strictly valid proofs using contradiction. Pass includes all methods.}
\label{tab:target-complement}
\end{table}

\paragraph{Joint masked review.}
Fresh GPT-6.2 Sol contexts at medium reasoning effort graded the 400 statement--proof pairs separately for validity and method (Appendix~\ref{sec:proof-rubric}). Each task used its own shuffle and 40 batches of ten distinct theorems. Reviewers saw neither drafts nor condition labels. We checked evidence excerpts against the corresponding proofs and froze both ledgers before unmasking. Relative to the original replay review, both reused conditions gained two uses of contradiction and lost two valid uses. The differences between them remained 23 and 16 points, respectively. Table~\ref{tab:target-complement} uses the new grades throughout.

\paragraph{Paired tests.}
The primary outcome was any main or local contradiction in the public proof. Against clean, $Q_{01}$ gained 13 uses and lost two ($+11$ percentage points, 95\% interval $[4,18]$). $Q_{10}$ gained seven and lost two ($+5$ points, $[-1,11]$). Two-sided exact McNemar tests with Holm correction gave $p=0.0148$ and $p=0.180$, respectively. We used 10,000 paired theorem resamples for marginal percentile intervals.

The remaining contrasts are descriptive. The difference between $Q_{01}$ and $Q_{10}$ was six points ($[-1,13]$). Full steering gained 23 points over clean ($[15,31]$), exceeding the sum of the two individual gains by seven points ($[-3,17]$). Both intervals include zero. For strictly valid contradiction proofs, gains over clean were ten points for $Q_{01}$ ($[1,19]$), three for $Q_{10}$ ($[-4,10]$) and 16 for $Q_{11}$ ($[7,25]$).

\paragraph{Which proofs changed?}
Among the 56 pairs where clean and $Q_{01}$ both passed, four switched from no contradiction to main use and five to local use. One switch of each kind went in reverse. The corresponding totals toward and away from contradiction were four and two for $Q_{10}$ versus clean (55 pairs). These subsets depend on which proofs passed.

\begin{table}[!ht]
\centering\small
\setlength{\tabcolsep}{4pt}
\begin{tabular}{@{}lrrrr@{}}
\toprule
Draft policy & Hits & Words & Zero & Tokens\\
\midrule
Clean & 233 & 254 & 57 & 477,401\\
Target only & 1,550 & 1,583 & 0 & 483,974\\
Complement only & 516 & 3,496 & 21 & 588,344\\
Full & 2,728 & 6,669 & 0 & 613,153\\
\bottomrule
\end{tabular}
\caption{Hits count token 49759 in drafts. Words count case-insensitive whole-word occurrences of \emph{contradiction} in drafts. Zero counts drafts without a target-token hit. Tokens include drafts and public answers.}
\label{tab:complement-words}
\end{table}

\paragraph{One word, several tokenizations.}
The $Q_{01}$ constraint holds at the current prefix. Different histories can change the clean model's later target probabilities. They can also lead to a different tokenization. A post hoc alignment of decoded words to token IDs found that 2,980 of 3,496 occurrences under $Q_{01}$ used three tokens. Of these, 1,377 began with \tok{contr} and 1,603 with capitalized \tok{Contr}, with or without a leading space. All ended in \tok{ad} and \tok{iction}. Even the 21 drafts without a single target-token hit contained the word (Table~\ref{tab:complement-words}). Thus the experiment cannot separate effects of seeing the word from other effects of the changed draft.

\paragraph{Length and delivery.}
All 400 attempts delivered proofs without hitting the cap or repeating the target token consecutively. Longer drafts reduced the available public budget for 16 $Q_{10}$ and 40 $Q_{01}$ attempts. On the 56 theorems where both mixed policies retained the full allowance, the $Q_{01}$ gain in any use was 8.9 points ($[-1.7,19.3]$). Selection on draft length limits this comparison.

\end{document}